%% file: main.tex
\documentclass{article}

\usepackage[T1]{fontenc}
\usepackage{iftex}
\ifPDFTeX\usepackage[expansion=false]{microtype}\else\usepackage{microtype}\fi
\usepackage{graphicx}
\usepackage{subcaption}
\usepackage{booktabs}
\usepackage{tabularx}
\usepackage{multirow}
\usepackage[table]{xcolor}
\usepackage{hyperref}

\newcommand{\theHalgorithm}{\arabic{algorithm}}

\usepackage[preprint]{preprint}

\usepackage{amsmath}
\usepackage{amssymb}
\usepackage{mathtools}
\usepackage{amsthm}
\usepackage[capitalize,noabbrev]{cleveref}

\usepackage{etoolbox}
\AtBeginEnvironment{figure}{\setlength{\parskip}{0pt}}
\AtBeginEnvironment{figure*}{\setlength{\parskip}{0pt}}
\AtBeginEnvironment{table*}{%
  \renewcommand{\arraystretch}{0.90}%
  \setlength{\aboverulesep}{0.26ex}%
  \setlength{\belowrulesep}{0.44ex}%
}
\makeatletter
\g@addto@macro\normalsize{%
  \setlength{\abovedisplayskip}{4.6pt plus 1.5pt minus 1.0pt}%
  \setlength{\belowdisplayskip}{4.6pt plus 1.5pt minus 1.0pt}%
  \setlength{\abovedisplayshortskip}{2.5pt plus 1.0pt minus 0.8pt}%
  \setlength{\belowdisplayshortskip}{3.5pt plus 1.0pt minus 0.8pt}%
}
\makeatother

\newtheoremstyle{prepplain}{3.8pt plus 1.0pt minus 1.0pt}{3.8pt plus 1.0pt minus 1.0pt}{\itshape}{}{\bfseries}{.}{0.5em}{}
\theoremstyle{prepplain}
\newtheorem{proposition}{Proposition}
\newtheorem{lemma}[proposition]{Lemma}
\ifdef{\AddToHook}{\AddToHook{env/lemma/begin}{\crefalias{proposition}{lemma}}}{}

\newtheoremstyle{prepremark}{4.5pt plus 1.0pt minus 1.0pt}{4.5pt plus 1.0pt minus 1.0pt}{\normalfont}{}{\itshape}{.}{0.5em}{}
\theoremstyle{prepremark}
\newtheorem{remark}{Remark}

\definecolor{skeletongray}{HTML}{F7F9FC}
\definecolor{skeletonborder}{HTML}{8A9BA8}
\definecolor{skeletonaccent}{HTML}{2C5282}
\definecolor{pebashade}{HTML}{EEF2FF}
\definecolor{pebataro}{HTML}{564E96}
\renewcommand{\algorithmiccomment}[1]{\hfill\textcolor{pebataro}{\{\hypersetup{allcolors=pebataro}#1\}}}

\newcommand{\hdr}[1]{\begin{tabular}[c]{@{\extracolsep{0pt}}c@{}}#1\end{tabular}}

\preptitlerunning{Predictive Energy-Based Attractors for Open-Ended Streaming Visual Memory}

\begin{document}

\twocolumn[
  \preptitle{Predictive Energy-Based Attractors for\texorpdfstring{\\}{ }%
    Open-Ended Streaming Visual Memory}

  \begin{prepauthorlist}
    \prepauthor{Qing Su}{uconn}
    \prepauthor{Jiaxin Yuan}{umd}
    \prepauthor{Shihao Ji}{uconn}
  \end{prepauthorlist}

  \prepaffiliation{uconn}{University of Connecticut, Storrs, CT, USA}
  \prepaffiliation{umd}{University of Maryland, College Park, MD, USA}

  \prepcorrespondingauthor{Qing Su}{qing.2.su@uconn.edu}
  \prepcorrespondingauthor{Jiaxin Yuan}{jyuan98@umd.edu}
  \prepcorrespondingauthor{Shihao Ji}{shihao.ji@uconn.edu}

  \prepkeywords{streaming visual memory, object-centric and scene-centric learning, long-horizon video understanding, self-supervised visual representation, associative memory}

  \vskip 0.11in
]

\printAffiliationsAndNotice{}

\input{sections/00_abstract}
\input{sections/01_intro}
\input{sections/02_related}
\input{sections/03_method}
\input{sections/04_analysis}

\input{sections/05_experiments}
\input{sections/06_conclusion}

\bibliography{references}
\bibliographystyle{preprint}

\newpage
\appendix
\onecolumn
\setlength{\parskip}{2.3pt plus 0.3pt minus 0.3pt}
\input{sections/07_appendix}

\end{document}

%% file: sections/00_abstract.tex
\begin{abstract}
Long-horizon perception from monocular RGB streams requires organizing observations online into persistent, content-addressable scene memories---without 3D sensors, camera pose, segmentation masks, or a preset scene count. Existing memory mechanisms face three structural bottlenecks: (i) competitive slot models fix the slot count under zero-sum softmax, diluting co-visible scenes and preventing quiescence on unseen places; (ii) flat key--value and Hopfield stores grow linearly as $O(T)$ without scene-level grouping or explaining away shared objects across scenes; and (iii) binding distinct co-occurring landmarks into a shared representation averages retrieved features into blurred ``feature soup.'' We introduce \textbf{Predictive Energy-Based Attractors (\texttt{PEBA})}, an $O(1)$-state streaming visual memory atop frozen backbone patches. Online, \texttt{PEBA} infers non-exclusive scene activations via gradient-free, closed-form relaxation of a \textbf{Noisy-OR Predictive Energy} and spawns new scene registers when unexplained visual surprise remains high. By decoupling \textbf{learned contextual place keys} and foreground weights from \textbf{frozen appearance values}, \texttt{PEBA} routes memory writes across multi-facet registers by visual similarity---preventing feature soup while waking dormant memories across long excursions---and trains its lightweight adapter self-supervised across video streams. Across indoor (\emph{ScanNet}, \emph{HM3D}, \emph{ScanNet++}), egocentric (\emph{EPIC-KITCHENS}), and urban driving (\emph{KITTI}) streams, diverse frozen visual backbones, and plug-and-play memory routing for \emph{SAM 2.1} and \emph{StreamVGGT}, \texttt{PEBA} consistently improves long-horizon revisit recall and downstream tracking and 3D consistency.
\end{abstract}

%% file: sections/01_intro.tex
\section{Introduction}
\label{sec:intro}

\begin{figure}[t]
  \centering
  \includegraphics[trim=10.0bp 5.6bp 2.2bp 5.4bp,clip,width=\columnwidth]{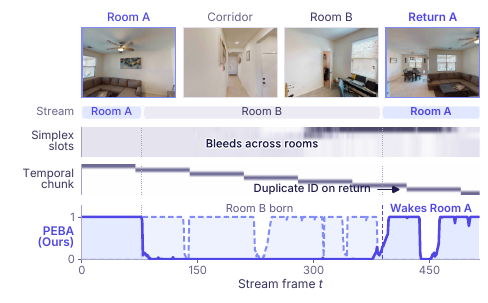}
  \caption{\textbf{Open-ended streaming visual memory from monocular RGB.} Fixed-count simplex slots bleed across rooms and memoryless temporal chunking spawns duplicate IDs on return, whereas \texttt{PEBA} sleeps dormant registers during excursions and wakes Room~A cleanly upon revisit.}
  \label{fig:teaser}
\end{figure}

Visual perception in physical environments arrives as an open-ended, partially observable video stream. Consider an agent or handheld camera walking from a living room through a hallway into a kitchen, then returning to the living room minutes later from a different angle. Modern visual and 3D foundation models---including self-supervised encoders~\cite{oquab2024dinov2,assran2025vjepa2}, promptable video segmenters~\cite{ravi2024sam2}, and feed-forward 3D Transformers~\cite{wang2025cut3r,zhuo2025streamvggt}---extract strong local features, yet remain bottlenecked by long-horizon memory. Sliding FIFO windows forget a scene once its frames are evicted, whereas an unbounded $O(T)$ token history scales linearly with time, dilutes attention across unrelated scenes, and lacks scene-level structure. What is missing is a self-organizing \textbf{streaming visual memory} that compresses monocular RGB online into persistent, content-addressable scene memories in $O(1)$ state---without depth, pose, masks, or a preset scene count.

Building such a memory exposes three failure modes in existing mechanisms (\cref{fig:teaser}).
\textbf{First, fixed-slot simplex competition corrupts novelty and co-visibility.} Slot models~\cite{locatello2020object,kipf2022conditional,seitzer2023bridging,zadaianchuk2023unsupervised} fix the slot count under zero-sum softmax: entering an unseen scene forces unit mass onto existing slots instead of quiescence, overwriting prior memories while splitting mass across co-visible scenes.
\textbf{Second, flat associative banks and temporal slicers fail revisit disambiguation.} Flat Hopfield and key--value stores~\cite{ramsauer2021hopfield,wu2022memorizing} match raw tokens independently without scene-level \textbf{explaining-away}---discounting shared objects once an active scene already accounts for them---so a similar chair in the kitchen falsely wakes the living room, while temporal chunking spawns duplicate IDs on every return.
\textbf{Third, contextual binding induces ``feature soup.''} A single scene contains many visually distinct landmarks (e.g., \emph{bed, lamp, window}). Averaging $K$ orthogonal landmark features into one slot vector shrinks each landmark's retrieval similarity to $1/\sqrt{K}$. Adding multiple sub-slots (facets) per scene still hits a \textbf{binding-vs-readout paradox}: to recognize the same room from different camera angles, \emph{bed}, \emph{lamp}, and \emph{window} need similar scene-level keys---yet if memory writes also route by those keys, all three objects blend equally into every facet, blurring facets back into $1/\sqrt{K}$ soup.

We resolve all three bottlenecks with \textbf{Predictive Energy-Based Attractors (\texttt{PEBA})}, an $O(1)$-state streaming visual memory atop frozen backbone patches (\cref{fig:arch}). \texttt{PEBA} models each discovered scene register as an independent \textbf{Noisy-OR generative cause} over foreground- and rarity-weighted patches. On each frame, \texttt{PEBA} infers non-exclusive scene activations via gradient-free, closed-form coordinate relaxation to minimize \textbf{visual surprise}---the weighted fraction of patches left unexplained by active memories---spawning a new register only when residual surprise remains high. Pairing \textbf{learned contextual place keys} with \textbf{frozen appearance values} enables \textbf{value-anchored multi-facet writes} and global readout, while training a lightweight adapter offline via cross-stream contrastive learning. Our contributions are fourfold:
\begin{itemize}
  \setlength{\parskip}{0pt}
  \setlength{\parsep}{0pt}
  \setlength{\itemsep}{2.0pt}
  \item \textbf{Noisy-OR Scene Inference \& Birth (\cref{sec:method_energy,sec:method_birth}):} Gradient-free, closed-form relaxation (\cref{prop:convergence}) that guarantees quiescence, explaining-away, and co-activation (\cref{prop:phase}), paired with surprise-gated scene birth (\cref{prop:birth}).
  \item \textbf{Value-Anchored Facets \& Cross-Stream SSL (\cref{sec:method_registers}):} Decoupled value-routed writes that prevent $1/\sqrt{K}$ feature soup (\cref{prop:antisoup}), false-positive-suppressed union readout (\cref{prop:union}), and collapse-free cross-stream InfoNCE (\cref{prop:collapse}).
  \item \textbf{3D-Grounded Streaming Evaluation (\cref{sec:experiments}):} Long-horizon revisit benchmarks from monocular RGB across \emph{ScanNet}, \emph{HM3D}, and \emph{ScanNet++}, five frozen backbones, and zero-shot egocentric (\emph{EPIC-KITCHENS}) and urban driving (\emph{KITTI}) loops.
  \item \textbf{Plug-and-Play Memory Routing (\cref{sec:exp_downstream}):} Zero-retraining $O(1)$ memory routing that accelerates \emph{SAM 2.1} by $2.8\text{--}3.1{\times}$ while cutting cross-scene hijacks by up to $84\%$, and achieves the lowest bounded-KV loop drift on \emph{StreamVGGT}.
\end{itemize}

%% file: sections/02_related.tex
\section{Related Work}
\label{sec:related}

\begin{table*}[t]
  \centering
  \caption{\textbf{Structural comparison of streaming visual and sequence memory mechanisms.} \texttt{PEBA} uniquely combines bounded $O(1)$ state, open-ended surprise-gated growth $M(t)$, non-exclusive $[0,1]^{M(t)}$ activation without test-time gradient descent, and value-anchored multi-facet registers that prevent $1/\sqrt{K}$ feature soup using monocular RGB alone.}
  \label{tab:related}
  \scriptsize
  \setlength{\tabcolsep}{6.5pt}
  \begin{tabularx}{\textwidth}{@{}Xccccc@{}}
    \toprule
    \textbf{Visual / Sequence Memory Family} & \hdr{\textbf{State}\\\textbf{Size}} & \hdr{\textbf{Open-Ended}\\\textbf{$M(t)$?}} & \hdr{\textbf{Non-Exclusive}\\\textbf{Activation?}} & \hdr{\textbf{Prevents $1/\sqrt{K}$}\\\textbf{Feature Soup?}} & \hdr{\textbf{Zero 3D/Pose \&}\\\textbf{Zero Test SGD?}} \\
    \midrule
    Competitive Slots (\emph{Slot Attn., SAVi, DINOSAUR}) & $O(K)$ & No (fixed $K$) & No ($\sum_g q_g {=} 1$) & No (slot mean) & Yes \\
    Flat KV / Hopfield (\emph{Modern Hopfield, Mem.\ Trans.}) & $O(T)$ & N/A (flat) & No explain-away & Yes (raw tokens) & Yes \\
    Fast-Weight / SSM (\emph{Mamba, TTT}) & $O(1)$ & No (monolithic) & No discrete $q_t$ & Implicit weights & Test grad / decay \\
    VOS Object Banks (\emph{XMem, SAM 2, SAM2Long}) & $O(N_{\text{obj}})$ & Per-object & Single-obj mask & Per-obj features & Yes \emph{(consumer)} \\
    3D / Spatial Memory (\emph{CUT3R, StreamVGGT, Memor}) & $O(T)$ / 3D & 3D metric / KV & Frustum overlap & Explicit 3D / KV & Needs 3D / pose \\
    \midrule
    \rowcolor{pebashade}
    \textbf{\texttt{PEBA} (Ours)} & \textbf{$O(1)$} & \textbf{Yes (surprise)} & \textbf{Yes ($[0,1]^{M(t)}$)} & \textbf{Yes (value facets)} & \textbf{Yes} \\
    \bottomrule
  \end{tabularx}
\end{table*}

\textbf{Slot Models \& Classical Priors.}
Slot Attention~\cite{locatello2020object} and its video/foundation-feature extensions (\emph{SAVi}~\cite{kipf2022conditional}, \emph{SlotFormer}~\cite{wu2023slotformer}, \emph{DINOSAUR}~\cite{seitzer2023bridging}, \emph{VideoSAUR}~\cite{zadaianchuk2023unsupervised}) enforce per-token softmax over a fixed slot bank, precluding open-ended growth, quiescence, and multi-landmark sharpness (\cref{tab:related}). Inspired by multiple-cause Noisy-OR models~\cite{saund1995multiple}, penalty- and vigilance-gated category creation (\emph{ART}~\cite{carpenter1987massively}, \emph{DP-means}~\cite{kulis2012revisiting}; per-image \emph{AdaSlot}~\cite{fan2024adaptive} lacks cross-frame state or quiescence), and appearance mapping (\emph{FAB-MAP}~\cite{cummins2008fabmap}), \texttt{PEBA} unifies $[0,1]^{M(t)}$ Noisy-OR relaxation and surprise birth with value-anchored multi-facet registers---preventing $1/\sqrt{K}$ feature soup by decoupling value-routed facets from learned place keys.

\textbf{Visual Encoders \& VOS Object Banks.}
Frozen SSL encoders~\cite{oquab2024dinov2,simeoni2025dinov3,assran2025vjepa2,zhai2023sigmoid,he2022masked} provide local frame features without persistent scene state. Supervised VOS buffers (\emph{STM}~\cite{oh2019video}, \emph{XMem}~\cite{cheng2022xmem}, \emph{SAM 2}~\cite{ravi2024sam2}, \emph{SAM2Long}~\cite{ding2024sam2long}) store mask features per prompted object and keep all $O(N_{\text{obj}})$ off-scene tracks awake; \texttt{PEBA} instead learns unsupervised scene registers that sleep off-scene \emph{SAM 2.1} tracks.

\textbf{Streaming 3D, Associative \& Fast-Weight Memory.}
Streaming 3D models (\emph{CUT3R}~\cite{wang2025cut3r}, \emph{VGGT}/\emph{StreamVGGT}~\cite{wang2025vggt,zhuo2025streamvggt}, \emph{Memor}~\cite{keetha2026memor}) require 3D/pose supervision and either append $O(T)$ view tokens or drift under sliding windows; \texttt{PEBA} routes $O(1)$ revisit KVs into \emph{StreamVGGT} from RGB alone. Flat $O(T)$ Hopfield banks~\cite{ramsauer2021hopfield,wu2022memorizing} lack scene explaining-away, while monolithic SSM and fast-weight states (\emph{Mamba}~\cite{gu2024mamba}, \emph{TTT}~\cite{sun2024learning}) fold all views into one shared state that decays or overwrites earlier scenes. Grounded in predictive coding~\cite{rao1999predictive}, \texttt{PEBA} partitions $O(1)$ state into discrete registers: only active scenes update, leaving dormant scenes frozen across excursions without test-time SGD.

%% file: sections/03_method.tex
\section{Method}
\label{sec:method}
\definecolor{pebasurprise}{HTML}{4F46E5}

\begin{figure*}[t]
  \centering
  \includegraphics[trim=9.4bp 6.0bp 11.6bp 1.8bp,clip,width=\textwidth]{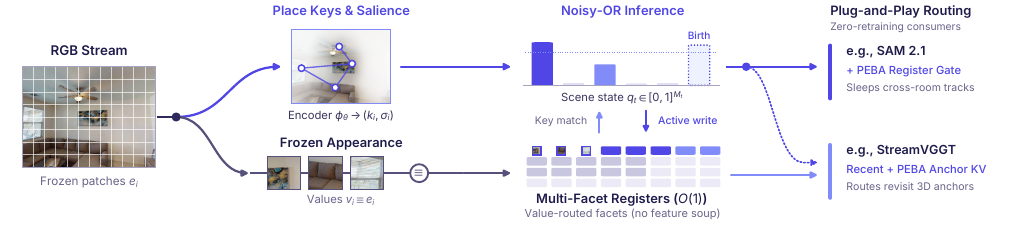}
  \caption{\textbf{Causal $O(1)$ \texttt{PEBA} architecture and plug-and-play routing (left to right).} Frozen RGB patches $e_i$ map to contextual \emph{place keys} and \emph{salience} $(k_i, \sigma_i)$ via $\phi_\theta$ (top) while keeping \emph{visual values} $v_i \equiv e_i$ frozen (bottom). Key matches drive closed-form Noisy-OR relaxation of scene activations $q_t \in [0, 1]^{M_t}$ and surprise-gated \emph{Birth}, while active writes route across register facets by frozen value similarity to prevent feature soup. Downstream, \texttt{PEBA}'s $O(1)$ registers plug into frozen consumers without retraining---sleeping off-scene object tracks in \emph{SAM 2.1} and routing revisit 3D anchors into \emph{StreamVGGT}.}
  \label{fig:arch}
\end{figure*}

\texttt{PEBA} separates \textbf{gradient-free online memory} from \textbf{offline self-supervised learning} (\cref{fig:arch,alg:peba}). Online, as each RGB frame arrives, \texttt{PEBA} maps frozen backbone patches to keys, values, and weights (\cref{sec:method_tokens}), infers which stored scene registers explain the view (\cref{sec:method_energy}), spawns a new register if the view remains unexplained (\cref{sec:method_birth}), and updates only the active registers (\cref{sec:method_registers}). Offline, \texttt{PEBA}'s lightweight key/weight adapter is trained through this memory loop by predicting held-out views (\cref{sec:method_registers}).

\subsection{Patch Representation: Values, Keys \& Weights}
\label{sec:method_tokens}
Recognizing scenes from a monocular RGB stream requires grouping co-occurring landmarks into a shared context without blurring their individual appearances or flooding memory with repetitive background. At each frame $t$, a frozen visual backbone extracts $N$ unit-normalized patch embeddings $e_i \in \mathbb{S}^{d_v - 1}$ at 2D grid positions $p_i$, from which \texttt{PEBA} forms three representations per patch:
\begin{enumerate}
  \setlength{\itemsep}{2pt}
  \setlength{\parskip}{0pt}
  \item \textbf{Frozen appearance value ($v_i \equiv e_i$):} preserves sharp, drift-free visual detail for downstream retrieval.
  \item \textbf{Contextual place key ($k_i \in \mathbb{S}^{d_k - 1}$):} binds co-occurring landmarks into a shared scene representation, predicted by a lightweight Transformer adapter $\phi_\theta$ attending across the frame's patches and their 2D spatial layout (\cref{app:arch}).
  \item \textbf{Foreground-rarity weight ($w_i(t)$, \mbox{$\textstyle\sum_{i=1}^N w_i(t){=}1$}):} suppresses ubiquitous background surfaces (e.g., walls, floors, road, or sky) via $w_i(t) \propto \sigma_i\,\iota_i(t)$, combining a \textbf{salience gate} $\sigma_i > 0$ predicted by $\phi_\theta$ (down-weighting generic structural clutter from single-frame context) with a parameter-free \textbf{online rarity score} $\iota_i(t)$ tracked on frozen $e_i$ (\cref{app:arch}).
\end{enumerate}

\subsection{Scene Inference via Noisy-OR Energy Relaxation}
\label{sec:method_energy}
Given the incoming frame's patch keys and weights $\{(k_i, w_i)\}_{i=1}^N$, \texttt{PEBA} next infers which stored scenes explain the current view---allowing memory to activate \emph{no} stored scene on an unseen place, or \emph{multiple} scenes simultaneously when contexts overlap. Up to step $t - 1$, \texttt{PEBA} holds a bank $\mathcal{M}_{t-1}$ of $M_{t-1}$ discovered \textbf{scene registers} ($M_0 = 0$), and scene inference solves for an activation vector $q = (q_1, \dots, q_{M_{t-1}}) \in [0, 1]^{M_{t-1}}$, where $q_g = 0$ leaves register $g$ dormant and $q_g = 1$ marks it fully active. Rather than collapsing an entire scene into one vector, each register $g$ stores \textbf{up to} $L$ unit key--value \textbf{facets} $\{(K_{g,\ell}, V_{g,\ell})\}_{\ell \in \mathcal{L}_g}$ capturing distinct landmarks observed in that scene, along with each facet's observed frequency $\hat{p}_{g,\ell} \in (0, 1]$ (the smoothed fraction of scene $g$'s visits in which facet $\ell$ was matched; \cref{app:arch}).

\textbf{Scene--patch key resonance.}
To test whether stored scene $g$ accounts for incoming RGB patch $i$, we compare the patch's place key $k_i$ against scene $g$'s facet keys. Soft-pooling across $\mathcal{L}_g$ (weighted by $\hat{p}_{g,\ell}$) lets patch $i$ match its closest stored landmark in scene $g$:
\[
  s_{g,i} = \sum_{\ell \in \mathcal{L}_g} \alpha_{g,\ell}(i)\, K_{g,\ell}^\top k_i, \qquad
  \alpha_{g,\ell}(i) \propto \hat{p}_{g,\ell} e^{\beta K_{g,\ell}^\top k_i}.
\]
Shifting and clamping above a cosine floor $s_0$ via $\Pi_{[0,1]}(u) = \min(1, \max(0, u))$ then suppresses weak incidental matches to exact zero, yielding key resonance $r_g(i) \in [0, 1]$ (constants in Table~\ref{tab:hyperparams}):
\begin{equation}
  r_g(i) = \Pi_{[0,1]}\!\left(\frac{s_{g,i} - s_0}{1 - s_0}\right).
  \label{eq:resonance}
\end{equation}

\textbf{Noisy-OR predictive energy and coordinate update.}
Instead of forcing registers to compete on a probability simplex ($\sum_g q_g = 1$), we model each register $g$ as an independent \textbf{Noisy-OR cause} that explains frame patch $i$ with probability $q_g r_g(i)$. Under independent causes, patch $i$ goes \emph{unexplained} by all stored scenes with probability $\prod_{g=1}^{M_{t-1}}(1 - q_g r_g(i))$: as soon as any active scene strongly matches patch $i$, this residual drops near zero. Summing across the frame with weights $w_i$ gives the unexplained \textbf{visual surprise} \textcolor{pebasurprise}{$E_{\text{res}}(q)$}. To explain the view while keeping weakly supported scenes off and activations well-conditioned, \texttt{PEBA} minimizes \textcolor{pebasurprise}{$E_{\text{res}}(q)$} with $\ell_1$ sparsity ($\lambda > 0$) and $\ell_2$ damping ($\rho > 0$):
\begin{equation}
  F(q) = {\color{pebasurprise}\underbrace{\color{black}\sum_{i=1}^{N} w_i \prod_{g=1}^{M_{t-1}}\!\big(1 - q_g r_g(i)\big)}_{\color{pebasurprise}\mathbf{E_{\text{res}}(q)}\text{: unexplained surprise}}} + \lambda\|q\|_1 + \frac{\rho}{2}\|q\|_2^2.
  \label{eq:energy}
\end{equation}
Minimizing expected residual $E_{\text{res}}(q)$ directly---rather than Noisy-OR negative log-likelihood (\cref{app:outlier})---brings two decisive advantages: a single unexplainable outlier patch cannot blow up the loss, and $E_{\text{res}}(q)$ is \emph{linear} in each coordinate $q_g$ when the remaining activations are held fixed. Combined with $\frac{\rho}{2} q_g^2$, each single-register subproblem reduces to an exact 1D quadratic on $[0, 1]$, giving the closed-form Gauss--Seidel update
\begin{equation}
  q_g \leftarrow \Pi_{[0,1]}\!\Big(\tfrac{1}{\rho}\Big(\sum_{i} w_i r_g(i)\,\smashoperator{\prod_{h \ne g}}(1 - q_h r_h(i)) - \lambda\Big)\!\Big).
  \label{eq:update}
\end{equation}
Equation~\eqref{eq:update} has a direct physical reading: register $g$ is driven only by patches that match $g$ \emph{and} remain unexplained by other active scenes. Once an active scene $h$ already accounts for a shared object ($1 - q_h r_h(i) \approx 0$), that shared patch stops driving lookalike scenes (\textbf{explaining-away}), whereas landmarks unique to $g$ pass through undiminished. Although $F(q)$ is not jointly convex, cycling update~\eqref{eq:update} across registers lowers $F(q)$ monotonically:

\begin{proposition}[Fast Monotonic Energy Relaxation]
\label{prop:convergence}
For fixed normalized weights $w_i \ge 0$ ($\sum_i w_i = 1$), $r_g(i) \in [0, 1]$, $\lambda \ge 0$, and $\rho > 0$, $F$ is $\rho$-strongly convex in each coordinate $q_g$ with unique minimizer~\eqref{eq:update}. Every cyclic sweep satisfies $F(q^{(k+1)}) \le F(q^{(k)}) - \frac{\rho}{2}\|q^{(k+1)} - q^{(k)}\|_2^2$ and converges to a single KKT attractor $q^* \in [0, 1]^{M_{t-1}}$.
\end{proposition}

Initializing at $\mathbf{0}$, \texttt{PEBA} runs $K_{\text{relax}}$ sweeps per frame to obtain the relaxed activations $q_t$. Unlike simplex slots ($\sum_g q_g = 1$, \cref{app:proofs}), which assign unit mass on unseen views and split mass across co-visible scenes, relaxation on $[0, 1]^{M_{t-1}}$ admits three clean regimes---characterized for two registers via total match $R_g \triangleq \sum_i w_i r_g(i)$ and shared match $S_{gh} \triangleq \sum_i w_i r_g(i) r_h(i)$:

\begin{proposition}[Quiescence, Explaining-Away \& Non-Dilution]
\label{prop:phase}
For two registers with $R_g \ge R_h$ and $S_{gh} < \rho$, minimizing $F$ on $[0, 1]^2$ yields: (i) \emph{novelty quiescence}, $q_g^* = q_h^* = 0 \iff R_g \le \lambda$; (ii) \emph{1-sweep explaining-away}, $q_g^* > 0,\; q_h^* = 0 \iff R_h - S_{gh} q_g^* \le \lambda$; and (iii) \emph{undiluted co-activation}, $q_g^*, q_h^* > 0$ when each register's unshared evidence exceeds $\lambda$.
\end{proposition}

\subsection{Open-Ended Scene Birth from Residual Surprise}
\label{sec:method_birth}
Novelty quiescence directly enables open-ended scene growth: when the stream enters an unseen place, existing registers stay off ($q_t \approx \mathbf{0}$), leaving visual surprise $E_{\text{res}}(q_t)$ near $1$. To decide when high residual surprise warrants creating a new register---rather than reacting to minor noise such as transient blur or an occluder---we charge a minimum-description-length (MDL) complexity cost $\Lambda_{\text{birth}} \ge \rho / 2$ per register and ask when spawning a new register seeded on the unexplained patches ($r_{\text{new}}(i) \equiv 1$) lowers total penalized energy:

\begin{proposition}[Surprise-Gated Scene Birth]
\label{prop:birth}
Under penalized energy $\tilde{F}(M, q) = F_M(q) + \Lambda_{\text{birth}} M$ with $\Lambda_{\text{birth}} \ge \rho / 2$, spawning a unit-seeded register lowers $\tilde{F}$ if and only if $E_{\text{res}}(q^*) > \gamma_{\text{birth}} \triangleq \Lambda_{\text{birth}} + \lambda + \rho / 2$, at which point its optimal activation jumps directly from $0$ to $q_{\text{new}}^* = 1$.
\end{proposition}

Accordingly, whenever $M_{t-1} = 0$ (frame $1$) or $E_{\text{res}}(q_t) > \gamma_{\text{birth}}$, \texttt{PEBA} spawns register $M_t = M_{t-1} + 1$ with $q_{t, M_t} = 1$ (otherwise $M_t = M_{t-1}$), merging the closest register pair only if $M_t$ hits a hardware memory cap $M_{\max}$ to guarantee $O(1)$ state (\cref{app:arch}).

\subsection{Value-Anchored Writes, Union Readout \& Self-Supervision}
\label{sec:method_registers}
\begin{figure*}[t]
  \centering
  \includegraphics[width=\textwidth]{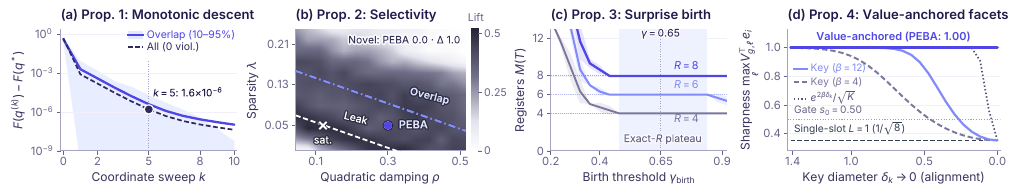}
  \caption{\textbf{Controlled streaming verification of Propositions~\ref{prop:convergence}--\ref{prop:antisoup}} (\cref{sec:analysis,app:synthetic}). \textbf{(a)} Relaxation lowers energy monotonically on every sweep, reaching gap $1.6{\times}10^{-6}$ by $k{=}5$. \textbf{(b)} Heatmap shading (\texttt{Lift}) measures true boundary co-activation minus false lookalike activation across $(\rho, \lambda)$, matching Proposition~\ref{prop:phase}'s regimes---low-$\rho$ saturation (\texttt{sat.}), lookalike leakage (\texttt{Leak}), and clean co-activation (\texttt{Overlap})---while on unseen scenes (\texttt{Novel}) \texttt{PEBA} stays quiet ($0.0$) whereas simplex slots ($\Delta$) force unit mass ($1.0$). \textbf{(c)} Final discovered register count $M(T)$ matches the true number of scenes $R \in \{4, 6, 8\}$ across a wide $\gamma_{\text{birth}}$ plateau around $0.65$. \textbf{(d)} As intra-scene keys align ($\delta_k{\to}0$), value-anchored facets retain $1.00$ landmark sharpness, whereas key-routed facets collapse below $e^{2\beta\delta_k}/\sqrt{K}$ toward single-slot soup ($1/\sqrt{8}{\approx}0.354$, below readout gate $s_0^{\text{read}}{=}0.50$).}
  \label{fig:theory}
\end{figure*}

\begin{algorithm}[t]
  \caption{Causal Streaming \texttt{PEBA} Inference \& Write (constants in Table~\ref{tab:hyperparams})}
  \label{alg:peba}
  \footnotesize
  \begin{algorithmic}[1]
    \STATE \textbf{Input:} $N$ frozen RGB patch embeddings $\{e_i, p_i\}_{i=1}^{N}$ per frame; register bank $\mathcal{M}_{t-1}$ ($M_0 = 0$)
    \FOR{frame $t = 1, 2, \dots$}
      \STATE $(k_i, \sigma_i) \leftarrow \phi_\theta(\{e_j, p_j\})$; \; $w_i \propto \sigma_i\,\iota_i(e_i)$ \COMMENT{$v_i \equiv e_i$}
      \STATE $r_g(i) \leftarrow \text{KeyResonance}\big(k_i, \{K_{g,\ell}, \hat{p}_{g,\ell}\}_{\ell \in \mathcal{L}_g}\big)$ \COMMENT{Eq.~\eqref{eq:resonance}}
      \STATE $q_t \leftarrow \mathbf{0}$; \textbf{for} $K_{\text{relax}}$ sweeps: update $q_g$ via~\eqref{eq:update} \COMMENT{no grad}
      \IF{$M_{t-1} = 0$ \textbf{or} $E_{\text{res}}(q_t) > \gamma_{\text{birth}}$}
        \STATE Spawn $M_t \leftarrow M_{t-1} + 1$ with $q_{t, M_t} \leftarrow 1$ \COMMENT{Prop.~\ref{prop:birth}}
        \STATE \textbf{if} $M_t > M_{\max}$ \textbf{then} merge closest register pair
      \ENDIF
      \STATE For active $q_{t,g} > 0$: update matched facets ($V_{g,\ell}^\top e_i \ge s_{\text{cons}}$) via~\eqref{eq:consolidate}, update $\hat{p}_{g,\ell}$, and recruit novel patches ($< \tau_{\text{new}}$) up to $L$
    \ENDFOR
  \end{algorithmic}
\end{algorithm}

Once inference and birth yield $q_t \in [0, 1]^{M_t}$, \texttt{PEBA} updates \textbf{only active registers} ($q_{t,g} > 0$); dormant registers ($q_{t,g} = 0$, kept off on lookalike scenes by explaining-away) remain untouched, preventing drift across long excursions.

\textbf{Decoupling value writes from key inference.}
Updating an active register's $L$ facets faces a fundamental \textbf{binding-vs-readout tension}. Suppose a scene contains $K$ visually distinct landmarks (e.g., \emph{bed, lamp, window}, or \emph{intersection sign, storefront, crosswalk}). To recognize the scene across viewpoint changes, $\phi_\theta$ pulls co-occurring landmarks toward a shared place key ($\delta_k \triangleq \max_{i,j}\|k_i - k_j\|_2 \to 0$). If memory writes \emph{also} routed patches across facets using keys, all $K$ landmarks would blend uniformly into every facet---averaging stored appearance vectors toward blurred $1 / \sqrt{K}$ ``feature soup'' that falls below readout floor $s_0^{\text{read}}$.

\texttt{PEBA} resolves this by routing writes strictly by \textbf{frozen appearance similarity}: within each active register $g$, incoming patch $i$ assigns weight $a_{g,\ell,i} = \operatorname{softmax}_{\ell \in \mathcal{L}_g}(\beta V_{g,\ell}^\top e_i)$ across matched facets ($V_{g,\ell}^\top e_i \ge s_{\text{cons}}$). Forming the unit-normalized weighted averages $\bar{e}_{g,\ell}$ and $\bar{k}_{g,\ell}$ of patch values $e_i$ and keys $k_i$ routed to facet $\ell$ (weighted by $a_{g,\ell,i}$ and $w_i$; \cref{app:arch}), each matched facet updates via spherical moving average with count-damped step size $\eta_{g,\ell} \in (0, 1]$:
\begin{equation}
  \begin{aligned}
    V_{g,\ell} &\leftarrow \operatorname{norm}\!\big((1 - \eta_{g,\ell}) V_{g,\ell} + \eta_{g,\ell} \bar{e}_{g,\ell}\big), \\
    K_{g,\ell} &\leftarrow \operatorname{norm}\!\big((1 - \eta_{g,\ell}) K_{g,\ell} + \eta_{g,\ell} \bar{k}_{g,\ell}\big),
  \end{aligned}
  \label{eq:consolidate}
\end{equation}
while unmatched facets keep $\eta_{g,\ell} = 0$ (so currently out-of-view landmarks do not drift) and each facet's appearance rate $\hat{p}_{g,\ell} \in (0, 1]$ updates as the smoothed fraction of register $g$'s active frames on which facet $\ell$ was matched (\cref{app:arch}). Patches below $s_{\text{cons}}$ on all existing facets recruit a new facet up to capacity $L$ (\cref{alg:peba}).

\begin{proposition}[Preventing Visual ``Feature Soup'' via Value-Anchored Facets]
\label{prop:antisoup}
For $K \ge 2$ orthonormal frozen landmarks $\{e_1, \dots, e_K\} \subset \mathbb{S}^{d_v - 1}$: (i) any single-vector slot ($L = 1$) has worst-case recall $\le 1 / \sqrt{K}$; (ii) for \emph{any} $L \ge 1$, routing writes by \emph{key} softmax collapses every stationary facet below $e^{2\beta\delta_k} / \sqrt{K} \to 1 / \sqrt{K}$ as keys align ($\delta_k \to 0$); whereas (iii) routing writes by \emph{frozen value} softmax ($L \ge K,\; \beta \ge 2\ln(3K)$) preserves $\max_{\ell \in \mathcal{L}_g} (V_{g,\ell}^{(t)})^\top e_i \ge 12 / 13 > 0.923$ for all $t \ge 0$, even at exact key alignment $\delta_k = 0$ (\cref{app:proofs}).
\end{proposition}

\textbf{Union-register readout.}
To score how well a candidate patch $e \in \mathbb{S}^{d_v - 1}$ is retrieved by current scene activations $q_t$, \texttt{PEBA} combines active registers via Noisy-OR, gated above $s_0^{\text{read}}$ by $g_{\text{sim}}(e) = \Pi_{[0,1]}\!\big((\max_{h,\ell} V_{h,\ell}^\top e - s_0^{\text{read}}) / (1 - s_0^{\text{read}})\big)$ and weighted by a \textbf{union softmax} $w^{\text{union}}_{g,\ell}(e) = \operatorname{softmax}_{(h,\ell)\text{ valid}}(\beta V_{h,\ell}^\top e)$ normalized across \textbf{all valid facets of all registers}:
\begin{equation}
  \hat{y}_e(q_t) = 1 - \prod_{g=1}^{M_t}\!\Big(1 - q_{t,g}\, g_{\text{sim}}(e)\,\smashoperator{\sum_{\ell \in \mathcal{L}_g}}\hat{p}_{g,\ell}\, w^{\text{union}}_{g,\ell}(e)\Big).
  \label{eq:readout}
\end{equation}
Normalizing across the global facet union rather than \emph{within} each register is critical: per-register normalization forces an active scene's internal weights to sum to $1$ even on a landmark belonging exclusively to a dormant scene, creating an $\Omega(1)$ false-positive floor that union normalization suppresses exponentially to $O(L_g e^{-\beta c_{\text{margin}}})$ (\cref{prop:union}). Much like dot-product attention, \texttt{PEBA}'s relaxation-and-readout pipeline~\eqref{eq:resonance}--\eqref{eq:readout} is a \textbf{closed-form, differentiable memory operator} parameterized through $\phi_\theta$: it runs out-of-the-box on raw frozen features ($k_i \equiv e_i,\; \sigma_i \equiv 1$) as a training-free variant (\textbf{\texttt{PEBA-TF}}), and sharpens when $\phi_\theta$ is trained offline.

\textbf{Offline self-supervised learning and collapse prevention.}
Offline, we train $\phi_\theta$ via truncated BPTT (with straight-through leaky clamping on $\Pi_{[0,1]}$; \cref{lem:leaky}) over minibatches of $B$ streams from physically disjoint environments $b \in \{1, \dots, B\}$ (e.g., separate buildings, kitchens, or routes). At query frame $t$ of stream $b$ (\emph{before} writing frame $t$), memory scores held-out positive patches $e_+$ from stream $b$ (masked regions and cycle-consistent revisit patches; \cref{app:arch}) against negative patches $e_- \in \mathcal{N}_t$ drawn from the other streams $b' \ne b$ (plus distant frames).

Scoring cross-stream negatives solely against stream $b$'s own bank $\mathcal{M}^{(b)}_{t-1}$, however, creates a subtle \textbf{constant-collapse trap}: because visual values are frozen, a distractor patch $e_-$ from an unrelated stream $b' \ne b$ matches no visual facet in $\mathcal{M}^{(b)}_{t-1}$, so $g_{\text{sim}}(e_-) = 0$ and $\hat{y}_{e_-}(q_t) = 0$ \emph{regardless of $\phi_\theta$}---letting a collapsed constant adapter ($\phi_\theta(\cdot) \equiv c$) incur no contrastive penalty on cross-stream distractors. We close this loophole by pooling the other streams' pre-query registers into a \textbf{cross-stream competitor bank} $\mathcal{C}_{b,t} \triangleq \bigcup_{b' \ne b} \mathcal{M}^{(b')}_{t-1}$ (which \emph{does} store the visual landmarks of streams $b' \ne b$), running relaxation~\eqref{eq:update} on frame $t$'s keys against $\mathcal{C}_{b,t}$ at a stricter floor $s_0^{\text{null}} < s_0$ to obtain competitor activations $q_{\text{comp}}$, and evaluating readout~\eqref{eq:readout} on $\mathcal{C}_{b,t}$ as $\hat{y}^{\text{comp}}_{e_-}(q_{\text{comp}})$. Taking $\hat{y}^{\text{null}}_{e_-} \triangleq \max\!\big(\hat{y}_{e_-}(q_t),\; \hat{y}^{\text{comp}}_{e_-}(q_{\text{comp}})\big)$ defines the InfoNCE objective:
\begin{equation}
  \mathcal{L}_{\text{pred}} = -\ln\frac{e^{\hat{y}_{e_+}(q_t) / \tau_{\text{nce}}}}{e^{\hat{y}_{e_+}(q_t) / \tau_{\text{nce}}} + \sum_{e_- \in \mathcal{N}_t} e^{\hat{y}^{\text{null}}_{e_-} / \tau_{\text{nce}}}}.
  \label{eq:loss}
\end{equation}
When $\phi_\theta$ separates environments, stream $b$'s keys fail to match $\mathcal{C}_{b,t}$, keeping $q_{\text{comp}} = \mathbf{0}$ and $\hat{y}^{\text{comp}}_{e_-} = 0$; if $\phi_\theta$ collapses toward a constant key, frame $t$'s keys falsely wake $\mathcal{C}_{b,t}$ and light up cross-stream distractors:

\begin{proposition}[Collapse Prevention via Cross-Stream InfoNCE]
\label{prop:collapse}
Under self-bank-only scoring, frozen value gating zeros cross-stream distractors, making constant-key collapse ($\phi_\theta \equiv c$) globally optimal. Scoring negatives via $\hat{y}^{\text{null}}_{e_-}$ against $\mathcal{C}_{b,t}$ at $s_0^{\text{null}} < s_0$ wakes a collapsed competitor ($q_{\text{comp}}^* = 1$ on the leading register) so cross-stream distractors incur a strictly positive InfoNCE penalty---rendering constant collapse strictly suboptimal relative to an environment-separable adapter $\theta^*$ ($\mathcal{L}_{\text{pred}}(c) > \mathcal{L}_{\text{pred}}(\theta^*)$; explicit gap bound in \cref{app:proofs}) with zero within-stream false negatives from $\mathcal{C}_{b,t}$.
\end{proposition}

%% file: sections/04_analysis.tex
\section{Controlled Verification of Propositions 1--4}
\label{sec:analysis}

Before evaluating on real video, we test Propositions~\ref{prop:convergence}--\ref{prop:antisoup} on a controlled synthetic round-trip stream of $R$ scenes with $K{=}8$ orthonormal landmarks per scene, background tokens in $85\%$ of frames, no persistent token IDs, and tunable intra-scene key diameter $\delta_k \in [0, \sqrt{2}]$ (Table~\ref{tab:synth_results}). \cref{fig:theory}a--d confirms fast monotonic energy descent, $(\rho,\lambda)$ phase selectivity with novelty quiescence, plateau-stable scene birth across unknown $R$, and immunity of value-anchored facets to $1/\sqrt{K}$ key-alignment soup.

\input{tables/tab2_main_test16}

%% file: tables/tab2_main_test16.tex
\begin{table*}[t]
  \centering
  \caption{\textbf{Primary held-out streaming visual memory benchmark} ($8\times 12$ monocular \emph{DINOv2} RGB patches; no depth, pose, tracker IDs, or masks). Evaluates the single \texttt{PEBA} checkpoint (selected by self-supervised training loss) on the held-out \emph{ScanNet} and \emph{HM3D} test split and zero-shot across $49$ official \emph{ScanNet++} validation scenes (baseline details in \cref{app:baselines}; full sub-splits in Tables~\ref{tab:app_scannetpp}--\ref{tab:app_dev16}).}
  \label{tab:main_test16}
  \scriptsize
  \setlength{\tabcolsep}{4.1pt}
  \begin{tabularx}{\textwidth}{@{}Xc ccc cccc cc@{}}
    \toprule
    & & \multicolumn{3}{c}{\textbf{ScanNet (Held-Out)}} & \multicolumn{4}{c}{\textbf{HM3D Multi-Room (Held-Out)}} & \multicolumn{2}{c}{\textbf{ScanNet++ (Val-49, ZS)}} \\
    \cmidrule(lr){3-5} \cmidrule(lr){6-9} \cmidrule(lr){10-11}
    \textbf{Streaming Memory Method} & \textbf{Params} & \hdr{\textbf{Scene}\\\textbf{F1$\uparrow$}} & \hdr{\textbf{Dorm.}\\\textbf{R@10$\uparrow$}} & \hdr{\textbf{$\ge$150f}\\\textbf{R@10$\uparrow$}} & \hdr{\textbf{Scene}\\\textbf{F1$\uparrow$}} & \hdr{\textbf{Dorm.}\\\textbf{R@10$\uparrow$}} & \hdr{\textbf{Lookalike}\\\textbf{AUROC$\uparrow$}} & \hdr{\textbf{Revisit}\\\textbf{Margin$\uparrow$}} & \hdr{\textbf{Pool}\\\textbf{R@10$\uparrow$}} & \hdr{\textbf{Macro}\\\textbf{R@10$\uparrow$}} \\
    \midrule
    \emph{Temporal Chunking ($W{=}70$)} & \emph{0} & \emph{0.528} & --- & --- & \emph{0.445} & --- & \emph{0.500} & \emph{$-0.084$} & --- & --- \\
    \emph{Dynamic Slot Patches ($L{=}1$)} & \emph{0} & \emph{0.450} & --- & --- & \emph{0.440} & --- & \emph{0.628} & \emph{$-0.118$} & --- & --- \\
    \midrule
    Global Recency (flat) & 0 & --- & 0.585 & 0.062 & --- & 0.242 & --- & --- & 0.372 & 0.435 \\
    Flat Modern Hopfield~\cite{ramsauer2021hopfield} & 0 & --- & 0.491 & 0.375 & --- & 0.218 & 0.619\textsuperscript{\dag} & --- & 0.420 & 0.493 \\
    \textbf{\texttt{PEBA-TF} (Training-Free, Ours)} & \textbf{0} & 0.549 & 0.620 & 0.375 & 0.390 & 0.310 & 0.663 & $+0.142$ & 0.486 & 0.568 \\
    \rowcolor{pebashade}
    \textbf{\texttt{PEBA} (Ours)} & \textbf{1.41M} & \textbf{0.574} & \textbf{0.673} & \textbf{0.562} & 0.433 & \textbf{0.348} & \textbf{0.751} & $\mathbf{+0.219}$ & \textbf{0.529} & \textbf{0.613} \\
    \bottomrule
  \end{tabularx}
  \vspace{1pt}
  {\scriptsize \raggedright \textsuperscript{\dag}Raw frozen \emph{DINOv2} cosine AUROC.\par}
\end{table*}

%% file: sections/05_experiments.tex
\section{Streaming Visual Experiments}
\label{sec:experiments}

\begin{figure*}[t]
  \centering
  \includegraphics[width=\textwidth]{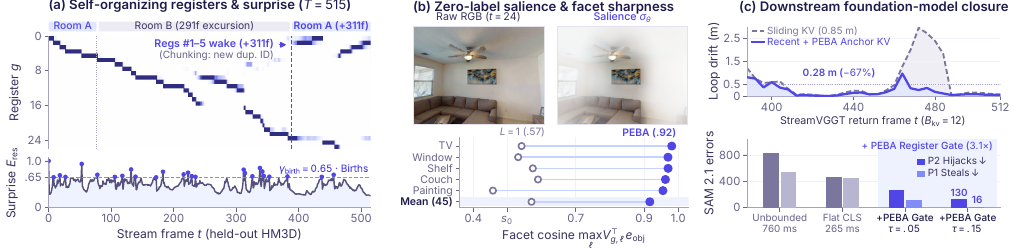}
  \caption{\textbf{Real-stream self-organization, salience, and downstream routing on held-out streams.} \textbf{(a)} On a $515$-frame held-out \emph{HM3D} round-trip (\texttt{Room A} $\to 291\text{f}$ \texttt{Room B} excursion $\to$ return at $+311\text{f}$), visual surprise $E_{\text{res}}$ spawns registers above $\gamma_{\text{birth}}{=}0.65$ and wakes \texttt{Room A} registers \texttt{\#1--5} upon return (where temporal chunking spawns a duplicate ID). \textbf{(b)} Learned salience fades bare walls and ceilings ($t{=}24$), while $L{=}64$ value-anchored facets retain $0.92$ mean landmark cosine vs.\ $0.57$ for single-vector $L{=}1$ (readout floor $s_0^{\text{read}}{=}0.50$). \textbf{(c)} \emph{Top:} \texttt{Recent + PEBA Anchor KV} cuts \emph{StreamVGGT} ($B_{\text{kv}}{=}12$) return loop drift by $67\%$ ($0.85{\to}0.28\text{ m}$; held-out mean $0.534{\to}0.351\text{ m}$, \cref{tab:downstream}B). \emph{Bottom:} \texttt{+ PEBA Register Gate} ($\tau{=}0.15, 3.1{\times}$ faster) cuts \emph{SAM 2.1} multi-room arrival hijacks (\texttt{P2}: $826{\to}130$) and opening-room VOS steals (\texttt{P1}: $537{\to}16$, Table~\ref{tab:app_f5}A; 4-domain rollouts in Figure~\ref{fig:app_strips}).}
  \label{fig:rollout}
\end{figure*}

\subsection{Datasets, Splits \& Evaluation Metrics}
\label{sec:exp_setup}

\textbf{Datasets, Splits \& Protocol.}
By default, each frame is encoded into $N = 96$ ($8 \times 12$) frozen \emph{DINOv2} ViT-L/14 patches (\cref{sec:exp_generality} evaluates four additional backbones). We instantiate $\phi_\theta$ as a 2-layer Transformer adapter (\cref{app:arch}) and train it on $72$ \emph{HM3D} walkthroughs ($36\text{K}$ RGB frames) for our primary model, controlled ablations, and $5$-seed stability analysis, while \cref{sec:exp_generality} scales training up to \textbf{$565$ real \emph{ScanNet} spaces ($1{,}201$ scans)}. Strictly scene-disjoint evaluation---with zero physical space shared with training---spans \textbf{$91$ long-horizon streams ($57.8\text{K}$ frames; \cref{app:metrics})}: a $16$-stream development split for ablations, a $16$-stream held-out test split (\emph{ScanNet}~\cite{dai2017scannet} and \emph{HM3D}~\cite{ramakrishnan2021hm3d}), \textbf{$49$ official \emph{ScanNet++} validation scenes ($35.5\text{K}$ frames)}, and \textbf{$10$ zero-shot \emph{EPIC-KITCHENS} and \emph{KITTI} loops}.

\textbf{Two-Level Evaluation (\cref{app:metrics}).}
Because short-clip slot benchmarks do not test long-horizon revisits, we pair two complementary evaluation levels:
(1) \textbf{Intrinsic 3D-Grounded Memory Probes:}
\emph{Scene F1 / NMI} scores 1-to-1 Hungarian F1 and NMI of the dominant active register ($\arg\max_g q_{t,g}$) against ground-truth 3D rooms, GPS road cells, or 3D workstation zones.
\emph{Dormant R@10 (${\ge}150\text{f}$)} tests context-driven object recall after absences by masking all patches overlapping a returning 3D object's 2D bounding box \emph{before} inferring $q_t$ (preventing trivial self-matching) and scoring Recall@10 from dormant memory via readout~\eqref{eq:readout}.
\emph{Lookalike AUROC} tests whether scene activation profiles separate same-scene vs.\ cross-scene visits of distinct same-category objects (e.g., two chairs; memoryless \emph{Temporal Chunking} $= 0.500$), paired with \emph{Revisit Margin} (activation cosine on true returns minus excursions) and \emph{Duplicate Birth Rate} (\texttt{Dup\%$\downarrow$} on returns).
(2) \textbf{Extrinsic Downstream Metrics (\cref{sec:exp_downstream}):} Multi-object tracking and VOS metrics (\texttt{IDF1}~\cite{ristani2016performance}, \texttt{HOTA}/\texttt{AssA}~\cite{luiten2021hota}, \texttt{IDSW}~\cite{bernardin2008evaluating}, $\mathcal{J}$~\cite{ponttuset2017davis}) on \emph{SAM 2.1}, and 3D odometry and geometry metrics (\texttt{ATE}~\cite{sturm2012benchmark}, \texttt{Chamfer}, \texttt{Loop Drift}) on \emph{StreamVGGT}.

\input{tables/tab3_ablations}
\input{tables/tab4_downstream}

\subsection{Primary Held-Out Streaming Memory Benchmark}
\label{sec:exp_main}

\textbf{Why Training-Free Structure Works \& Where Learned Keys Matter Most (\cref{tab:main_test16}, \cref{fig:rollout}a).}
\textbf{Even without training, \texttt{PEBA-TF} jumps $+12.9$ and $+9.2\text{ pts}$ in Dormant R@10 over \emph{Flat Modern Hopfield} on \emph{ScanNet} and \emph{HM3D}}, while avoiding the revisit failures of temporal chunking and single-vector dynamic slots. This parameter-free gain reflects two structural advantages that flat associative caches lack even on raw frozen \emph{DINOv2} cosines: modular Noisy-OR explaining-away isolates scene registers from cross-room interference during rollout, and value-anchored facets preserve sharp landmark prototypes instead of averaging views together. \textbf{Training contextual place keys and foreground salience in \texttt{PEBA}} (${\sim}1.3\text{ ms/frame}$ memory step) adds another $+5.3$ and $+3.8\text{ pts}$ overall---delivering its sharpest gain ($+18.7\text{ pts}$ over both \texttt{PEBA-TF} and \emph{Hopfield}) on \textbf{long-gap (${\ge}150\text{f}$) \emph{ScanNet} revisits} (Table~\ref{tab:app_dev16}), where viewpoint shifts and repetitive walls/floors drown out raw patch similarity. Every training seed ($5/5$) beats both \texttt{PEBA-TF} and \emph{Hopfield} on held-out recall and revisit margin (Table~\ref{tab:seed_variance}).

\textbf{1-to-1 \emph{Scene F1} vs.\ Revisit Binding \& Zero-Shot \emph{ScanNet++} Transfer.}
On a \texttt{Room A $\to$ Room B $\to$ Room A} tour, 1-to-1 Hungarian \emph{Scene F1} rewards matching a single $70$-frame clock slice to each room's longest stay without testing whether \texttt{Room A} is recognized on return---letting \emph{Temporal Chunking} post high F1 despite $100\%$ duplicate births, chance $0.500$ Lookalike, and zero associative recall (\cref{fig:rollout}a). Conversely, 3D room polygons are viewpoint-blind floorplans, whereas opposite ends of a $180^\circ$ corridor share negligible visual overlap: keeping zero-overlap views in separate registers slightly lowers floorplan F1, but ensures active registers retrieve visually overlapping views rather than feeding mismatched anchors to 3D reconstruction (\cref{sec:exp_downstream}). Zero-shot across $49$ official \emph{ScanNet++}~\cite{yeshwanth2023scannetpp} validation scenes ($18.7\text{K}$ queries; Table~\ref{tab:app_scannetpp}), $90.3\%$ of queries target \textbf{small objects covering ${<}2\%$ of image area}: by suppressing blank drywall and binding surrounding context, \texttt{PEBA} gains $+10.5\text{ pts}$ on small-object recall over \emph{Hopfield}, maintains $3.2\times$ fewer active registers than \texttt{PEBA-TF} ($29.0$ vs.\ $93.3$, running $3.7\times$ faster with $3.3\times$ fewer duplicate births), and \textbf{wins $48 / 49$ scenes against \emph{Hopfield}} ($p{=}2.5{\times}10^{-14}$) and \textbf{$41 / 49$ against \texttt{PEBA-TF}} ($p{=}6.4{\times}10^{-8}$). It also transfers zero-shot to \emph{SAM} entity-mask streams under revisit ID resets where ID-indexed co-visibility graphs collapse to zero (Table~\ref{tab:app_mask_transfer}).

\input{tables/tab5_generality}

\subsection{Qualitative Rollouts \& Controlled Ablations}
\label{sec:exp_ablations}

\textbf{Explaining-Away in Memory Formation \& Leave-One-Out Ablations (\cref{tab:ablations}A, Table~\ref{tab:app_indep}).}
While a $2{,}048$-slot flat KV cache (\cref{tab:ablations}A-a) retains single-room \emph{ScanNet} recall, both flat KV and fixed $12$-slot simplex competition (\cref{tab:ablations}A-b, \cref{prop:phase}) break down on multi-room \emph{HM3D} tours. To separate whether Noisy-OR explaining-away matters during \emph{causal memory formation} or only at \emph{query time}, Table~\ref{tab:app_indep} compares turning off explaining-away solely at query step $t$ atop Noisy-OR-formed registers (\textbf{Mode~1}) versus turning it off throughout causal rollout (\textbf{Mode~2}): Mode~1 leaves long-gap ${\ge}150\text{f}$ \emph{ScanNet} recall intact ($0.481{\to}0.491$), whereas Mode~2 doubles active register mass ($1.24{\to}2.35$), flips Revisit Margin negative (${+}0.087{\to}{-}0.090$), drops ${\ge}150\text{f}$ recall by $17.6\text{ pts}$ ($0.491{\to}0.315$), and inflates \emph{HM3D} cross-room excursion bleed $3.1\times$ ($0.084{\to}0.265$). Explaining-away therefore primarily protects \emph{selective memory formation} from cross-room contamination rather than acting as a post-hoc retrieval filter. Every leave-one-out ablation in \cref{tab:ablations}A also confirms its theoretical failure mode (${>}3\times$ multi-seed std; Table~\ref{tab:seed_variance}): per-register softmax (\cref{tab:ablations}A-e, \cref{prop:union}) drops recall by $9\text{--}16\text{ pts}$; hard clamping ($\varepsilon{=}0$, \cref{tab:ablations}A-d, \cref{lem:leaky}) starves Revisit Margin and Lookalike disambiguation; and routing writes by learned keys (\cref{tab:ablations}A-c, \cref{prop:antisoup}) cuts long-gap (${\ge}150\text{f}$) \emph{HM3D} recall by $17\%$ ($0.199{\to}0.165$) once self-supervised key contraction pulls distinct co-occurring landmarks across the $s_{\text{cons}}{=}0.65$ Hopfield attraction basin, accelerating multi-epoch accuracy decay ($0.629{\to}0.452$ vs.\ $0.633{\to}0.501$ for value-anchored facets; Remark~\ref{rem:crack_t2}, Table~\ref{tab:app_abl17}).

\textbf{Salience, Facet Sharpness \& Adapter Progression (\cref{fig:rollout}b, \cref{tab:ablations}B).}
Learned foreground salience suppresses bare walls and ceilings ($2.0\times$ foreground-to-background weight ratio; \cref{fig:rollout}b), while multi-facet value writes ($L{=}64$) maintain sharp landmark prototypes ($0.92$ mean cosine vs.\ $0.57$ for single-vector $L{=}1$). \textbf{Foreground salience drives the primary multi-room recall and lookalike gain} (\cref{tab:ablations}B), while pairwise 2D layout messages inside $\phi_\theta$ further lower self-supervised training loss and lift Scene F1 within multi-seed recall variance (Table~\ref{tab:app_abl17}). Notably, injecting camera-frame 3D coordinates into $\phi_\theta$ still fails across $180^\circ$ turns and collapses onto dominant room planes without salience (Table~\ref{tab:app_abl17}), motivating plug-and-play routing into dedicated 3D models (\emph{StreamVGGT}).

\subsection{Off-the-Shelf Foundation-Model Memory Closure}
\label{sec:exp_downstream}

\textbf{Track A --- \emph{SAM 2.1} Active-Memory Narrowing (\cref{tab:downstream}A, \cref{fig:rollout}c).}
Per-object VOS memory banks (\emph{XMem}~\cite{cheng2022xmem}, \emph{SAM2Long}~\cite{ding2024sam2long}) compress \emph{within-object} frame history while leaving all $O(N_{\text{obj}})$ off-scene object tracks awake in cross-attention, causing unbounded \emph{SAM 2.1} to slow linearly with discovered objects and suffer cross-scene hijacks (dormant tracks stealing masks in new rooms). \textbf{Sleeping off-scene tracks by gating \emph{SAM 2.1} memory attention to active \texttt{PEBA} registers ($q_{t,g} \ge \tau$) suppresses cross-scene interference at ${\sim}3\times$ speed without retraining:} $\tau{=}0.05$ matches 4-view unbounded \texttt{IDF1} with a $3.8\times$ smaller active track pool ($2.8\times$ speedup; $-78\%$ opening-room VOS steals, Table~\ref{tab:app_f5}A), while $\tau{=}0.15$ ($3.1\times$ speedup) cuts multi-room hijacks by \textbf{$84\%$} and VOS steals by \textbf{$97\%$}, trading only brief wakeup lag on sharp rotated returns.

\textbf{Track B --- \emph{StreamVGGT} $O(1)$ 3D KV Routing (\cref{tab:downstream}B, \cref{fig:rollout}c).}
Atop \texttt{PEBA}'s $10.5\text{ MB}$ register state, caching \emph{StreamVGGT} 3D KVs for up to $3$ anchor frames per register forms a bounded \textbf{$4.00\text{ GB}$ $O(1)$ pool} (vs.\ $11.5\text{ GB}$ unbounded $O(T)$ storage). Under a fixed \textbf{$1.15\text{ GB}$ active attention budget} ($B_{\text{kv}}{=}12$ frames), combining recent frames with anchors from active \texttt{PEBA} registers \textbf{achieves the lowest Global ATE and Revisit Loop Drift among all bounded-memory policies} ($34\%$ lower loop drift than \emph{Sliding Window})---even outperforming $2.9\times$-larger ($11.5\text{ GB}$) \emph{Flat Visual Top-$K$} on trajectory accuracy ($1.566$ vs.\ $1.600\text{ m}$ ATE; $0.351$ vs.\ $0.377\text{ m}$ loop drift), while \emph{Top-$K$} slightly edges local surface Chamfer ($0.669$ vs.\ $0.697\text{ m}$) and \emph{Uniform} edges single-room \emph{ScanNet} drift (Table~\ref{tab:app_f5}B). Geometrically, register anchors supply viewpoint-diverse, scene-level loop closure across rooms to bound global drift, whereas unconstrained raw-similarity \emph{Top-$K$} packs near-duplicate views favoring dense local surface overlap.

\subsection{Generality: Backbones, OOD Domains \& Scale}
\label{sec:exp_generality}

\textbf{Cosine-Cone Anisotropy Across Frozen Backbones (\cref{tab:generality}A, Table~\ref{tab:app_f5}C).}
Frozen encoders span sharply different cosine cones: video and vision--language backbones concentrate patch embeddings along a large global mean ($\|\bar{\mu}_{\text{train}}\|_2 = 0.722$ on \emph{V-JEPA 2} and $0.816$ on \emph{SigLIP-400M}; Table~\ref{tab:app_f5}C). Subtracting $\bar{\mu}_{\text{train}}$ aligns pairwise 90th-percentile cosines ($0.67{\to}0.27$ and $0.82{\to}0.19$) without retuning inner-loop thresholds, after which \textbf{\texttt{PEBA} improves multi-room \emph{HM3D} recall across all five backbones spanning four pretraining paradigms}~\cite{oquab2024dinov2,simeoni2025dinov3,assran2025vjepa2,zhai2023sigmoid,he2022masked} (peaking at $0.375$ Dormant R@10 on \emph{SigLIP-400M}, and lifting \emph{ViT-MAE} even where non-mean anisotropy remains high). On \emph{V-JEPA 2}, temporal-prediction smoothing leaves \texttt{PEBA-TF} in single-register collapse even after centering ($0.034$ Scene F1), whereas learned keys and salience restore selectivity ($0.423$ F1).

\textbf{Zero-Shot Non-Indoor Loops \& OOD Salience Trade-Off (\cref{tab:generality}B).}
Without retuning, \textbf{locked \texttt{PEBA} transfers zero-shot to egocentric kitchens and urban driving}, exposing an instructive domain boundary of indoor-trained salience. On \emph{EPIC-KITCHENS}~\cite{damen2022rescaling}, \texttt{PEBA} leads workstation Scene F1 ($0.640$) and flips Revisit Margin positive (${+}0.024$ vs.\ ${-}0.112$ for \texttt{PEBA-TF}) at $2.5\times$ \emph{Hopfield} recall, yet trails \texttt{PEBA-TF} on Dormant R@10 ($0.315$ vs.\ $0.367$): because $\phi_\theta$ was trained purely on uninhabited indoor scans, its salience gate learned to down-weight blank walls and floors rather than out-of-distribution moving hands and utensils in the foreground. Conversely, on urban \emph{KITTI}~\cite{geiger2012kitti} loops---where sky and asphalt match the structural-background prior---salience transfers cleanly, delivering $2.4\times$ \emph{Hopfield} recall, $4.4\times$ fewer duplicate births than \texttt{PEBA-TF}, and \textbf{$39\%$ lower $O(1)$ \emph{StreamVGGT} loop drift}.

\textbf{Corpus Scaling \& Granularity Trade-Off (Table~\ref{tab:app_f5}D).}
\textbf{Scaling training from $72$ to $565$ real \emph{ScanNet} spaces consistently lifts development-split \emph{ScanNet} recall} under both lowest-loss ($+8.7\text{ pts}$) and step-matched ($+3.5\text{ pts}$) selection while transferring zero-shot to \emph{ScanNet++} and \emph{HM3D} with zero simulated training scans (Tables~\ref{tab:app_scannetpp}, \ref{tab:app_f5}D). Scaling further to $1{,}273$ mixed streams lowers contrastive loss ($2.049$) and lifts \emph{HM3D} Scene F1 ($0.510$) at its early loss minimum ($\sim 22.7$ births/trajectory), whereas continuing across a single non-repeating $1{,}272$-scan pass smoothly reduces births ($22.7{\to}9.7$) while raising \emph{ScanNet} recall ($0.513{\to}0.601$) at steady \emph{HM3D} F1 ($0.510{\to}0.522$). We interpret this progression empirically as a \emph{fixed-$\gamma_{\text{birth}}$ granularity frontier}: minimizing short-window contrastive loss favors finer sub-room discrimination, while broader cross-scan exposure consolidates views into fewer, wider registers rather than memorizing a small corpus.

%% file: tables/tab3_ablations.tex
\begin{table*}[t]
  \centering
  \caption{\textbf{Controlled self-supervised ablations on the development split} ($72$-stream \emph{HM3D} training, fixed seed, single best-loss checkpoint/row; $5$-seed variance in Table~\ref{tab:seed_variance}). \textbf{(A)} Leave-one-out mechanism ablations (matched $s_0^{\text{null}}{=}0.56, \sigma_i {\equiv} 1$). \textbf{(B)} Adapter and salience progression from \texttt{PEBA-TF} to full \texttt{PEBA} ($s_0^{\text{null}}{=}0.42$; extended $17$-row matrix in Table~\ref{tab:app_abl17}).}
  \label{tab:ablations}
  \scriptsize
  \setlength{\tabcolsep}{6.2pt}
  \begin{tabularx}{\textwidth}{@{}X c cc cccc@{}}
    \toprule
    & & \multicolumn{2}{c}{\textbf{ScanNet}} & \multicolumn{4}{c}{\textbf{HM3D Multi-Room}} \\
    \cmidrule(lr){3-4} \cmidrule(lr){5-8}
    \textbf{Controlled Mechanism / Component Variant} & \hdr{\textbf{SSL}\\\textbf{Loss$\downarrow$}} & \hdr{\textbf{Scene}\\\textbf{F1$\uparrow$}} & \hdr{\textbf{Dorm.}\\\textbf{R@10$\uparrow$}} & \hdr{\textbf{Scene}\\\textbf{F1$\uparrow$}} & \hdr{\textbf{Dorm.}\\\textbf{R@10$\uparrow$}} & \hdr{\textbf{$\ge$150f}\\\textbf{R@10$\uparrow$}} & \hdr{\textbf{Lookalike}\\\textbf{AUROC$\uparrow$}} \\
    \midrule
    \multicolumn{8}{@{}l}{\emph{\textbf{(A) Leave-One-Out Mechanism Ablations} (Matched $s_0^{\text{null}}{=}0.56$, Uniform Salience $\sigma_i \equiv 1$):}} \\
    (a) Flat KV / Hopfield Memory (w/ $\phi_\theta$, $2{,}048$ slots) & 3.860 & 0.327 & 0.523 & 0.168 & 0.250 & 0.194 & 0.686 \\
    (b) Competitive Simplex Slots (w/ $\phi_\theta$, $K{=}12, \Delta^{11}$, \cref{prop:phase}) & 3.677 & 0.258 & 0.393 & 0.375 & 0.172 & 0.058 & 0.470 \\
    (c) \texttt{PEBA} w/ Key-Routed Facets (\cref{prop:antisoup}) & 2.523 & 0.478 & 0.519 & 0.518 & 0.309 & 0.165 & 0.723 \\
    (d) \texttt{PEBA} w/ Hard Projection ($\varepsilon{=}0$, \cref{lem:leaky}) & 2.438 & 0.478 & 0.542 & 0.488 & 0.312 & 0.202 & 0.684 \\
    (e) \texttt{PEBA} w/ Per-Register Softmax Readout (\cref{prop:union}) & 2.471 & 0.422 & 0.425 & 0.515 & 0.150 & 0.146 & 0.719 \\
    Base \texttt{PEBA} ($s_0^{\text{null}}{=}0.56$ Matched Control, $\sigma_i \equiv 1$) & 2.471 & 0.422 & 0.516 & 0.515 & 0.293 & 0.199 & 0.719 \\
    \midrule
    \multicolumn{8}{@{}l}{\emph{\textbf{(B) Adapter \& Salience Progression to Full \texttt{PEBA}} ($s_0^{\text{null}}{=}0.42$):}} \\
    \textbf{\texttt{PEBA-TF}} (Training-Free, $0$ params, $k_i \equiv e_i, \sigma_i \equiv 1$) & n/a & 0.503 & 0.532 & 0.424 & 0.291 & 0.168 & 0.700 \\
    + Contextual Key Adapter $\phi_\theta$ (w/o Salience \& Layout Msgs) & 2.325 & 0.523 & 0.513 & 0.408 & 0.308 & 0.178 & 0.702 \\
    + Bounded Foreground Salience (w/o Layout Msgs) & 2.138 & 0.517 & 0.555 & 0.453 & \textbf{0.335} & \textbf{0.213} & \textbf{0.742} \\
    \rowcolor{pebashade}
    \textbf{+ 2D Pairwise Layout Messages (\texttt{PEBA}, Full, $1.41\text{M}$, Ours)} & \textbf{2.114} & \textbf{0.531} & \textbf{0.558} & \textbf{0.475} & 0.319 & 0.194 & 0.734 \\
    \bottomrule
  \end{tabularx}
\end{table*}

%% file: tables/tab4_downstream.tex
\begin{table*}[t]
  \centering
  \caption{\textbf{Downstream memory closure on unmodified off-the-shelf foundation models (held-out test split).} Both tracks consume the \emph{identical} $O(1)$ registers ($M_{\max}{=}32, L{=}64$) from locked \texttt{PEBA} using monocular RGB alone and zero downstream retraining.}
  \label{tab:downstream}
  \scriptsize
  \setlength{\tabcolsep}{5.2pt}
  \begin{tabularx}{\textwidth}{@{}X ccc ccc cc@{}}
    \toprule
    \multicolumn{9}{@{}l}{\textbf{(A) Track A --- Off-the-Shelf \emph{SAM 2.1} Active-Memory Narrowing} (\emph{Sequential Multi-Room Arrival, $559$ objects})}\\
    \midrule
    \textbf{\emph{SAM 2.1} Memory Policy} & \hdr{\textbf{Active}\\\textbf{Objs/f$\downarrow$}} & \hdr{\textbf{X-Room}\\\textbf{Hijacks$\downarrow$}} & \hdr{\textbf{IDSW}\\\textbf{$\downarrow$}} & \hdr{\textbf{HM3D}\\\textbf{IDF1$\uparrow$}} & \hdr{\textbf{ScanNet}\\\textbf{IDF1$\uparrow$}} & \hdr{\textbf{All-16}\\\textbf{IDF1$\uparrow$}} & \hdr{\textbf{All-16}\\\textbf{AssA$\uparrow$}} & \hdr{\textbf{HM3D}\\\textbf{ms/f$\downarrow$}} \\
    \midrule
    \emph{Unbounded ($O(N_{\text{obj}})$, 1-view prompt)} & \emph{54.0} & \emph{826} & \emph{403} & \emph{0.703} & \emph{0.589} & \emph{0.646} & \emph{0.665} & \emph{760} \\
    \emph{Multi-View Unbounded ($O(N_{\text{obj}})$, 4-view prompt)} & \emph{54.2} & \emph{542} & \emph{345} & \emph{0.727} & \emph{0.597} & \emph{0.662} & \emph{0.673} & \emph{751} \\
    \emph{FIFO-10 Recency ($O(1)$, $0.000$ revisit retention)} & \emph{6.3} & \emph{33} & \emph{75} & \emph{0.561} & \emph{0.514} & \emph{0.537} & \emph{0.590} & \emph{167} \\
    \midrule
    + Flat \emph{DINOv2} \texttt{CLS} Gate ($\tau{=}0.65$) & 14.5 & 466 & 294 & 0.700 & \textbf{0.598} & 0.649 & 0.646 & 265 \\
    + Flat \emph{DINOv2} Patch Gate ($\tau{=}0.75$) & 16.2 & 536 & 483 & 0.696 & 0.584 & 0.640 & 0.635 & 275 \\
    \rowcolor{pebashade}
    \textbf{+ \texttt{PEBA} Register Gate ($\tau{=}0.05$, Ours)} & 14.3 ($3.8{\times}\downarrow$) & 267 & 224 & \textbf{0.727} & \textbf{0.598} & \textbf{0.663} & \textbf{0.673} & 269 ($2.8{\times}\uparrow$) \\
    \rowcolor{pebashade}
    \textbf{+ \texttt{PEBA} Register Gate ($\tau{=}0.15$, Ours)} & \textbf{12.0 ($4.5{\times}\downarrow$)} & \textbf{130} & \textbf{162} & 0.723 & 0.593 & 0.658 & 0.663 & \textbf{242 ($3.1{\times}\uparrow$)} \\
    \bottomrule
  \end{tabularx}

  \vspace{1pt}
  \setlength{\tabcolsep}{6.4pt}
  \begin{tabularx}{\textwidth}{@{}X c ccccc@{}}
    \toprule
    \multicolumn{7}{@{}l}{\textbf{(B) Track B --- Off-the-Shelf \emph{StreamVGGT} Bounded KV Routing} (\emph{Constant $B_{\text{kv}}{=}12$ Attend Budget, $1.15\text{ GB}$ \texttt{bf16}})}\\
    \midrule
    \textbf{Streaming 3D KV Policy ($B_{\text{kv}}{=}12$ Attend)} & \hdr{\textbf{Stored KV}\\\textbf{Pool (GB)}} & \hdr{\textbf{Global}\\\textbf{ATE (m)$\downarrow$}} & \hdr{\textbf{Revisit Loop}\\\textbf{Drift (m)$\downarrow$}} & \hdr{\textbf{HM3D Loop}\\\textbf{Drift (m)$\downarrow$}} & \hdr{\textbf{3D Surface}\\\textbf{Chamfer (m)$\downarrow$}} & \hdr{\textbf{Loop Inlier}\\\textbf{$<$0.5m$\uparrow$}} \\
    \midrule
    \emph{Oracle Full All-Frames KV (OOM $>49\text{ GB}$ at $\sim 450$f)} & \emph{11.5 ($O(T)$)} & \emph{1.462} & \emph{0.340} & \emph{0.439} & \emph{0.786} & \emph{0.402} \\
    \emph{Flat Visual Top-$K$ KV (unbounded $O(T)$ \texttt{CLS} pool)} & \emph{11.5 ($O(T)$)} & \emph{1.600} & \emph{0.377} & \emph{0.505} & \emph{0.669} & \emph{0.564} \\
    \midrule
    Sliding Window KV (Frame $0 + 11$ recent) & 1.15 ($O(1)$) & 1.694 & 0.534 & 0.689 & 0.814 & 0.510 \\
    Uniform Subsampled KV (online min-span) & 1.15 ($O(1)$) & 1.624 & 0.465 & 0.676 & 0.827 & 0.470 \\
    \rowcolor{pebashade}
    \textbf{Recent + \texttt{PEBA} Anchor KV (Ours)} & \textbf{4.00 ($O(1)$)} & \textbf{1.566} & \textbf{0.351} & \textbf{0.437} & \textbf{0.697} & \textbf{0.554} \\
    \bottomrule
  \end{tabularx}
\end{table*}

%% file: tables/tab5_generality.tex
\begin{table*}[t!]
  \centering
  \caption{\textbf{Generality across frozen visual backbones and zero-shot non-indoor domains} (cone diagnostics and \emph{ScanNet-1201} scaling in Table~\ref{tab:app_f5}C--D). \textbf{(A)} Multi-room \emph{HM3D} (development split) across five frozen backbones (training-split mean-centered, $\phi_\theta$ trained per backbone, fixed thresholds). \textbf{(B)} Zero-shot transfer of locked \texttt{PEBA} to egocentric kitchen and urban driving loops.}
  \label{tab:generality}
  \scriptsize
  \setlength{\tabcolsep}{6.8pt}
  \begin{tabularx}{\textwidth}{@{}X ccccc c@{}}
    \toprule
    \multicolumn{7}{@{}l}{\textbf{(A) Four-Paradigm Frozen Backbone Generality on Multi-Room \emph{HM3D}} (\emph{Training-Split Mean Centering, Fixed Thresholds})}\\
    \midrule
    \textbf{Method (\emph{HM3D} Multi-Room Metric)} & \hdr{\textbf{\emph{DINOv2} L/14}\\\textbf{(Self-Dist.)}} & \hdr{\textbf{\emph{DINOv3} L/16}\\\textbf{(Self-Dist.)}} & \hdr{\textbf{\emph{V-JEPA 2} L/16}\\\textbf{(Video SSL)}} & \hdr{\textbf{\emph{SigLIP}-400M}\\\textbf{(Vision--Lang.)}} & \hdr{\textbf{\emph{ViT-MAE} L/16}\\\textbf{(Pixel Recon.)}} & \hdr{\textbf{5-Backbone}\\\textbf{Mean$\uparrow$}} \\
    \midrule
    Flat Modern Hopfield (\emph{Dormant R@10$\uparrow$}) & 0.228 & 0.264 & 0.126 & 0.335 & 0.155 & 0.222 \\
    \texttt{PEBA-TF} (Training-Free, \emph{Dormant R@10$\uparrow$}) & 0.310 & 0.356 & 0.136 & 0.284 & 0.174 & 0.252 \\
    \rowcolor{pebashade}
    \textbf{\texttt{PEBA} (Ours, $1.41\text{M}$, \emph{Dormant R@10$\uparrow$})} & \textbf{0.321} & \textbf{0.370} & \textbf{0.179} & \textbf{0.375} & \textbf{0.233} & \textbf{0.296} \\
    \midrule
    \texttt{PEBA-TF} (Training-Free, \emph{Scene F1$\uparrow$}) & 0.363 & 0.292 & 0.034 & 0.116 & \textbf{0.371} & 0.235 \\
    \rowcolor{pebashade}
    \textbf{\texttt{PEBA} (Ours, $1.41\text{M}$, \emph{Scene F1$\uparrow$})} & \textbf{0.438} & \textbf{0.438} & \textbf{0.423} & \textbf{0.427} & 0.352 & \textbf{0.416} \\
    \bottomrule
  \end{tabularx}

  \vspace{1pt}
  \setlength{\tabcolsep}{6.0pt}
  \begin{tabularx}{\textwidth}{@{}X cccc cccc@{}}
    \toprule
    \multicolumn{9}{@{}l}{\textbf{(B) Zero-Shot Non-Indoor Transfer of Locked \texttt{PEBA}} (\emph{Model-Independent SIFT-RANSAC \& Metric GPS Ground Truth})}\\
    \midrule
    & \multicolumn{4}{c}{\textbf{\emph{EPIC-KITCHENS Mini} (5-Video Probe, $4{,}157$f)}} & \multicolumn{4}{c}{\textbf{\emph{KITTI Odometry} (5 Urban Loop Seqs, $2{,}835$f)}} \\
    \cmidrule(lr){2-5} \cmidrule(lr){6-9}
    \textbf{Zero-Shot Method / $O(1)$ KV Policy} & \hdr{\textbf{Scene}\\\textbf{F1$\uparrow$}} & \hdr{\textbf{Scene}\\\textbf{NMI$\uparrow$}} & \hdr{\textbf{Revisit}\\\textbf{Margin$\uparrow$}} & \hdr{\textbf{Dorm.}\\\textbf{R@10$\uparrow$}} & \hdr{\textbf{Zone}\\\textbf{NMI$\uparrow$}} & \hdr{\textbf{Dup}\\\textbf{Rate$\downarrow$}} & \hdr{\textbf{Dorm.}\\\textbf{R@10$\uparrow$}} & \hdr{\textbf{$O(1)$ Loop}\\\textbf{Drift (m)$\downarrow$}} \\
    \midrule
    Temporal Chunking / $O(1)$ Sliding KV & 0.458 & --- & $-0.161$ & --- & --- & --- & --- & 28.1 \\
    Flat Modern Hopfield ($0$ params) & --- & --- & --- & 0.127 & --- & --- & 0.111 & --- \\
    \textbf{\texttt{PEBA-TF} (Training-Free, Ours)} & 0.615 & 0.428 & $-0.112$ & \textbf{0.367} & 0.619 & 0.218 & 0.073 & --- \\
    \rowcolor{pebashade}
    \textbf{\texttt{PEBA} (Ours, $O(1)$ $M_{\max}{=}32$)} & \textbf{0.640} & \textbf{0.469} & $\mathbf{+0.024}$ & 0.315 & \textbf{0.640} & \textbf{0.050} & \textbf{0.271} & \textbf{17.1} \\
    \bottomrule
  \end{tabularx}
\end{table*}

%% file: sections/06_conclusion.tex
\section{Conclusion \& Boundary Conditions}
\label{sec:conclusion}

We introduced \textbf{Predictive Energy-Based Attractors (\texttt{PEBA})}, an $O(1)$-state streaming visual memory from monocular RGB that unifies closed-form Noisy-OR relaxation, surprise-gated scene birth, value-anchored multi-facet writes, and cross-stream self-supervised learning---improving long-horizon revisit recall across diverse backbones and domains while providing zero-retraining $O(1)$ memory routing for \emph{SAM 2.1} and \emph{StreamVGGT}.

\textbf{Boundary Conditions \& Future Work.}
Three empirical boundaries point to clear extensions:
(1) \emph{$180^\circ$ Views \& Adaptive Birth Thresholds:} opposite corridor views share negligible visual overlap, and large-corpus training traces a register-granularity vs.\ recall trade-off under a fixed $\gamma_{\text{birth}}$ (Table~\ref{tab:app_f5}D); adapting birth thresholds to each stream's key dispersion and linking adjacent view registers via transition graphs can bind opposite views without corrupting 3D anchor KVs.
(2) \emph{Dynamic Actors \& Object Changes:} training salience on human-populated video and modeling negative evidence when expected landmarks disappear can suppress out-of-distribution hands and utensils and update removed objects.
(3) \emph{Multi-Kilometer Horizons:} raising $M_{\max}$ (Table~\ref{tab:mmax_sweep}) and replaying stored register anchors during training avoid forced merges over kilometer-scale routes.

%% file: sections/07_appendix.tex
\setlength{\abovedisplayskip}{6.5pt plus 2pt minus 1.5pt}
\setlength{\belowdisplayskip}{6.5pt plus 2pt minus 1.5pt}
\setlength{\abovedisplayshortskip}{3.5pt plus 1.5pt minus 1pt}
\setlength{\belowdisplayshortskip}{5.5pt plus 1.5pt minus 1pt}
\setlength{\jot}{4pt}

\input{sections/appendix/app_a_proofs}
\clearpage
\input{sections/appendix/app_b_outlier}
\clearpage
\input{sections/appendix/app_c_arch_mmax}
\clearpage
\input{sections/appendix/app_d_splits_metrics}
\clearpage
\input{sections/appendix/app_e_synthetic}
\clearpage
\input{sections/appendix/app_f_ext_tables}

%% file: sections/appendix/app_a_proofs.tex
\section{Complete Proofs of Propositions~1--5 and Auxiliary Guarantees}
\label{app:proofs}
\renewcommand{\theproposition}{\Alph{section}.\arabic{proposition}}
\renewcommand{\thelemma}{\Alph{section}.\arabic{proposition}}
\renewcommand{\theHproposition}{\Alph{section}.\arabic{proposition}}
\setcounter{proposition}{0}

\paragraph{Notation, Scope, and Assumption Transparency.}
To cover both dense $8\times 12$ patch streams ($N_t \equiv N = 96$ in \cref{sec:method}) and variable-count entity-mask streams (\cref{app:ext_results}, Table~\ref{tab:app_mask_transfer}), let $N_t \ge 1$ denote the number of visible observation tokens at causal step $t$. We write $\Delta^{N_t - 1} = \{w \in \mathbb{R}_{\ge 0}^{N_t} : \sum_i w_i = 1\}$ for the probability simplex, $\Pi_{[0,1]}(u) = \min(1, \max(0, u))$ for Euclidean projection onto $[0,1]$, $\operatorname{norm}(x) = x / \|x\|_2$ for $\ell_2$-normalization (defined for $x \neq \mathbf{0}$), and $M = M_{t-1}$ for the number of currently valid registers (with frame~$1$ handled separately by unconditional birth when $M_0 = 0$). For each valid register $g \in \{1,\dots,M\}$ and token $i \in \{1,\dots,N_t\}$, let $s_{g,i} \in [-1, 1]$ denote the facet-pooled key cosine similarity mapped above floor $s_0 \in (0, 1)$ to key resonance $r_g(i) = \Pi_{[0,1]}((s_{g,i} - s_0)/(1 - s_0)) \in [0, 1]$ (\cref{eq:resonance}). Given non-exclusive register activations $q = (q_1, \dots, q_M) \in [0, 1]^M$ (with $q_{-g} \in [0, 1]^{M-1}$ denoting all coordinates except $g$), normalized token weights $w \in \Delta^{N_t - 1}$, key-resonance affinities $r_g(i) \in [0, 1]$, sparsity cost $\lambda \ge 0$, and quadratic damping $\rho > 0$, we define the unexplained probability of token $i$ and its leave-one-out counterpart as
\begin{equation}
  \pi_i(q) \triangleq \prod_{g=1}^{M}\big(1 - q_g r_g(i)\big) \in [0,1], \qquad
  \pi_i^{(-g)}(q_{-g}) \triangleq \prod_{h \ne g}\big(1 - q_h r_h(i)\big) \in [0,1],
  \label{eq:app_pi}
\end{equation}
with the empty product $\pi_i^{(-g)} \equiv 1$ when $M = 1$. The Noisy-OR Predictive Energy (\cref{eq:energy}) on $[0,1]^M$ then reads
\begin{equation}
  F(q) = E_{\text{res}}(q) + \lambda \sum_{g=1}^{M} q_g + \frac{\rho}{2}\|q\|_2^2, \qquad
  E_{\text{res}}(q) = \sum_{i=1}^{N_t} w_i\,\pi_i(q).
  \label{eq:app_F}
\end{equation}
Every main-text proposition below (Propositions~1--5) is formally stated in full with its main-text reference, alongside formal statements and complete step-by-step proofs of Lemma~\ref{lem:leaky} and Proposition~\ref{prop:union}, plus explicit remarks whenever the implemented algorithm introduces a finite truncation, gating threshold, or sampling cap relative to the idealized statement.

\smallskip
\noindent\rule{\linewidth}{0.4pt}
\smallskip

\paragraph{Proposition~\ref{prop:convergence} (Restated: Fast Monotonic Energy Relaxation).}
\emph{Fix $M \ge 1$, $w \in \Delta^{N_t - 1}$, $r_g(i) \in [0,1]$ for all $g \in \{1,\dots,M\}$ and $i \in \{1,\dots,N_t\}$, $\lambda \ge 0$, and $\rho > 0$. Then:
\begin{enumerate}\vspace{-3pt}\setlength{\itemsep}{1pt}\setlength{\parskip}{0pt}
  \item \textbf{(Block $\rho$-strong convexity vs.\ joint non-convexity)} Although $F$ is \emph{not} in general jointly convex on $[0,1]^M$, for every coordinate $g$ and fixed $q_{-g} \in [0,1]^{M-1}$ the 1D restriction $f_g(q_g) \triangleq F(q_g, q_{-g})$ is $\rho$-strongly convex on $[0,1]$ and admits the unique closed-form minimizer~\eqref{eq:update}:
  \begin{equation}
    q_g^* = \Pi_{[0,1]}\!\left(\frac{b_g(q_{-g}) - \lambda}{\rho}\right), \qquad
    b_g(q_{-g}) \triangleq -\frac{\partial E_{\text{res}}(q)}{\partial q_g} = \sum_{i=1}^{N_t} w_i\, r_g(i)\, \pi_i^{(-g)}(q_{-g}) \in [0,1].
    \label{eq:app_bg}
  \end{equation}
  \item \textbf{(Sweep-level sufficient decrease)} For any (fixed or adaptive) cyclic permutation $(g_1,\dots,g_M)$ of $\{1,\dots,M\}$, one full Gauss--Seidel sweep $q^{(k)} \mapsto q^{(k+1)}$ satisfies
  \begin{equation}
    F\big(q^{(k+1)}\big) \le F\big(q^{(k)}\big) - \frac{\rho}{2}\big\|q^{(k+1)} - q^{(k)}\big\|_2^2.
    \label{eq:app_descent}
  \end{equation}
  \item \textbf{(Non-asymptotic rate \& single-point KKT convergence)} Initialized at $q^{(0)} = \mathbf{0}$ (where $F(\mathbf{0}) = 1$), after any $K_{\text{sw}} \ge 1$ cyclic sweeps the iterates satisfy
  \begin{equation}
    \min_{0 \le \tau < K_{\text{sw}}} \big\|q^{(\tau+1)} - q^{(\tau)}\big\|_2^2 \le \frac{2}{\rho K_{\text{sw}}}.
    \label{eq:app_rate}
  \end{equation}
  Moreover, for any fixed cyclic permutation $(g_1,\dots,g_M)$, the trajectory has finite length $\sum_{k=0}^{\infty} \|q^{(k+1)} - q^{(k)}\|_2 < \infty$ and converges to a \emph{single} first-order KKT stationary point $q^* \in [0,1]^M$ of $\min_{q \in [0,1]^M} F(q)$.
\end{enumerate}}

\begin{proof}
\emph{Proof sketch.} Multilinearity of $E_{\text{res}}$ reduces each single-coordinate subproblem to an exact 1D $\rho$-strongly convex quadratic whose optimality gap telescopes across cyclic sweeps, while semi-algebraicity of $F$ on $[0,1]^M$ upgrades subsequential KKT stationarity to full-sequence convergence via the Kurdyka--\L{}ojasiewicz (KL) inequality.

\textbf{(1) Exact 1D quadratic decomposition \& joint non-convexity.}
Using $\pi_i(q) = (1 - q_g r_g(i))\,\pi_i^{(-g)}(q_{-g})$ from~\eqref{eq:app_pi}, expanding $E_{\text{res}}(q_g, q_{-g})$ in coordinate $q_g$ gives
\[
  \begin{aligned}
    E_{\text{res}}(q_g, q_{-g})
    &= \sum_{i=1}^{N_t} w_i \big(1 - q_g r_g(i)\big)\,\pi_i^{(-g)}(q_{-g}) \\
    &= \underbrace{\sum_{i=1}^{N_t} w_i\,\pi_i^{(-g)}(q_{-g})}_{=\, E_{\text{res}}(0,\, q_{-g})}
       \;-\; q_g \underbrace{\sum_{i=1}^{N_t} w_i\, r_g(i)\,\pi_i^{(-g)}(q_{-g})}_{=\, b_g(q_{-g})}
    \;=\; E_{\text{res}}(0, q_{-g}) - b_g(q_{-g})\,q_g.
  \end{aligned}
\]
Since $r_g(i), \pi_i^{(-g)}(q_{-g}) \in [0,1]$ and $w \in \Delta^{N_t - 1}$, we have $0 \le b_g(q_{-g}) \le \sum_{i=1}^{N_t} w_i = 1$, and neither $E_{\text{res}}(0, q_{-g})$ nor $b_g(q_{-g})$ depends on $q_g$. Splitting the $\ell_1$ and $\ell_2$ terms of~\eqref{eq:app_F} across $g$ and $h \ne g$ ($\sum_{m=1}^{M} q_m = q_g + \sum_{h \ne g} q_h$ and $\|q\|_2^2 = q_g^2 + \|q_{-g}\|_2^2$), collect all $q_g$-independent terms into
\[
  C(q_{-g}) \triangleq E_{\text{res}}(0, q_{-g}) + \lambda \sum_{h \ne g} q_h + \frac{\rho}{2}\|q_{-g}\|_2^2.
\]
Substituting $E_{\text{res}}(q_g, q_{-g})$ and $C(q_{-g})$ into $f_g(q_g) \triangleq F(q_g, q_{-g})$ and completing the square in $q_g$ yields
\[
  \begin{aligned}
    f_g(q_g)
    &= \big(E_{\text{res}}(0, q_{-g}) - b_g(q_{-g})\,q_g\big)
       + \lambda\Big(q_g + \sum_{h \ne g} q_h\Big)
       + \frac{\rho}{2}\big(q_g^2 + \|q_{-g}\|_2^2\big) \\
    &= C(q_{-g}) - \big(b_g(q_{-g}) - \lambda\big)q_g + \frac{\rho}{2} q_g^2 \\
    &= C(q_{-g}) - \frac{\big(b_g(q_{-g}) - \lambda\big)^2}{2\rho}
       + \frac{\rho}{2}\left(q_g - \frac{b_g(q_{-g}) - \lambda}{\rho}\right)^{\!2}.
  \end{aligned}
\]
Because $f_g''(q_g) = \rho > 0$ identically, $f_g$ is $\rho$-strongly convex on $\mathbb{R}$; minimizing the squared distance to $u_g \triangleq \rho^{-1}(b_g(q_{-g}) - \lambda)$ over the closed convex interval $[0,1]$ yields the unique minimizer $q_g^* = \Pi_{[0,1]}(u_g)$ in~\eqref{eq:app_bg}, matching~\eqref{eq:update}.

\emph{Why $F$ is not jointly convex (concrete counterexample).}
For $M \ge 2$ and $g \ne h$, the off-diagonal Hessian entry
\[
  \frac{\partial^2 F(q)}{\partial q_g\, \partial q_h}
  = \sum_{i=1}^{N_t} w_i\, r_g(i)\, r_h(i) \prod_{m \notin \{g,h\}} \big(1 - q_m r_m(i)\big) \ge 0
\]
equals the pairwise shared coverage $S_{gh} \triangleq \sum_{i=1}^{N_t} w_i r_g(i) r_h(i)$ at $M = 2$, giving $\nabla^2 F$ eigenvalue $\rho - S_{gh} < 0$ whenever $S_{gh} > \rho$ (so $F$ is block multiconvex rather than jointly convex). Concretely, take $M = 2$ duplicate registers fully matching the view ($r_1(i) = r_2(i) = 1$ for all $i$, so $S_{12} = 1$) at \texttt{PEBA}'s default $(\lambda, \rho) = (0.05, 0.30)$: activating one register alone gives $F(1, 0) = F(0, 1) = \lambda + \rho/2 = 0.20$, whereas their midpoint leaves $(1 - \tfrac{1}{2})^2 = 0.25$ unexplained surprise and yields
\[
  F\big(\tfrac{1}{2}, \tfrac{1}{2}\big)
  = 0.25 + \lambda + \frac{\rho}{4}
  = 0.375
  > 0.20
  = \frac{F(1, 0) + F(0, 1)}{2},
\]
violating joint convexity on $[0,1]^2$. Geometrically, this saddle ridge along $q_1 = q_2$ when $S_{12} > \rho$ is beneficial: it penalizes splitting activation equally across redundant registers in favor of sparse explaining-away.

\textbf{(2) Variational-inequality decrease per sweep.}
Fix sweep $k$ and permutation $(g_1,\dots,g_M)$. Set $q^{(k,0)} = q^{(k)}$, and for $m = 1,\dots,M$ let $q^{(k,m)}$ be obtained from $q^{(k,m-1)}$ by updating coordinate $g_m$ via~\eqref{eq:app_bg}, so $q^{(k,M)} = q^{(k+1)}$. Because each coordinate appears once in $(g_1,\dots,g_M)$, we have $q^{(k,m-1)}_{g_m} = q^{(k)}_{g_m}$, $q^{(k,m)}_{g_m} = q^{(k+1)}_{g_m}$, and $q^{(k,m)}_{-g_m} = q^{(k,m-1)}_{-g_m}$. Set $f^{(k,m)}(x) \triangleq F(x, q^{(k,m-1)}_{-g_m})$ with minimizer $x^* \triangleq q^{(k+1)}_{g_m}$ on $[0,1]$. By first-order optimality on $[0,1]$, $(f^{(k,m)})'(x^*)(x - x^*) \ge 0$ for all $x \in [0,1]$. Because $f^{(k,m)}$ is an exact quadratic with constant second derivative $\rho$, Taylor expansion around $x^*$ holds without remainder:
\[
  f^{(k,m)}(x) - f^{(k,m)}(x^*)
  = (f^{(k,m)})'(x^*)(x - x^*) + \frac{\rho}{2}(x - x^*)^2
  \ge \frac{\rho}{2}(x - x^*)^2 \qquad \forall x \in [0,1].
\]
Evaluating at $x = q^{(k)}_{g_m}$ gives the per-coordinate sufficient decrease
\[
  F\big(q^{(k,m-1)}\big) - F\big(q^{(k,m)}\big)
  \ge \frac{\rho}{2}\big(q^{(k+1)}_{g_m} - q^{(k)}_{g_m}\big)^2.
\]
Summing over $m = 1,\dots,M$ telescopes the left-hand side and visits every coordinate once on the right-hand side, establishing~\eqref{eq:app_descent}.

\textbf{(3) Non-asymptotic bound, subsequence stationarity, and KL full-sequence convergence.}
Every term of $F(q)$ is non-negative on $[0,1]^M$, so $F(q) \ge 0$, while $F(\mathbf{0}) = \sum_i w_i = 1$. Summing~\eqref{eq:app_descent} from $k = 0$ to $K_{\text{sw}} - 1$ yields
\[
  \frac{\rho}{2}\sum_{k=0}^{K_{\text{sw}}-1} \big\|q^{(k+1)} - q^{(k)}\big\|_2^2
  \le F\big(q^{(0)}\big) - F\big(q^{(K_{\text{sw}})}\big) \le 1.
\]
Lower-bounding the sum by $K_{\text{sw}}$ times its minimum term gives~\eqref{eq:app_rate}, and letting $K_{\text{sw}} \to \infty$ yields
\[
  \sum_{k=0}^{\infty} \big\|q^{(k+1)} - q^{(k)}\big\|_2^2 \le \frac{2}{\rho} < \infty
  \implies \big\|q^{(k+1)} - q^{(k)}\big\|_2 \xrightarrow{k \to \infty} 0.
\]
By compactness of $[0,1]^M$, $\{q^{(k)}\}$ admits at least one limit point $q^* \in [0,1]^M$; let $q^{(k_j)} \to q^*$ be a convergent subsequence. For each $m \in \{1,\dots,M\}$, the intermediate vector satisfies
\[
  \big\|q^{(k_j, m-1)} - q^{(k_j)}\big\|_2^2
  = \sum_{s=1}^{m-1} \big(q^{(k_j+1)}_{g_s} - q^{(k_j)}_{g_s}\big)^2
  \le \big\|q^{(k_j+1)} - q^{(k_j)}\big\|_2^2 \xrightarrow{j \to \infty} 0,
\]
so $q^{(k_j, m-1)} \to q^*$ and $q^{(k_j+1)}_{g_m} \to q^*_{g_m}$. Passing to the limit in the coordinate update
\[
  q^{(k_j+1)}_{g_m} = \Pi_{[0,1]}\!\left(\frac{b_{g_m}\big(q^{(k_j, m-1)}_{-g_m}\big) - \lambda}{\rho}\right)
\]
by continuity of $\Pi_{[0,1]}$ and the polynomial $b_{g_m}$. Since $\partial_{q_g} F(q^*) = -b_g(q_{-g}^*) + \lambda + \rho q_g^*$ rearranges to $b_g(q_{-g}^*) - \lambda = \rho q_g^* - \partial_{q_g} F(q^*)$, substituting into the limit gives
\[
  q_g^* = \Pi_{[0,1]}\!\left(\frac{b_g(q_{-g}^*) - \lambda}{\rho}\right)
  = \Pi_{[0,1]}\!\left(q_g^* - \frac{1}{\rho}\frac{\partial F(q^*)}{\partial q_g}\right)
  \qquad \forall g \in \{1,\dots,M\}.
\]
Inspecting the three cases $q_g^* = 0$, $q_g^* \in (0,1)$, and $q_g^* = 1$ shows this fixed-point identity holds if and only if
\[
  \frac{\partial F(q^*)}{\partial q_g} \ge 0 \;\text{ if } q_g^* = 0, \qquad
  \frac{\partial F(q^*)}{\partial q_g} = 0 \;\text{ if } q_g^* \in (0,1), \qquad
  \frac{\partial F(q^*)}{\partial q_g} \le 0 \;\text{ if } q_g^* = 1,
\]
which is precisely $\mathbf{0} \in \nabla F(q^*) + \partial \delta_{[0,1]^M}(q^*)$, i.e., first-order KKT stationarity for $\min_{q \in [0,1]^M} F(q)$ (where $\delta_{[0,1]^M}$ denotes the convex indicator of $[0,1]^M$).

To upgrade subsequential convergence to \emph{single-point} convergence of the full sequence $\{q^{(k)}\}$ for a fixed cyclic order, we verify all hypotheses of the Kurdyka--\L{}ojasiewicz (KL) block-coordinate descent framework \citep{xu2013block,attouch2013convergence}:
\begin{enumerate}\setlength{\itemsep}{1pt}\setlength{\parskip}{0pt}\setlength{\topsep}{2pt}
  \item[(a)] \emph{Semi-algebraicity \& KL property:} $F$ is a real polynomial and $\delta_{[0,1]^M}$ is the indicator of a closed box (a finite intersection of linear inequalities), so $\Phi \triangleq F + \delta_{[0,1]^M}$ is proper, lower semi-continuous, bounded below by $0$, and semi-algebraic; hence $\Phi$ satisfies the KL inequality everywhere on $[0,1]^M$.
  \item[(b)] \emph{Smoothness \& sufficient decrease:} Since $F$ is a polynomial on the compact set $[0,1]^M$, $\nabla F$ is $L_F$-Lipschitz on $[0,1]^M$ with $L_F \triangleq \sup_{q \in [0,1]^M} \|\nabla^2 F(q)\|_2 < \infty$, and~\eqref{eq:app_descent} supplies quadratic sufficient decrease with modulus $\rho/2 > 0$.
  \item[(c)] \emph{Relative subgradient error bound:} At step $m$ of sweep $k$, first-order optimality of $q^{(k+1)}_{g_m}$ on $[0,1]$ gives
  \[
    -\frac{\partial F}{\partial q_{g_m}}\big(q^{(k,m)}\big) \in \partial \delta_{[0,1]}\big(q^{(k+1)}_{g_m}\big).
  \]
  Defining $v^{(k+1)} \in \mathbb{R}^M$ coordinate-wise gives $v^{(k+1)} \in \partial \Phi(q^{(k+1)})$ with
  \begin{align*}
    v^{(k+1)}_{g_m} &\triangleq \frac{\partial F}{\partial q_{g_m}}\big(q^{(k+1)}\big) - \frac{\partial F}{\partial q_{g_m}}\big(q^{(k,m)}\big), \\
    \big|v^{(k+1)}_{g_m}\big| &\le L_F \big\|q^{(k+1)} - q^{(k,m)}\big\|_2 \le L_F \big\|q^{(k+1)} - q^{(k)}\big\|_2
    \implies \big\|v^{(k+1)}\big\|_2 \le \sqrt{M}\, L_F \big\|q^{(k+1)} - q^{(k)}\big\|_2.
  \end{align*}
\end{enumerate}
By \citet[Thm.~2.8]{xu2013block} and \citet[Thm.~2.9]{attouch2013convergence}, properties (a)--(c) together with boundedness of $\{q^{(k)}\}$ imply finite trajectory length $\sum_{k=0}^\infty \|q^{(k+1)} - q^{(k)}\|_2 < \infty$ and convergence of the entire sequence $q^{(k)} \to q^*$ to a single KKT point $q^* \in [0,1]^M$. (When $F$ is non-convex, different cyclic permutations may converge to distinct KKT points; in implementation, each frame uses a fixed initial-gain permutation sorted by $R_g - \lambda$ and truncates at $K_{\text{relax}} = 5$ sweeps, which reduces the mean energy gap to $1.6\times 10^{-6}$ in \cref{app:synthetic}.)
\end{proof}

\smallskip
\noindent\rule{\linewidth}{0.4pt}
\smallskip

\paragraph{Proposition~\ref{prop:phase} (Restated: Quiescence, Explaining-Away \& Non-Dilution).}
\emph{Consider two valid registers $g, h$ (with all other registers inactive, $q_m = 0$ for $m \notin \{g,h\}$) having marginal coverages $R_g \triangleq \sum_i w_i r_g(i)$ and $R_h \triangleq \sum_i w_i r_h(i)$ ordered $R_g \ge R_h$, and shared coverage $S_{gh} \triangleq \sum_i w_i r_g(i) r_h(i) \in [0, R_h]$. Define $q_{g,\text{solo}}^* \triangleq \Pi_{[0,1]}\!\big(\rho^{-1}(R_g - \lambda)\big)$. On $[0,1]^2$,
\begin{equation}
  F(q_g, q_h) = 1 - (R_g - \lambda)q_g - (R_h - \lambda)q_h + S_{gh} q_g q_h + \frac{\rho}{2}\big(q_g^2 + q_h^2\big), \qquad
  \nabla^2 F = \begin{pmatrix}\rho & S_{gh}\\ S_{gh} & \rho\end{pmatrix},
  \label{eq:app_prop2_F}
\end{equation}
which is jointly strictly convex on $[0,1]^2$ if and only if $\rho > S_{gh}$. Its KKT equilibria satisfy:
\begin{enumerate}\vspace{-3pt}\setlength{\itemsep}{1pt}\setlength{\parskip}{0pt}
  \item \textbf{(Novelty quiescence)} $(q_g^*, q_h^*) = (0,0)$ is a KKT point---and the unique global minimizer on $[0,1]^2$, \emph{even without assuming $\rho > S_{gh}$}---\textbf{if and only if} $R_g \le \lambda$.
  \item \textbf{(1-sweep explaining-away)} Assume $R_g > \lambda$. Then $(q_g^*, q_h^*) = (q_{g,\text{solo}}^*, 0)$ (with $q_g^* > 0$) is a KKT point---and is reached in \emph{one} Gauss--Seidel sweep from $(0,0)$ under descending-gain order $(g,h)$---\textbf{if and only if}
  \begin{equation}
    R_h - S_{gh}\min\!\left(1,\, \frac{R_g - \lambda}{\rho}\right) \le \lambda.
    \label{eq:app_ea}
  \end{equation}
  When $\rho > S_{gh}$, this equilibrium is the unique global minimizer on $[0,1]^2$.
  \item \textbf{(Interior co-activation \& low-$\rho$ saturation)} Assume $\rho > S_{gh}$. An interior equilibrium $(q_g^*, q_h^*) \in (0,1)^2$ exists (and is the unique global minimizer) \textbf{if and only if}
  \begin{equation}
    R_h - \lambda > \frac{S_{gh}}{\rho}(R_g - \lambda) \qquad \text{and} \qquad \rho(R_g - \lambda) - S_{gh}(R_h - \lambda) < \rho^2 - S_{gh}^2,
    \label{eq:app_interior}
  \end{equation}
  with closed-form activations
  \begin{equation}
    q_g^* = \frac{\rho(R_g - \lambda) - S_{gh}(R_h - \lambda)}{\rho^2 - S_{gh}^2}, \qquad
    q_h^* = \frac{\rho(R_h - \lambda) - S_{gh}(R_g - \lambda)}{\rho^2 - S_{gh}^2}.
    \label{eq:app_interior_q}
  \end{equation}
  For disjoint evidence ($S_{gh} = 0$), this simplifies to $\lambda < R_h \le R_g < \lambda + \rho$ with $q_m^* = (R_m - \lambda)/\rho$.
\end{enumerate}
\emph{Low-$\rho$ saturation \& leakage amplification:} Whenever $\rho \le R_g - \lambda$ on a single-context view ($q_h^* = 0$), the dominant register clips at $q_g^* = 1$ (losing proportional calibration above $R_g = \lambda + \rho$), while any off-boundary residual leakage $\Delta_h \triangleq R_h - S_{gh} q_g^* > \lambda$ drives first-sweep secondary activation $q_h^{(1)} = \min\!\big(1, (\Delta_h - \lambda)/\rho\big)$ that scales inversely with $\rho$ (and persists at equilibrium whenever $R_g - S_{gh} q_h^{(1)} \ge \lambda + \rho$).}

\begin{proof}
\emph{Proof sketch.} For two active registers, $E_{\text{res}}$ reduces to a bilinear quadratic with Hessian off-diagonal $S_{gh}$, permitting closed-form solution of the box-projected KKT fixed-point equations across all three support regimes.

Expanding $\pi_i(q_g, q_h) = (1 - q_g r_g(i))(1 - q_h r_h(i)) = 1 - q_g r_g(i) - q_h r_h(i) + q_g q_h r_g(i) r_h(i)$ and summing against $w \in \Delta^{N_t - 1}$ gives $E_{\text{res}}(q_g, q_h) = 1 - R_g q_g - R_h q_h + S_{gh} q_g q_h$, yielding~\eqref{eq:app_prop2_F}. Since $0 \le r_g(i) \le 1$, we have $0 \le w_i r_g(i) r_h(i) \le w_i r_h(i)$, so $S_{gh} \in [0, R_h]$. The eigenvalues of $\nabla^2 F$ are $\rho + S_{gh} > 0$ and $\rho - S_{gh}$, so $F$ is strictly convex iff $\rho > S_{gh}$. Moreover, coordinate gains from~\eqref{eq:app_bg} reduce to $b_g(q_h) = R_g - S_{gh} q_h$ and $b_h(q_g) = R_h - S_{gh} q_g$, so by Proposition~\ref{prop:convergence}(1), $(q_g^*, q_h^*) \in [0,1]^2$ is a KKT point iff
\begin{equation}
  q_g^* = \Pi_{[0,1]}\!\left(\frac{R_g - \lambda - S_{gh} q_h^*}{\rho}\right), \qquad
  q_h^* = \Pi_{[0,1]}\!\left(\frac{R_h - \lambda - S_{gh} q_g^*}{\rho}\right).
  \label{eq:app_2d_kkt}
\end{equation}

\textbf{(i) Quiescence.}
Substituting $(0,0)$ into~\eqref{eq:app_2d_kkt} holds iff $R_g - \lambda \le 0$ and $R_h - \lambda \le 0$, which reduces to $R_g \le \lambda$ since $R_g \ge R_h$. Moreover, when $R_g \le \lambda$ (hence $R_h \le \lambda$), for every $(q_g, q_h) \in [0,1]^2 \setminus \{(0,0)\}$ we have
\[
  F(q_g, q_h) - F(0,0)
  = (\lambda - R_g)q_g + (\lambda - R_h)q_h + S_{gh} q_g q_h + \frac{\rho}{2}\big(q_g^2 + q_h^2\big)
  \ge \frac{\rho}{2}\big(q_g^2 + q_h^2\big) > 0,
\]
because $S_{gh}, q_g, q_h \ge 0$ and $\rho > 0$. Thus $(0,0)$ is the unique global minimizer for \emph{all} $\rho > 0$, even when $\rho \le S_{gh}$.

\textbf{(ii) 1-sweep explaining-away.}
Assume $R_g > \lambda$, so $q_{g,\text{solo}}^* = \min\!\big(1, (R_g - \lambda)/\rho\big) \in (0,1]$. Setting $q_h^* = 0$ in~\eqref{eq:app_2d_kkt} forces $q_g^* = q_{g,\text{solo}}^*$ and
\[
  q_h^* = 0 \iff R_h - S_{gh}\, q_{g,\text{solo}}^* \le \lambda,
\]
which is~\eqref{eq:app_ea}. Starting from $(0,0)$ with descending-gain order $(g,h)$ (matching \texttt{PEBA}'s initial-gain sort since $R_g \ge R_h$), the first sweep computes
\[
  q_g^{(1)} = q_{g,\text{solo}}^*, \qquad
  q_h^{(1)} = \Pi_{[0,1]}\!\left(\frac{R_h - S_{gh} q_{g,\text{solo}}^* - \lambda}{\rho}\right) = 0,
\]
which is already a fixed point of~\eqref{eq:app_2d_kkt} for all subsequent sweeps. (When $\rho > S_{gh}$ and $R_h > \lambda$, the reversed order $(h,g)$ first activates $q_h > 0$ before dampening it toward the unique equilibrium on later sweeps, explaining why sorting by $R_g - \lambda$ yields 1-sweep termination.) Under $\rho > S_{gh}$, strict convexity implies uniqueness of the global minimizer.

\textbf{(iii) Interior co-activation and boundary regimes.}
Assume $\rho > S_{gh}$, so $\det(\nabla^2 F) = \rho^2 - S_{gh}^2 > 0$. An interior KKT point $(q_g^*, q_h^*) \in (0,1)^2$ exists iff the unique solution to the unconstrained linear system
\[
  \rho q_g + S_{gh} q_h = R_g - \lambda, \qquad
  S_{gh} q_g + \rho q_h = R_h - \lambda,
\]
given by~\eqref{eq:app_interior_q}, lies strictly in $(0,1)^2$. Subtracting the two coordinates gives
\[
  q_g^* - q_h^* = \frac{(\rho + S_{gh})(R_g - R_h)}{\rho^2 - S_{gh}^2} = \frac{R_g - R_h}{\rho - S_{gh}} \ge 0,
\]
so $q_h^* \le q_g^*$. Consequently, $(q_g^*, q_h^*) \in (0,1)^2$ holds iff $q_h^* > 0$ and $q_g^* < 1$, which rearrange directly into the two inequalities of~\eqref{eq:app_interior}. Setting $S_{gh} = 0$ immediately recovers $\lambda < R_h \le R_g < \lambda + \rho$ and $q_m^* = (R_m - \lambda)/\rho$. For completeness, the remaining boundary equilibria under $\rho > S_{gh}$ are:
\begin{align*}
  \text{(a) }\; (1, q_h^*),\;\; q_h^* = \frac{R_h - S_{gh} - \lambda}{\rho} \in (0,1)
  &\iff R_g - S_{gh} q_h^* \ge \lambda + \rho \;\text{ and }\; \lambda + S_{gh} < R_h < \lambda + S_{gh} + \rho; \\
  \text{(b) }\; (1, 1) \quad (\text{dual saturation})
  &\iff R_h \ge \lambda + S_{gh} + \rho \quad (\text{hence } R_g \ge \lambda + S_{gh} + \rho).
\end{align*}
Low-$\rho$ clipping and first-sweep leakage amplification follow directly from $q_{g,\text{solo}}^* = 1 \iff \rho \le R_g - \lambda$ and $q_h^{(1)} = \Pi_{[0,1]}\!\big(\rho^{-1}(\Delta_h - \lambda)\big)$.
\end{proof}

\noindent\textbf{Corollary~2.1 (Structural Contrast with Simplex $\Delta^{M-1}$ Slot Routing).}
\emph{Any competitive routing mechanism constraining $q \in \Delta^{M-1} = \{q \in \mathbb{R}_{\ge 0}^M : \sum_m q_m = 1\}$ suffers two irreducible defects relative to $[0,1]^M$ ($M \ge 2$):
(i) \textbf{novelty failure}: on an unseen view with $r_m(i) = 0$ for all $m,i$ ($R_m = 0 \le \lambda$), \texttt{PEBA} uniquely returns $q^* = \mathbf{0}$ (triggering clean birth via \cref{prop:birth}), whereas $\mathbf{0} \notin \Delta^{M-1}$ forces $\sum_m q_m^* = 1$ across irrelevant slots; and
(ii) \textbf{zero-sum symmetric dilution}: for two equally supported contexts ($R_g = R_h = R$), any permutation-symmetric objective with a unique minimizer on $\Delta^{M-1}$ (or any symmetric minimizer thereof) enforces $q_g^* = q_h^* \le 1/2$ via $\sum_m q_m^* = 1$, whereas for $\rho > S_{gh}$, \texttt{PEBA}'s unique equilibrium is $q_g^* = q_h^* = \min\!\big(1, (R - \lambda)/(\rho + S_{gh})\big)$---free of the $\sum_m q_m = 1$ budget constraint and reaching $1$ once $R \ge \lambda + \rho + S_{gh}$.}

\begin{proof}
For (i), $\mathbf{0}$ violates $\sum_m q_m = 1$, whereas \texttt{PEBA} returns $q^* = \mathbf{0}$ by Proposition~\ref{prop:phase}(i). For (ii), permutation symmetry sets $q_g^* = q_h^*$, so on $\Delta^{M-1}$ we must have
\[
  2 q_g^* \le \sum_{m=1}^{M} q_m^* = 1 \implies q_g^* = q_h^* \le \frac{1}{2}.
\]
By contrast, in \texttt{PEBA} under $\rho > S_{gh}$ (strict convexity, hence a unique KKT point on $[0,1]^2$), setting $q_g = q_h = q$ in~\eqref{eq:app_2d_kkt} yields the scalar fixed-point equation
\[
  q = \Pi_{[0,1]}\!\left(\frac{R - \lambda - S_{gh} q}{\rho}\right)
  \iff q^* = \min\!\left(1,\, \frac{R - \lambda}{\rho + S_{gh}}\right) \quad (R > \lambda),
\]
and $q^* = 0$ when $R \le \lambda$ (since $(\rho + S_{gh})q = R - \lambda$ for $q \in (0,1)$ and $R - \lambda - S_{gh} \ge \rho$ at $q = 1$).
\end{proof}

\noindent\emph{Empirical Scope Note (Monocular $8\times 12$ Doorway Apertures).}
On real monocular $8\times 12$ indoor walkthroughs (\cref{sec:exp_main}), distant next-room apertures visible through a doorway typically subtend only a small fraction of the $8\times 12$ grid, so partial key resonance ($r_h(i) < 1$) and online rarity weighting ($\iota_i$) often leave $R_h$ near or below the activation floor $\lambda = 0.05$; interior co-activation is therefore rarely triggered on real doorway frames, and empirical gains of $[0,1]^{M_t}$ over $\Delta^{K-1}$ competitive slots (\cref{tab:ablations}A-b) stem primarily from Regimes~(i)--(ii) (novelty quiescence and explaining-away) and non-dilution of the dominant active scene rather than macroscopic boundary co-activation lift (\cref{app:metrics}).

\smallskip
\noindent\rule{\linewidth}{0.4pt}
\smallskip

\paragraph{Proposition~\ref{prop:birth} (Restated: Surprise-Gated Scene Birth).}
\emph{Consider the joint minimum-description-length (MDL) objective $\tilde{F}(M, q) \triangleq F_M(q) + \Lambda_{\text{birth}} M$ over register count $M \in \mathbb{N}_0$ and activations $q \in [0,1]^M$, with creation penalty $\Lambda_{\text{birth}} \ge \rho/2$ ($\rho > 0$, $\lambda \ge 0$). Given relaxed activations $q^* \in [0,1]^M$ with residual $E_{\text{res}}(q^*) = \sum_i w_i \pi_i(q^*)$, consider spawning a newborn register $g_{\text{new}} = M + 1$ with affinities $r_{\text{new}}(i) \in [0,1]$ and residual-weighted newborn affinity
\begin{equation}
  G_{\text{new}} \triangleq \sum_{i=1}^{N_t} w_i\,\pi_i(q^*)\, r_{\text{new}}(i) \in \big[0, E_{\text{res}}(q^*)\big].
  \label{eq:app_gnew}
\end{equation}
Holding $q_{1:M} = q^*$ fixed, the exact MDL energy change at newborn activation $q_{\text{new}} \in [0,1]$ is
\begin{equation}
  \Delta\tilde{F}(q_{\text{new}}) \triangleq \tilde{F}\big(M + 1, [q^*, q_{\text{new}}]\big) - \tilde{F}(M, q^*)
  = -G_{\text{new}}\, q_{\text{new}} + \lambda\, q_{\text{new}} + \frac{\rho}{2} q_{\text{new}}^2 + \Lambda_{\text{birth}}.
  \label{eq:app_dF_mdl}
\end{equation}
Then: (1) $\min_{q_{\text{new}} \in [0,1]} \Delta\tilde{F}(q_{\text{new}}) < 0$ \textbf{if and only if} $G_{\text{new}} > \Lambda_{\text{birth}} + \lambda + \rho/2$; (2) fractional activations $q_{\text{new}}^* \in (0,1)$ \emph{never} lower $\tilde{F}$, so whenever a birth lowers $\tilde{F}$ the unique optimal newborn activation jumps discontinuously from $0$ directly to $q_{\text{new}}^* = 1$; and (3) under exact unit seeding ($r_{\text{new}}(i) \equiv 1$, giving $G_{\text{new}} = E_{\text{res}}(q^*)$), spawning lowers $\tilde{F}$ \textbf{if and only if} $E_{\text{res}}(q^*) > \gamma_{\text{birth}} \triangleq \Lambda_{\text{birth}} + \lambda + \rho/2$.}

\begin{proof}
\emph{Proof sketch.} Holding $q^*$ fixed makes the incremental MDL energy $\rho$-strongly convex in $q_{\text{new}}$, and the structural penalty floor $\Lambda_{\text{birth}} \ge \rho/2$ keeps its value strictly positive across the entire open interval $q_{\text{new}} \in (0, 1)$, forcing optimal birth to jump discontinuously from $0$ to $q_{\text{new}}^* = 1$.

Multiplying each token's unexplained probability $\pi_i(q^*)$ by $(1 - q_{\text{new}} r_{\text{new}}(i))$ gives
\[
  E_{\text{res}}\big([q^*, q_{\text{new}}]\big)
  = \sum_{i=1}^{N_t} w_i\,\pi_i(q^*)\big(1 - q_{\text{new}} r_{\text{new}}(i)\big)
  = E_{\text{res}}(q^*) - G_{\text{new}}\, q_{\text{new}}.
\]
Adding the sparsity, damping, and structural increments $\lambda q_{\text{new}} + (\rho/2) q_{\text{new}}^2 + \Lambda_{\text{birth}}$ yields~\eqref{eq:app_dF_mdl}. (If $E_{\text{res}}(q^*) = 0$, then $G_{\text{new}} = 0$ and $\Delta\tilde{F}(q_{\text{new}}) \ge \Lambda_{\text{birth}} \ge \rho/2 > 0$ for all $q_{\text{new}} \in [0,1]$, so no birth is triggered.)

Set $\mu \triangleq G_{\text{new}} - \lambda$. By Proposition~\ref{prop:convergence}(1), $\Delta\tilde{F}(q_{\text{new}})$ is $\rho$-strongly convex on $[0,1]$ with unique minimizer $q_{\text{new}}^* = \Pi_{[0,1]}(\mu/\rho)$. We exhaust all three cases:
\begin{itemize}\setlength{\itemsep}{1pt}\setlength{\parskip}{0pt}\setlength{\topsep}{2pt}
  \item \emph{Case 1 ($\mu \le 0$):} $q_{\text{new}}^* = 0$ and $\Delta\tilde{F}(0) = \Lambda_{\text{birth}} \ge \rho/2 > 0$.
  \item \emph{Case 2 ($0 < \mu < \rho$):} $q_{\text{new}}^* = \mu/\rho \in (0,1)$, which yields
  \[
    \Delta\tilde{F}(q_{\text{new}}^*)
    = -\mu\cdot\frac{\mu}{\rho} + \frac{\rho}{2}\cdot\frac{\mu^2}{\rho^2} + \Lambda_{\text{birth}}
    = -\frac{\mu^2}{2\rho} + \Lambda_{\text{birth}}
    > -\frac{\rho}{2} + \frac{\rho}{2} = 0,
  \]
  strictly ruling out every fractional activation $q_{\text{new}}^* \in (0,1)$ (under \texttt{PEBA}'s $\rho = 0.30$ and $\Lambda_{\text{birth}} = 0.45$, $\Delta\tilde{F}(q_{\text{new}}^*) > -0.15 + 0.45 = +0.30$ across the entire open interval $(0,1)$).
  \item \emph{Case 3 ($\mu \ge \rho$):} $q_{\text{new}}^* = 1$, which lowers the MDL objective iff
  \[
    \Delta\tilde{F}(1) = -\mu + \frac{\rho}{2} + \Lambda_{\text{birth}} < 0
    \iff \mu > \Lambda_{\text{birth}} + \frac{\rho}{2}
    \iff G_{\text{new}} > \Lambda_{\text{birth}} + \lambda + \frac{\rho}{2}.
  \]
  Because $\Lambda_{\text{birth}} \ge \rho/2$, the condition $\mu > \Lambda_{\text{birth}} + \rho/2$ automatically implies $\mu > \rho$, confirming Case~3 and strict uniqueness of $q_{\text{new}}^* = 1$.
\end{itemize}
Setting $r_{\text{new}}(i) \equiv 1$ gives $G_{\text{new}} = E_{\text{res}}(q^*)$ and recovers $\gamma_{\text{birth}} = \Lambda_{\text{birth}} + \lambda + \rho/2$. Furthermore, re-relaxing $q_{1:M}$ after birth can only decrease $F_{M+1}$ further, so $E_{\text{res}}(q^*) > \gamma_{\text{birth}}$ is also a \emph{sufficient} condition for the jointly re-relaxed MDL energy to decrease.

\emph{Implementation Parity Note.} \texttt{PEBA}'s calibrated parameters $(\lambda, \rho, \gamma_{\text{birth}}) = (0.05, 0.30, 0.65)$ correspond to $\Lambda_{\text{birth}} = 0.45 > 0.15 = \rho/2$, firmly inside the first-order jump regime. In implementation, frame~$1$ ($M_0 = 0$) spawns unconditionally, non-initial births require $N_t \ge 3$ visible tokens, and when the hardware ceiling $M_{\max} = 32$ is reached (never hit indoors; \cref{app:arch}, Table~\ref{tab:mmax_sweep}), the closest register pair merges. Under multi-facet recruitment ($L = 64$, spherical packing threshold $\tau_{\text{new}} = 0.75$) and finite $\beta$, a newborn register seeded on the current frame satisfies $\bar{r}_{\text{new}} \triangleq G_{\text{new}}/E_{\text{res}}(q^*) \in (0, 1]$ (with $\bar{r}_{\text{new}} \approx 1$, approaching $1$ as $\beta \to \infty$ when every residual token matches a recruited facet, and strictly $< 1$ at finite $\beta$ or when non-recruited tokens sit in $(s_0, 1)$), scaling the fixed-$q^*$ MDL threshold to $\gamma_{\text{birth}}/\bar{r}_{\text{new}}$.
\end{proof}

\smallskip
\noindent\rule{\linewidth}{0.4pt}
\smallskip

\paragraph{Proposition~\ref{prop:antisoup} (Restated: Preventing Visual ``Feature Soup'' via Value-Anchored Facets).}
\emph{Let $\{e_1,\dots,e_K\} \subset \mathbb{S}^{d_v - 1}$ ($K \ge 2$) be mutually orthonormal frozen landmark values ($e_i^\top e_j = \delta_{ij}$), with readout similarity floor $s_0^{\text{read}} \in (0,1)$ ($s_0^{\text{read}} = 0.50$ in \cref{prop:antisoup}). Consider consolidation steps observing all $K$ landmarks under uniform token weights and unit register responsibility via ungated spherical running means
\begin{equation}
  V_{g,\ell}^{(t+1)} = \operatorname{norm}\!\Big(\big(1 - \eta_{g,\ell}^{(t)}\big) V_{g,\ell}^{(t)} + \eta_{g,\ell}^{(t)} \operatorname{norm}\!\big(\Delta V_{g,\ell}^{(t)}\big)\Big), \qquad
  \Delta V_{g,\ell}^{(t)} = \sum_{i=1}^{K} a_{g,\ell,i}^{(t)}\, e_i,
  \label{eq:app_val_update}
\end{equation}
with arbitrary step sizes $\eta_{g,\ell}^{(t)} \in (0,1]$ and inverse temperature $\beta > 0$. Then:
\begin{enumerate}\vspace{-3pt}\setlength{\itemsep}{1pt}\setlength{\parskip}{0pt}
  \item[(i)] \textbf{(Single-slot collapse, $L=1$)} For \emph{any} unit vector $v \in \mathbb{S}^{d_v - 1}$, $\min_{1 \le i \le K} v^\top e_i \le 1/\sqrt{K}$, and at most $\lceil (s_0^{\text{read}})^{-2}\rceil - 1$ landmarks satisfy $v^\top e_i > s_0^{\text{read}}$ (at most $3$ at $s_0^{\text{read}} = 0.50$). The symmetric centroid $\bar{v} = K^{-1/2}\sum_{i=1}^K e_i$ yields $g_{\text{sim}}(e_i) = 0$ for all $i$ whenever $K \ge (s_0^{\text{read}})^{-2}$ ($K \ge 4$ at $s_0^{\text{read}} = 0.50$).
  \item[(ii)] \textbf{(Key-routed collapse for \emph{any} $L \ge 1$)} Let $\delta_k \triangleq \max_{1 \le i,j \le K}\|k_i - k_j\|_2$ be the intra-scene key diameter of $\{k_1,\dots,k_K\} \subset \mathbb{S}^{d_k - 1}$. If writes route by \emph{key} softmax for any $L \ge 1$ and any unit facet keys $\{K_{g,\ell}\}_{\ell=1}^L \subset \mathbb{S}^{d_k - 1}$,
  \begin{equation}
    a^{\text{key}}_{g,\ell,i} = \frac{\exp(\beta K_{g,\ell}^\top k_i)}{\sum_{\ell'=1}^{L} \exp(\beta K_{g,\ell'}^\top k_i)}
    \implies
    \max_{1 \le \ell \le L} \big(V_{g,\ell}^*\big)^\top e_i \le \frac{e^{2\beta\delta_k}}{\sqrt{K}} \xrightarrow{\delta_k \to 0} \frac{1}{\sqrt{K}} \qquad \forall i \in \{1,\dots,K\},
    \label{eq:app_key_soup}
  \end{equation}
  at every stationary facet $V_{g,\ell}^*$.
  \item[(iii)] \textbf{(All-time polar-cap stability under value-anchored routing, $L \ge K$)} Under greedy recruitment threshold $\tau_{\text{new}} \in (0, 12/13)$ (in \texttt{PEBA}, $\tau_{\text{new}} = 0.75 < 12/13 \approx 0.923$) and \emph{value-anchored} routing $a^{\text{val}}_{g,\ell,i} = \operatorname{softmax}_{\ell \in \mathcal{L}_g}(\beta V_{g,\ell}^\top e_i)$, if $\beta \ge 2\ln(3K)$ (satisfied at $\beta = 12$ for all $K \le 134$), then for \emph{every} $t \ge 0$, \emph{every} schedule $\eta_{g,\ell}^{(t)} \in (0,1]$, and \emph{even at exact key alignment $\delta_k = 0$ ($k_1 = \dots = k_K = c_g$)}, the facet count stays $|\mathcal{L}_g| = K$ and
  \begin{equation}
    \max_{\ell \in \mathcal{L}_g} \big(V_{g,\ell}^{(t)}\big)^\top e_i \ge \frac{12}{13} > 0.923 \qquad \forall t \ge 0,\;\forall i \in \{1,\dots,K\}.
    \label{eq:app_cap}
  \end{equation}
  Moreover, at $\beta = 12$ and $K \le 64$, tightening the cap to $\gamma = 0.9999$ establishes $\max_{\ell \in \mathcal{L}_g} (V_{g,\ell}^{(t)})^\top e_i \ge 0.9999$ for all $t \ge 0$ (and $> 1 - 2\times 10^{-9}$ at any fixed point), while keys initialized at (or converging to) $c_g$ satisfy $K_{g,\ell}^{(t)} = c_g$.
\end{enumerate}}

\begin{proof}
\emph{Proof sketch.} Bessel's inequality bounds any single unit vector against $K$ orthonormal landmarks (i); Cauchy--Schwarz bounds key-softmax weight ratios within $e^{2\beta\delta_k}$ as keys contract, forcing near-uniform landmark averaging (ii); whereas value-routed vMF weights attenuate cross-landmark leakage exponentially, making a polar cap around each landmark forward-invariant for all $t \ge 0$ (iii).

Because softmax weights satisfy $a_{g,\ell,i}^{(t)} > 0$ and $\{e_1,\dots,e_K\}$ are orthonormal,
\[
  \big\|\Delta V_{g,\ell}^{(t)}\big\|_2 = \left(\sum_{i=1}^{K} \big(a_{g,\ell,i}^{(t)}\big)^2\right)^{\!1/2} > 0,
\]
so $\operatorname{norm}(\Delta V_{g,\ell}^{(t)})$ is well-defined at every step.

\textbf{(i) Single-slot Bessel bound.}
Extending $\{e_1,\dots,e_K\}$ to an orthonormal basis of $\mathbb{R}^{d_v}$ yields Bessel's inequality for any $v \in \mathbb{S}^{d_v - 1}$:
\[
  \sum_{i=1}^{K} (v^\top e_i)^2 \le \|v\|_2^2 = 1
  \implies K \min_{1 \le i \le K} (v^\top e_i)^2 \le 1
  \implies \min_{1 \le i \le K} v^\top e_i \le \frac{1}{\sqrt{K}},
\]
since any negative inner product already satisfies $v^\top e_i < 0 < 1/\sqrt{K}$. If $m$ landmarks satisfy $v^\top e_i > s_0^{\text{read}} > 0$, then
\[
  m\,(s_0^{\text{read}})^2 < \sum_{i=1}^{K} (v^\top e_i)^2 \le 1
  \implies m < (s_0^{\text{read}})^{-2}
  \implies m \le \big\lceil (s_0^{\text{read}})^{-2}\big\rceil - 1
\]
(at most $3$ landmarks at $s_0^{\text{read}} = 0.50$). In particular, the symmetric centroid $\bar{v} = K^{-1/2}\sum_{j=1}^K e_j$ satisfies, for all $K \ge (s_0^{\text{read}})^{-2}$,
\[
  \bar{v}^\top e_i = \frac{1}{\sqrt{K}} \le s_0^{\text{read}}
  \implies g_{\text{sim}}(e_i) = \Pi_{[0,1]}\!\left(\frac{\bar{v}^\top e_i - s_0^{\text{read}}}{1 - s_0^{\text{read}}}\right) = 0 \qquad \forall i \in \{1,\dots,K\}.
\]

\textbf{(ii) Key-routed collapse.}
At any fixed point $u = V_{g,\ell}^* \in \mathbb{S}^{d_v - 1}$ of~\eqref{eq:app_val_update} with target $w = \operatorname{norm}(\Delta V_{g,\ell}) \in \mathbb{S}^{d_v - 1}$ and step size $\eta \in (0,1]$, setting $c \triangleq \|(1-\eta)u + \eta w\|_2 > 0$ gives
\[
  (1 - \eta)u + \eta w = c u \implies \eta w = \big(c - (1 - \eta)\big)u.
\]
Since $\|u\|_2 = \|w\|_2 = 1$, either $c - (1-\eta) = \eta$ (so $c = 1$ and $u = w$) or $c - (1-\eta) = -\eta$ (so $c = 1 - 2\eta$ and $u = -w$, which requires $\eta < 1/2$ and places $u$ in the strictly negative half-space $u^\top e_i < 0 < 1/\sqrt{K}$). Hence, whenever $u^\top e_i > 0$ for any $i$, we must have $V_{g,\ell}^* = \operatorname{norm}(\Delta V_{g,\ell})$.

Now fix $\ell \in \{1,\dots,L\}$ and $i, j \in \{1,\dots,K\}$. By Cauchy--Schwarz, $|K_{g,\ell'}^\top(k_i - k_j)| \le \|K_{g,\ell'}\|_2 \|k_i - k_j\|_2 \le \delta_k$ for all $\ell'$, so
\[
  \exp(\beta K_{g,\ell}^\top k_i) \le e^{\beta\delta_k}\exp(\beta K_{g,\ell}^\top k_j), \qquad
  \sum_{\ell'=1}^{L} \exp(\beta K_{g,\ell'}^\top k_j) \le e^{\beta\delta_k}\sum_{\ell'=1}^{L} \exp(\beta K_{g,\ell'}^\top k_i).
\]
Multiplying these two inequalities bounds the softmax weight ratio:
\[
  \frac{a^{\text{key}}_{g,\ell,i}}{a^{\text{key}}_{g,\ell,j}}
  = \frac{\exp(\beta K_{g,\ell}^\top k_i)}{\exp(\beta K_{g,\ell}^\top k_j)} \cdot \frac{\sum_{\ell'=1}^L \exp(\beta K_{g,\ell'}^\top k_j)}{\sum_{\ell'=1}^L \exp(\beta K_{g,\ell'}^\top k_i)}
  \le e^{2\beta\delta_k}
  \implies a^{\text{key}}_{g,\ell,j} \ge e^{-2\beta\delta_k}\, a^{\text{key}}_{g,\ell,i}.
\]
By orthonormality of $\{e_1,\dots,e_K\}$, $\Delta V_{g,\ell}^\top e_i = \sum_{j=1}^K a^{\text{key}}_{g,\ell,j} (e_j^\top e_i) = a^{\text{key}}_{g,\ell,i}$ while
\[
  \|\Delta V_{g,\ell}\|_2
  = \left(\sum_{j=1}^{K} \big(a^{\text{key}}_{g,\ell,j}\big)^2\right)^{\!1/2}
  \ge \left(K\,\big(e^{-2\beta\delta_k}\, a^{\text{key}}_{g,\ell,i}\big)^2\right)^{\!1/2}
  = \sqrt{K}\, e^{-2\beta\delta_k}\, a^{\text{key}}_{g,\ell,i},
\]
whence
\[
  \big(V_{g,\ell}^*\big)^\top e_i = \frac{\Delta V_{g,\ell}^\top e_i}{\|\Delta V_{g,\ell}\|_2} = \frac{a^{\text{key}}_{g,\ell,i}}{\|\Delta V_{g,\ell}\|_2} \le \frac{e^{2\beta\delta_k}}{\sqrt{K}} \qquad \forall \ell \in \{1,\dots,L\},\;\forall i \in \{1,\dots,K\}.
\]
(This bound is non-vacuous whenever $\delta_k < (\ln K)/(4\beta)$ and tightens monotonically to $1/\sqrt{K}$ as $\delta_k \to 0$.)

\textbf{(iii) Inductive polar-cap invariance under value-anchored routing.}
At $t = 0$, greedy recruitment with $\tau_{\text{new}} \in (0, 12/13)$ checks $\max_{\ell' < \ell} e_{\ell'}^\top e_\ell = 0 < \tau_{\text{new}}$ and thus initializes $K$ facets $V_{g,\ell}^{(0)} = e_\ell$ ($\ell = 1,\dots,K$). For any $\gamma \in (0,1)$, define the polar-cap product set
\[
  \mathcal{C}_\gamma \triangleq \Big\{(V_{g,1},\dots,V_{g,K}) \in (\mathbb{S}^{d_v - 1})^K : V_{g,\ell}^\top e_\ell \ge \gamma \;\;\forall \ell \in \{1,\dots,K\}\Big\}.
\]
We use two elementary facts for any $\gamma \in (0,1)$:
\begin{enumerate}\setlength{\itemsep}{1pt}\setlength{\parskip}{0pt}\setlength{\topsep}{2pt}
  \item[(a)] \emph{Off-diagonal Bessel bound:} If $V \in \mathcal{C}_\gamma$, then $(V_{g,\ell}^\top e_\ell)^2 + (V_{g,\ell}^\top e_i)^2 \le 1$ implies $|V_{g,\ell}^\top e_i| \le \sqrt{1 - \gamma^2}$ for all $i \ne \ell$.
  \item[(b)] \emph{Normalized convex-combination invariance:} If $u, w \in \mathbb{S}^{d_v - 1}$ satisfy $u^\top e_\ell \ge \gamma > 0$ and $w^\top e_\ell \ge \gamma > 0$, then for any $\eta \in (0,1]$, $\|(1-\eta)u + \eta w\|_2 \le (1-\eta)\|u\|_2 + \eta\|w\|_2 = 1$ while $((1-\eta)u + \eta w)^\top e_\ell \ge \gamma > 0$, so $\operatorname{norm}((1-\eta)u + \eta w)^\top e_\ell \ge \gamma$.
\end{enumerate}
Set $\gamma = 12/13$, so $V^{(0)} \in \mathcal{C}_{12/13}$. Suppose $V^{(t)} \in \mathcal{C}_{12/13}$ with $|\mathcal{L}_g| = K$. First, for every landmark $i$, $\max_\ell (V_{g,\ell}^{(t)})^\top e_i \ge (V_{g,i}^{(t)})^\top e_i \ge 12/13 > \tau_{\text{new}}$, so greedy recruitment spawns \emph{zero} duplicate facets and $|\mathcal{L}_g| = K$ is preserved. Second, by fact~(a), $\sqrt{1 - \gamma^2} = 5/13$, giving separation margin $\gamma - \sqrt{1 - \gamma^2} = 7/13 > 1/2$. Under $\beta \ge 2\ln(3K)$, the attenuation factor $\psi \triangleq e^{-\beta(\gamma - \sqrt{1 - \gamma^2})}$ satisfies
\[
  \psi < e^{-\beta/2} \le \frac{1}{3K}.
\]
Bounding the value-routed softmax weights $a^{\text{val}}_{g,\ell,i} = \exp(\beta V_{g,\ell}^\top e_i) / \sum_{\ell' \in \mathcal{L}_g} \exp(\beta V_{g,\ell'}^\top e_i)$ (dropping all denominator terms except $\ell' = i$ in the second inequality) gives
\begin{align*}
  a^{\text{val}}_{g,\ell,\ell} &\ge \frac{e^{\beta\gamma}}{e^{\beta\gamma} + (K-1)e^{\beta\sqrt{1-\gamma^2}}} = \frac{1}{1 + (K-1)\psi}, \\
  a^{\text{val}}_{g,\ell,i} &\le \frac{e^{\beta\sqrt{1-\gamma^2}}}{e^{\beta\gamma}} = \psi \qquad (\forall i \ne \ell).
\end{align*}
Combining both bounds yields
\[
  \frac{a^{\text{val}}_{g,\ell,i}}{a^{\text{val}}_{g,\ell,\ell}} \le \big(1 + (K-1)\psi\big)\psi < \frac{4}{3}\cdot\frac{1}{3K} = \frac{4}{9K} \qquad (\forall i \ne \ell).
\]
By orthonormality of $\{e_1,\dots,e_K\}$, dividing numerator and denominator by $a^{\text{val}}_{g,\ell,\ell} > 0$ and using $(K - 1)/K^2 \le 1/4$ for all $K \ge 2$ gives
\[
  \operatorname{norm}\!\big(\Delta V_{g,\ell}^{(t)}\big)^\top e_\ell
  = \frac{a^{\text{val}}_{g,\ell,\ell}}{\sqrt{\sum_{i=1}^{K}\big(a^{\text{val}}_{g,\ell,i}\big)^2}}
  = \frac{1}{\sqrt{1 + \sum_{i \ne \ell} \big(a^{\text{val}}_{g,\ell,i}/a^{\text{val}}_{g,\ell,\ell}\big)^2}}
  > \frac{1}{\sqrt{1 + (K-1)\frac{16}{81 K^2}}}
  \ge \frac{1}{\sqrt{1 + \frac{4}{81}}} > \frac{12}{13},
\]
using $(13/12)^2 - 1 = 25/144 \approx 0.1736 > 4/81 \approx 0.0494$. By fact~(b), $V^{(t+1)} \in \mathcal{C}_{12/13}$, completing the induction for all $t \ge 0$ and proving~\eqref{eq:app_cap}.

\emph{Sharpness at $\beta = 12, K \le 64$.} From $\mathcal{C}_{12/13}$ alone, whenever $\beta \ge 13\ln(16/9) = 26\ln(4/3) \approx 7.48$ we have $(16/9)e^{-14\beta/13} \le e^{-\beta}$, giving
\[
  \big(1 + (K-1)\psi\big)^2 \psi^2 < \frac{16}{9} e^{-14\beta/13} \le e^{-\beta}
  \implies \operatorname{norm}\!\big(\Delta V_{g,\ell}^{(t)}\big)^\top e_\ell \ge \big(1 + (K-1)e^{-\beta}\big)^{-1/2} \ge 1 - \frac{K-1}{2}e^{-\beta}
\]
(already $> 0.99990$ for $K \le 32$ and $> 0.99980$ for $K \le 64$). Applying the \emph{exact same} induction to $\mathcal{C}_{\gamma_2}$ at $\gamma_2 = 0.9999$ (noting $V^{(0)} \in \mathcal{C}_{0.9999}$) gives $\sqrt{1 - \gamma_2^2} < 0.01415$, $\psi_2 = e^{-12(\gamma_2 - \sqrt{1 - \gamma_2^2})} < 7.3\times 10^{-6}$, $(K-1)\psi_2 < 4.7\times 10^{-4}$ for $K \le 64$, and
\[
  \operatorname{norm}\!\big(\Delta V_{g,\ell}^{(t)}\big)^\top e_\ell
  \ge \frac{1}{\sqrt{1 + (K-1)\big(1 + (K-1)\psi_2\big)^2 \psi_2^2}}
  > 1 - 2\times 10^{-9} > 0.9999 \qquad (\forall t \ge 0).
\]
Finally, when $k_1 = \dots = k_K = c_g$, any convex combination of identical keys normalizes to $\operatorname{norm}(\Delta K_{g,\ell}^{(t)}) = c_g$, keeping $K_{g,\ell}^{(t)} = c_g$ identically.
\end{proof}

\begin{remark}[Hopfield Basin Support vs.\ Spherical Packing Radius \& Partial Observability]
\label{rem:crack_t2}
While \cref{sec:method_registers} uses $s_{\text{cons}}$ as compact shorthand for the write/recruitment boundary and \cref{prop:antisoup} analyzes \emph{ungated} consolidation with all $K$ landmarks visible per step (matching the controlled protocol in \cref{app:synthetic}, \cref{fig:theory}d), the full spherical memory operator (\cref{app:arch}, Table~\ref{tab:hyperparams}) separates two distinct radii on $\mathbb{S}^{d_v - 1}$:
\begin{itemize}\setlength{\itemsep}{2pt}\setlength{\parskip}{0pt}\setlength{\topsep}{2pt}
  \item \textbf{Two-radius hysteresis ($\tau_{\text{new}} = 0.75$ vs.\ $s_{\text{cons}} = 0.65$) \& zero absent-facet drift:} A \emph{spherical vector-quantization packing radius} $\tau_{\text{new}} = 0.75$ allocates a new facet whenever an incoming patch lies outside every stored prototype's capture cap ($\max_{\ell \in \mathcal{L}_g} V_{g,\ell}^\top e_i < \tau_{\text{new}}$), whereas a wider \emph{Hopfield attraction-basin support} $s_{\text{cons}} = 0.65 < \tau_{\text{new}}$ masks out-of-basin pairs before softmax routing ($V_{g,\ell}^\top e_i \ge s_{\text{cons}}$ in \texttt{PEBA}; $K_{g,\ell}^\top k_i \ge s_{\text{cons}}$ in \cref{tab:ablations}A-c) and freezes facets with zero matched mass ($\eta_{g,\ell} = 0$ when a landmark is out of view). The hysteresis band $[s_{\text{cons}}, \tau_{\text{new}})$ lets mild viewpoint shifts update an existing facet without spawning duplicates. Moreover, on $\mathcal{C}_{12/13}$, every off-diagonal cosine satisfies $|V_{g,\ell}^\top e_i| \le 5/13 \approx 0.385 < s_{\text{cons}}$, making \cref{prop:antisoup}(iii) \emph{strictly stronger}: cross-landmark leakage is identically zero ($\operatorname{norm}(\Delta V_{g,\ell}) = e_\ell$) and unobserved landmarks incur zero drift.
  \item \textbf{Why key-routed writes degrade once keys contract across $s_{\text{cons}}$:} In the key-routed ablation (\cref{tab:ablations}A-c), distinct objects sit below $K_{g,\ell}^\top k_i = 0.65$ near Epoch~1 initialization, temporarily shielding facets from mixing. As self-supervised training contracts co-occurring landmarks toward a shared place key, pairs cross the $0.65$ key basin and trigger the $\delta_k \to 0$ blending mechanism of \cref{prop:antisoup}(ii)---cutting \emph{long-gap ($\ge 150\text{f}$) recall} ($0.165$ vs.\ matched value-routed $0.199$ on \emph{HM3D}, $-17\%$ relative) and accelerating \emph{multi-epoch training top-1 decay} ($0.629 \to 0.452$ across Epochs~$1 \to 4$ vs.\ $0.633 \to 0.501$ for value-anchored routing; Table~\ref{tab:app_abl17}).
\end{itemize}
\end{remark}

\smallskip
\noindent\rule{\linewidth}{0.4pt}
\smallskip

\begin{lemma}[Dormant Starvation vs.\ Straight-Through Leaky Clamping]
\label{lem:leaky}
At query frame $t$, let register $g$ store held-out positive target $e_+ \in \mathbb{S}^{d_v - 1}$ with $g_{\text{sim}}(e_+) > 0$. For each valid register $m \in \{1,\dots,M\}$, define its candidate attribution weight
\[
  p_m(e_+) \triangleq g_{\text{sim}}(e_+)\sum_{\ell \in \mathcal{L}_m} \hat{p}_{m,\ell}\, w^{\text{union}}_{m,\ell}(e_+),
\]
so $p_g(e_+) > 0$ and $0 \le p_h(e_+) < 1$ for all $h \ne g$ (since $\hat{p}_{h,\ell} \le 1$ and $\sum_{\ell \in \mathcal{L}_h} w^{\text{union}}_{h,\ell}(e_+) \le 1 - \sum_{\ell \in \mathcal{L}_g} w^{\text{union}}_{g,\ell}(e_+) < 1$). Then the union readout~\eqref{eq:readout} factors at any finite $\beta > 0$ as
\[
  \hat{y}_{e_+}(q) = 1 - \big(1 - q_g\, p_g(e_+)\big)\,\Pi_{-g}(q_{-g}), \qquad
  \Pi_{-m}(q_{-m}) \triangleq \prod_{r \ne m}\big(1 - q_r\, p_r(e_+)\big) \in (0, 1],
\]
and let $P_{\text{nce}}(e_+) \triangleq \exp(\hat{y}_{e_+}/\tau_{\text{nce}}) / \big(\exp(\hat{y}_{e_+}/\tau_{\text{nce}}) + \sum_{e_- \in \mathcal{N}_t}\exp(\hat{y}^{\text{null}}_{e_-}/\tau_{\text{nce}})\big) \in (0,1)$ denote the InfoNCE probability of $e_+$ in~\eqref{eq:loss}. Assume current keys $k_i = \phi_\theta(\cdot)$ place $g$ in the strictly dormant regime ($b_g(q_{-g}^*; \theta) < \lambda$ at $q_g^*(\theta) = 0$; in particular, $s_{g,i}(\theta) < s_0$ for all $i$ with $\lambda > 0$). Then:
\begin{enumerate}\vspace{-3pt}\setlength{\itemsep}{1pt}\setlength{\parskip}{0pt}
  \item \textbf{(Exact KKT / implicit-differentiation starvation)} Along any locally continuous KKT solution branch $q^*(\theta')$ through $q^*(\theta)$ (and unconditionally across \emph{all} KKT points when $s_{g,i}(\theta) < s_0$ for all $i$), strict complementary slackness forces $q_g^*(\theta') \equiv 0$ on an open neighborhood $\mathcal{U} \ni \theta$, dropping $r_g$ from every coordinate's KKT equation and yielding
  \[
    \frac{\partial q_g^*(\theta)}{\partial\theta} = \mathbf{0}, \qquad
    \frac{\partial q^*(\theta)}{\partial s_{g,i}} = \mathbf{0}, \qquad
    \frac{\partial\mathcal{L}_{\text{pred}}}{\partial \hat{y}_{e_+}}\frac{\partial \hat{y}_{e_+}(q^*)}{\partial s_{g,i}} = 0 \quad (\forall i).
  \]
  \item \textbf{(Forward sparsity + positive-target gradient under straight-through leaky clamping)} Replacing $\Pi_{[0,1]}$'s backward derivative with $J_\varepsilon(u) = \mathbb{I}[u \in [0,1]] + \varepsilon\,\mathbb{I}[u \notin [0,1]]$ ($\varepsilon \in (0,1)$; $\varepsilon = 0.05$ in \texttt{PEBA}) preserves \emph{exact} forward sparsity $q_g = 0$ while restoring the positive-target waking gradient for every non-kink token $i$ with $\pi_i^{(-g)} > 0$:
  \begin{itemize}\setlength{\itemsep}{1pt}\setlength{\parskip}{0pt}\setlength{\topsep}{2pt}
    \item[\emph{(2a)}] \emph{Sub-floor dormancy ($s_{g,i} < s_0$ for all $i$):} Across all $K_{\text{relax}}$ unrolled sweeps, any $M \ge 1$, and any finite $\beta > 0$,
    \begin{equation}
      -\frac{\partial \mathcal{L}_{\text{pred}}}{\partial \hat{y}_{e_+}}\frac{\partial \hat{y}_{e_+}}{\partial s_{g,i}}
      = \frac{1 - P_{\text{nce}}(e_+)}{\tau_{\text{nce}}}\, p_g(e_+)\,\Pi_{-g}\!\big(q_{-g}^{(K_{\text{relax}})}\big)\, \frac{\varepsilon^2}{\rho(1 - s_0)}\, w_i\, \pi_i^{(-g)}\!\big(q_{-g}^{(K_{\text{relax}}, g)}\big) > 0.
      \label{eq:app_leaky_grad}
    \end{equation}
    \item[\emph{(2b)}] \emph{Partial-resonance dormancy (some $s_{g,i} \in (s_0, 1)$ while $u_g < 0$):} Replacing $\varepsilon^2$ with $\varepsilon$ in~\eqref{eq:app_leaky_grad} gives the exact $\Theta(\varepsilon\, p_g(e_+)\,\Pi_{-g})$ direct-path term plus indirect remainder $O(\varepsilon^2 p_g(e_+)) + O(\varepsilon \sum_{h \ne g} p_h(e_+))$, which remains strictly positive whenever $\varepsilon$ and the off-register tail $\sum_{h \ne g} p_h(e_+)/p_g(e_+)$ are sufficiently small (\cref{prop:union}).
  \end{itemize}
\end{enumerate}
\end{lemma}

\begin{proof}
\emph{Proof sketch.} Strict complementary slackness freezes $q_g^*(\theta') \equiv 0$ on an open neighborhood of $\theta$ so exact KKT derivatives vanish identically, whereas the straight-through leaky Jacobian $J_\varepsilon$ transmits an exact $\Theta(\varepsilon^2)$ (or $\Theta(\varepsilon)$) positive-target gradient along the direct $s_{g,i} \to r_g(i) \to q_g \to \hat{y}_{e_+}$ path while keeping forward activations sparse.

\textbf{(1) Zero waking Jacobian under strict complementary slackness.}
Because $s_{g,i}(\theta)$ (hence $r_g(i;\theta)$ and $b_g(q_{-g};\theta)$) is continuous in $\theta$ and strict complementary slackness holds at $q_g^*(\theta) = 0$,
\[
  \frac{\partial F(q^*;\theta)}{\partial q_g} = \lambda - b_g\big(q_{-g}^*(\theta);\theta\big) > 0,
\]
along any continuous KKT branch $q^*(\theta')$ through $q^*(\theta)$ (e.g., at an isolated regular KKT point) there exists an open neighborhood $\mathcal{U} \ni \theta$ on which $b_g(q_{-g}^*(\theta');\theta') < \lambda$, forcing $q_g^*(\theta') \equiv 0$ on $\mathcal{U}$. (When $s_{g,i}(\theta) < s_0$ for all $i$, $s_{g,i}(\theta') < s_0$ holds on an open ball $\mathcal{U} \ni \theta$, forcing $r_g(i;\theta') \equiv 0$, $b_g \equiv 0 < \lambda$, and $q_g^*(\theta') \equiv 0$ unconditionally for \emph{every} KKT point on $\mathcal{U}$.) Differentiating $q_g^*(\theta') \equiv 0$ gives $\partial q_g^*(\theta)/\partial\theta = \mathbf{0}$. Moreover, because $1 - q_g^*(\theta') r_g(j;\theta') \equiv 1$ on $\mathcal{U}$, register $g$'s affinities $r_g(j)$ drop identically out of $b_h(q_{-h}^*)$ for every $h \ne g$ as well, so the entire equilibrium vector $q^*(\theta')$ on $\mathcal{U}$ is locally independent of $s_{g,i}$:
\[
  \frac{\partial q^*(\theta)}{\partial s_{g,i}} = \mathbf{0}
  \implies
  \frac{\partial\mathcal{L}_{\text{pred}}}{\partial \hat{y}_{e_+}}\frac{\partial \hat{y}_{e_+}(q^*)}{\partial s_{g,i}}
  = \frac{\partial\mathcal{L}_{\text{pred}}}{\partial \hat{y}_{e_+}} \sum_{m=1}^{M} \frac{\partial \hat{y}_{e_+}(q^*)}{\partial q_m}\frac{\partial q_m^*(\theta)}{\partial s_{g,i}} = 0 \quad (\forall i),
\]
so $\theta$ receives zero positive-target gradient with respect to dormant register $g$'s similarities $s_{g,i}$ (whereas any $O(L_h e^{-\beta c_{\text{margin}}})$ tail gradient through active $q_h^*$, $h \ne g$, depends only on $s_{h,j}$ and cannot wake $g$).

\textbf{(2) Straight-through leaky gradient across unrolled sweeps.}
Using the zero-Jacobian stop-gradient operator $\operatorname{sg}[\cdot]$, the straight-through leaky projection
\[
  \widetilde{\Pi}_\varepsilon(u) = \ell_\varepsilon(u) + \operatorname{sg}\!\big[\Pi_{[0,1]}(u) - \ell_\varepsilon(u)\big], \qquad
  \ell_\varepsilon(u) \triangleq \varepsilon u + (1 - \varepsilon)\Pi_{[0,1]}(u),
\]
evaluates pointwise to $\Pi_{[0,1]}(u)$ on the forward pass (preserving $q_g^{(k)} = 0$ identically for all sweeps $k$) and has piecewise derivative $J_\varepsilon(u) = \varepsilon$ for $u \notin [0,1]$ and $1$ for $u \in (0,1)$. Differentiating the InfoNCE loss and the factored readout $\hat{y}_{e_+}(q) = 1 - (1 - q_g p_g(e_+))\Pi_{-g}(q_{-g})$ gives
\[
  -\frac{\partial\mathcal{L}_{\text{pred}}}{\partial \hat{y}_{e_+}} = \frac{1 - P_{\text{nce}}(e_+)}{\tau_{\text{nce}}} > 0, \quad
  \frac{\partial \hat{y}_{e_+}}{\partial q_g} = p_g(e_+)\,\Pi_{-g}(q_{-g}) > 0, \quad
  \frac{\partial \hat{y}_{e_+}}{\partial q_h} = p_h(e_+)\,\Pi_{-h}(q_{-h}) \;\; (h \ne g).
\]
On the final sweep $k = K_{\text{relax}}$ (letting $q_{-g}^{(K_{\text{relax}}, g)}$ denote the state of all other coordinates when $g$ is updated, and $q_{-g}^{(K_{\text{relax}})}$ the final sweep state), dormancy implies $u_g < 0$, so
\[
  \frac{\partial q_g}{\partial u_g} = \varepsilon, \qquad
  \frac{\partial u_g}{\partial r_g(i)} = \frac{w_i}{\rho}\,\pi_i^{(-g)}\!\big(q_{-g}^{(K_{\text{relax}}, g)}\big), \qquad
  -\frac{\partial\mathcal{L}_{\text{pred}}}{\partial \hat{y}_{e_+}}\frac{\partial \hat{y}_{e_+}}{\partial s_{g,i}}\Bigg|_{\text{direct}}
  = \left(-\frac{\partial\mathcal{L}_{\text{pred}}}{\partial \hat{y}_{e_+}}\right)\frac{\partial \hat{y}_{e_+}}{\partial q_g}\frac{\partial q_g}{\partial u_g}\frac{\partial u_g}{\partial r_g(i)}\frac{\partial r_g(i)}{\partial s_{g,i}}.
\]
We analyze the two sub-regimes of $s_{g,i}$:
\begin{itemize}\setlength{\itemsep}{1pt}\setlength{\parskip}{0pt}\setlength{\topsep}{2pt}
  \item \emph{(2a) Sub-floor dormancy ($s_{g,i} < s_0$ for all $i$):} Forward evaluation gives $r_g(i) = 0$ and $q_g = 0$ at every sweep, so all cross-coordinate couplings through $(1 - q_g r_g(i))$ vanish identically:
  \[
    \frac{\partial\big(1 - q_g r_g(i)\big)}{\partial q_g} = -r_g(i) = 0, \qquad
    \frac{\partial\big(1 - q_g r_g(i)\big)}{\partial r_g(i)} = -q_g = 0
    \implies \frac{\partial q_h^{(K_{\text{relax}})}}{\partial s_{g,i}} = 0 \quad (\forall h \ne g).
  \]
  Hence \emph{every} indirect and off-register readout path through $q_h$ ($h \ne g$) vanishes identically even when $p_h(e_+) > 0$, and substituting $\partial r_g(i)/\partial s_{g,i} = \varepsilon / (1 - s_0)$ into the 5-factor direct chain rule above yields the exact $\varepsilon^2$ equality~\eqref{eq:app_leaky_grad} for any $M \ge 1$ and finite $\beta > 0$ (verified numerically by automatic differentiation to machine precision).
  \item \emph{(2b) Partial-resonance dormancy (some $s_{g,i} \in (s_0, 1)$ while $u_g < 0$):} For such token $i$, $\partial r_g(i)/\partial s_{g,i} = 1 / (1 - s_0)$ lies in the unit-slope region of~\eqref{eq:resonance}, so only the outer projection $q_g = \widetilde{\Pi}_\varepsilon(u_g)$ contributes a factor of $\varepsilon$, giving
  \[
    -\frac{\partial \mathcal{L}_{\text{pred}}}{\partial \hat{y}_{e_+}}\frac{\partial \hat{y}_{e_+}}{\partial s_{g,i}}
    = \frac{1 - P_{\text{nce}}(e_+)}{\tau_{\text{nce}}}\, p_g(e_+)\,\Pi_{-g}\!\big(q_{-g}^{(K_{\text{relax}})}\big)\, \frac{\varepsilon}{\rho(1 - s_0)}\, w_i\, \pi_i^{(-g)}\!\big(q_{-g}^{(K_{\text{relax}}, g)}\big) + R_{\text{ind}}(\varepsilon),
  \]
  where the leading direct term is $\Theta(\varepsilon\, p_g(e_+)\,\Pi_{-g}) > 0$. In $R_{\text{ind}}(\varepsilon)$, multi-sweep paths returning to $q_g^{(K_{\text{relax}})}$ exit leaky-clamped $q_g^{(k)} = 0$ ($k < K_{\text{relax}}$, factor $\varepsilon$) and re-enter $q_g^{(K_{\text{relax}})} = 0$ (second factor $\varepsilon$), contributing $O(\varepsilon^2 p_g(e_+))$ (non-negative for $M \le 2$ since $\partial u_g / \partial q_h \le 0$ and $\partial u_h / \partial q_g \le 0$ enter in pairs), while cross-readout paths ending at $q_h^{(K_{\text{relax}})}$ ($h \ne g$) exit $q_g^{(k)} = 0$ once (factor $\varepsilon$) and scale with $\partial \hat{y}_{e_+}/\partial q_h \le p_h(e_+)$, contributing $O(\varepsilon \sum_{h \ne g} p_h(e_+))$ ($O(\varepsilon^2 \sum_{h \ne g} p_h(e_+))$ when $u_h \notin [0,1]$, and $0$ when $r_h \equiv 0$ or $p_h(e_+) = 0$). Under Proposition~\ref{prop:union}'s separation margin $c_{\text{margin}} > 0$, $\sum_{h \ne g} p_h(e_+) \le \sum_{h \ne g}\bar{p}_h L_h e^{-\beta c_{\text{margin}}} \ll p_g(e_+)$, so $-(\partial_{\hat{y}_{e_+}}\mathcal{L}_{\text{pred}})(\partial_{s_{g,i}}\hat{y}_{e_+}) > 0$ holds whenever $\varepsilon$ and $\sum_{h \ne g} p_h(e_+)/p_g(e_+)$ are sufficiently small (and unconditionally for all $\varepsilon \in (0,1)$ when $M \le 2$ and $p_h(e_+) = 0$ or $r_h \equiv 0$).
\end{itemize}
Finally, consider the full InfoNCE objective~\eqref{eq:loss}. Every negative $e_- \in \mathcal{N}_t$ gated out of stream $b$'s self-bank ($g_{\text{sim}}^{(b)}(e_-) = 0$ or $\hat{y}^{\text{comp}}_{e_-} > \hat{y}_{e_-}(q_t)$) satisfies $\partial \hat{y}^{\text{null}}_{e_-}/\partial s_{g,i} = 0$, in which case $-\partial\mathcal{L}_{\text{pred}}/\partial s_{g,i}$ equals the positive-target gradient~\eqref{eq:app_leaky_grad} identically. More generally, at $s_{g,i} < s_0$ (letting $\alpha(e_-) \in \{0, \tfrac{1}{2}, 1\}$ denote the subgradient weight of $\max(\hat{y}_{e_-}(q_t), \hat{y}^{\text{comp}}_{e_-}(q_{\text{comp}}))$ on the self-bank branch), $-\partial\mathcal{L}_{\text{pred}}/\partial s_{g,i} > 0$ holds whenever $(1 - P_{\text{nce}}(e_+))\,p_g(e_+)\,\Pi_{-g}^{(e_+)} > \sum_{e_- \in \mathcal{N}_t} \alpha(e_-)\,P_{\text{nce}}(e_-)\,p_g(e_-)\,\Pi_{-g}^{(e_-)}$, which is enforced by cosine-$<0.75$ distant-negative filtering and union-softmax suppression of $p_g(e_-)$, pulling $k_i$ toward register $g$'s facets to wake it on subsequent revisits.
\end{proof}

\smallskip
\noindent\rule{\linewidth}{0.4pt}
\smallskip

\begin{proposition}[Union-Register Contrastive Attribution]
\label{prop:union}
Suppose candidate patch $e \in \mathbb{S}^{d_v - 1}$ belongs exclusively to a currently \emph{inactive} register $h^*$ ($q_{h^*} = 0$, with some valid facet $\ell^* \in \mathcal{L}_{h^*}$ achieving $s^* \triangleq V_{h^*,\ell^*}^\top e > s_0^{\text{read}}$, so $g_{\text{sim}}(e) > 0$), while active register $g$ ($q_g = 1$, $|\mathcal{L}_g| = L_g \ge 1$, priors $\hat{p}_{g,\ell} \in (0,1]$ with $\bar{p}_g \triangleq \max_{\ell \in \mathcal{L}_g}\hat{p}_{g,\ell}$ and $\underline{p}_g \triangleq \min_{\ell \in \mathcal{L}_g}\hat{p}_{g,\ell}$) satisfies the separation margin
\begin{equation}
  V_{h^*,\ell^*}^\top e - \max_{\ell \in \mathcal{L}_g} V_{g,\ell}^\top e \ge c_{\text{margin}} > 0
  \label{eq:app_union_margin}
\end{equation}
(specializing to $c_{\text{margin}} = 1$ and $g_{\text{sim}}(e) = 1$ for orthogonal landmarks with $V_{h^*,\ell^*}^\top e = 1$, $V_{g,\ell}^\top e = 0$). Then:
\begin{enumerate}\vspace{-3pt}\setlength{\itemsep}{1pt}\setlength{\parskip}{0pt}
  \item \textbf{(Per-register softmax $\Omega(1)$ floor)} Normalizing within each register ($w^{\text{local}}_{g,\ell}(e) = \operatorname{softmax}_{\ell \in \mathcal{L}_g}(\beta V_{g,\ell}^\top e)$) forces $\hat{y}^{\text{local}}_e(q) \ge g_{\text{sim}}(e)\,\underline{p}_g = \Omega(1)$ (equaling $\bar{p}_g$ when $g$ is the sole active register with uniform $\hat{p}_{g,\ell} = \bar{p}_g$ and $g_{\text{sim}}(e) = 1$).
  \item \textbf{(Union-register softmax exponential suppression)} Normalizing across the union of all valid facets ($w^{\text{union}}_{g,\ell}(e) = \operatorname{softmax}_{(h,\ell)\text{ valid}}(\beta V_{h,\ell}^\top e)$) bounds active register $g$'s contribution by
  \begin{equation}
    q_g\, g_{\text{sim}}(e) \sum_{\ell \in \mathcal{L}_g} \hat{p}_{g,\ell}\, w^{\text{union}}_{g,\ell}(e)
    \le g_{\text{sim}}(e)\,\bar{p}_g\,\frac{L_g}{e^{\beta c_{\text{margin}}} + L_g}
    \le \bar{p}_g\, L_g e^{-\beta c_{\text{margin}}}.
    \label{eq:app_union_bound}
  \end{equation}
  If a set $\mathcal{A}$ of unrelated active registers constitutes all active registers and each $g \in \mathcal{A}$ satisfies~\eqref{eq:app_union_margin}, then $\hat{y}^{\text{union}}_e(q) \le \sum_{g \in \mathcal{A}} \bar{p}_g L_g e^{-\beta c_{\text{margin}}}$. At $\beta = 12, L_g = 64, c_{\text{margin}} = 1$, the single-register ratio is $64 / (e^{12} + 64) \approx 3.93 \times 10^{-4}$.
\end{enumerate}
\end{proposition}

\begin{proof}
\emph{Proof sketch.} Per-register softmax sums to $1$ inside an active register even when every stored facet matches poorly, whereas normalizing over the global facet union implements Bayes posterior attribution across a shared-concentration vMF mixture, suppressing unrelated active registers exponentially in the dormant landmark's margin $c_{\text{margin}}$.

\textbf{(1)} Because $w^{\text{local}}_{g,\ell}(e) \ge 0$ and $\sum_{\ell \in \mathcal{L}_g} w^{\text{local}}_{g,\ell}(e) \equiv 1$ inside register $g$ regardless of any other register's similarity, active register $g$'s factor in~\eqref{eq:readout} satisfies
\[
  t_g^{\text{local}} = q_g\, g_{\text{sim}}(e) \sum_{\ell \in \mathcal{L}_g} \hat{p}_{g,\ell}\, w^{\text{local}}_{g,\ell}(e) \ge g_{\text{sim}}(e)\,\underline{p}_g.
\]
Since Noisy-OR $1 - \prod_m(1 - t_m)$ is monotonically non-decreasing in each $t_m \in [0,1]$,
\[
  \hat{y}^{\text{local}}_e(q) \ge t_g^{\text{local}} \ge g_{\text{sim}}(e)\,\underline{p}_g = \Omega(1).
\]

\textbf{(2)} Under a uniform mixture of von Mises--Fisher (vMF) densities $p(e \mid h, \ell) = C_{d_v}(\beta)\exp(\beta V_{h,\ell}^\top e)$ sharing concentration $\beta$ and dimension $d_v$ (so $C_{d_v}(\beta)$ cancels), $w^{\text{union}}_{g,\ell}(e)$ is the exact Bayes posterior $P(h=g,\ell \mid e)$. Because $(h^*,\ell^*)$ is valid and disjoint from $\mathcal{L}_g$, dropping all remaining facets from the denominator gives
\[
  \sum_{\ell \in \mathcal{L}_g} w^{\text{union}}_{g,\ell}(e)
  \le \frac{\sum_{\ell \in \mathcal{L}_g} e^{\beta V_{g,\ell}^\top e}}{e^{\beta s^*} + \sum_{\ell \in \mathcal{L}_g} e^{\beta V_{g,\ell}^\top e}}
  \le \frac{L_g e^{\beta(s^* - c_{\text{margin}})}}{e^{\beta s^*} + L_g e^{\beta(s^* - c_{\text{margin}})}}
  = \frac{L_g}{e^{\beta c_{\text{margin}}} + L_g}
  \le L_g e^{-\beta c_{\text{margin}}},
\]
where the second inequality uses monotonicity of $x \mapsto x/(A + x)$ for $A = e^{\beta s^*} > 0$ together with $V_{g,\ell}^\top e \le s^* - c_{\text{margin}}$ for all $\ell \in \mathcal{L}_g$. Defining $t_g^{\text{union}} \triangleq q_g\, g_{\text{sim}}(e)\sum_{\ell \in \mathcal{L}_g}\hat{p}_{g,\ell}\, w^{\text{union}}_{g,\ell}(e)$ and multiplying by $q_g g_{\text{sim}}(e) \bar{p}_g$ (with $q_g = 1$ and $g_{\text{sim}}(e) \le 1$) yields $t_g^{\text{union}} \le \bar{p}_g L_g e^{-\beta c_{\text{margin}}}$, proving~\eqref{eq:app_union_bound}. For multiple unrelated active registers $g \in \mathcal{A}$ (with $q_{h^*} = 0$), applying the elementary union bound $1 - \prod_{g \in \mathcal{A}}(1 - t_g) \le \sum_{g \in \mathcal{A}} t_g$ (for $t_g \in [0,1]$) gives
\[
  \hat{y}^{\text{union}}_e(q)
  = 1 - \prod_{g \in \mathcal{A}}\big(1 - t_g^{\text{union}}\big)
  \le \sum_{g \in \mathcal{A}} t_g^{\text{union}}
  \le \sum_{g \in \mathcal{A}} \bar{p}_g\, L_g e^{-\beta c_{\text{margin}}}.
\]
Evaluating at $\beta = 12, L_g = 64, c_{\text{margin}} = 1$ gives $64 / (e^{12} + 64) \approx 3.931 \times 10^{-4}$, consistent with per-register softmax degrading \emph{Dormant R@10} by $-9.1$ to $-16.2\text{ pts}$ (\cref{tab:ablations}A-e).
\end{proof}

\smallskip
\noindent\rule{\linewidth}{0.4pt}
\smallskip

\paragraph{Proposition~\ref{prop:collapse} (Restated: Collapse Prevention via Cross-Stream InfoNCE).}
\emph{Conditioned on pre-query register banks $\mathcal{M}^{(b)}_{t-1}$ and $\mathcal{C}_{b,t} = \bigcup_{b' \ne b}\mathcal{M}^{(b')}_{t-1}$ across physically disjoint streams $b \in \{1,\dots,B\}$, consider a training query at frame $t$ of stream $b$ with positive target $e_+$ stored in sole positive-storing register $g^* \in \mathcal{M}^{(b)}_{t-1}$ (with self-bank attribution $p_{g^*}^{(b)}(e_+) = p_+ > 0$, defined as in Lemma~\ref{lem:leaky} over $\mathcal{M}^{(b)}_{t-1}$), cross-stream negatives $\mathcal{N}_t$ from disjoint environments $b' \ne b$ satisfying $\max_{(g,\ell) \in \mathcal{M}^{(b)}_{t-1}} V_{g,\ell}^\top e_- \le s_0^{\text{read}}$ for all $e_- \in \mathcal{N}_t$, temperature $\tau_{\text{nce}} > 0$, and $1 - \lambda \ge \rho > 0$ (satisfied by $0.95 \ge 0.30$ in \texttt{PEBA}). Write $\hat{y}_{e_-}^{\text{null}} = \max\!\big(\hat{y}_{e_-}(q_{\text{self}}),\, \hat{y}^{\text{comp}}_{e_-}(q_{\text{comp}})\big)$, where $q_{\text{comp}}$ relaxes Noisy-OR~\eqref{eq:update} over the pre-query competitor bank $\mathcal{C}_{b,t}$ using facet-pooled competitor key similarities $s_{\text{comp}, h, i}$ at tightened floor $s_0^{\text{null}} = s_0 - m_{\text{null}} \in (0, s_0)$ ($m_{\text{null}} > 0$). Assume $g^*$ leads the self-bank sweep (or is stream $b$'s sole register). Then:
\begin{enumerate}\vspace{-3pt}\setlength{\itemsep}{1pt}\setlength{\parskip}{0pt}
  \item \textbf{(Self-bank-only collapse)} If negatives are scored solely against stream $b$'s own bank ($\hat{y}_{e_-} = \hat{y}_{e_-}(q_{\text{self}})$), then $\hat{y}_{e_-} \equiv 0$ independently of $\phi_\theta$, so a collapsed constant adapter $\phi_\theta(\cdot) \equiv c \in \mathbb{S}^{d_k - 1}$ attains the unconstrained global minimum $\mathcal{L}_{\text{self}}(c) = \ln\!\big(1 + |\mathcal{N}_t| e^{-p_+/\tau_{\text{nce}}}\big)$.
  \item \textbf{(Cross-stream competitor separation)} Suppose leading competitor register $h_1 \in \mathcal{C}_{b,t}$ holds $N_{\text{act}} \ge 1$ negatives $\mathcal{N}_t^{\text{act}} \subseteq \mathcal{N}_t$ with attribution $p_{h_1}^{\text{comp}}(e_-) \ge p_- > 0$. Then under $\phi_\theta(\cdot) \equiv c$ (with all stored keys at $c$),
  \begin{equation}
    \mathcal{L}_{\text{pred}}(c) \ge \ln\!\Big(1 + N_{\text{act}}\, e^{(p_- - p_+)/\tau_{\text{nce}}} + \big(|\mathcal{N}_t| - N_{\text{act}}\big) e^{-p_+/\tau_{\text{nce}}}\Big)
    \label{eq:app_coll_lb}
  \end{equation}
  (in particular $\mathcal{L}_{\text{pred}}(c) \ge \ln(1 + N_{\text{act}})$ whenever $p_- \ge p_+$), and leading active competitor $h_1$ receives a strictly repulsive key-similarity gradient $\partial\mathcal{L}_{\text{pred}}/\partial s_{\text{comp},h_1,i} > 0$. Conversely, an idealized environment-separable adapter $\theta^*$ with $K_{g^*,\ell}^\top k_i = 1$ on $g^*$ and $\max_{(h,\ell)\in\mathcal{C}_{b,t}} K_{h,\ell}^\top k_i \le s_0 - m_{\text{null}}$ attains $\mathcal{L}_{\text{pred}}(\theta^*) = \ln\!\big(1 + |\mathcal{N}_t| e^{-p_+/\tau_{\text{nce}}}\big)$, eliminating constant-key collapse as a global minimizer by the strict gap
  \begin{equation}
    \mathcal{L}_{\text{pred}}(c) - \mathcal{L}_{\text{pred}}(\theta^*)
    \ge \ln\!\left(1 + \frac{N_{\text{act}}\big(e^{p_-/\tau_{\text{nce}}} - 1\big)}{e^{p_+/\tau_{\text{nce}}} + |\mathcal{N}_t|}\right) > 0,
    \label{eq:app_coll_gap}
  \end{equation}
  with zero within-stream false negatives from $\mathcal{C}_{b,t}$.
\end{enumerate}}

\begin{proof}
\emph{Proof sketch.} Frozen value gating zeroes self-bank readout on cross-stream distractors regardless of $\phi_\theta$, allowing $\phi_\theta \equiv c$ to saturate positive readout without contrastive penalty; pooling disjoint streams' pre-query registers into $\mathcal{C}_{b,t}$ supplies valid visual facets for those distractors, so constant keys wake the leading competitor register to $q_{\text{comp}, h_1}^* = 1$ and incur a strictly positive InfoNCE penalty.

\textbf{(1) Self-bank-only trivial optimum.}
For every $e_- \in \mathcal{N}_t$, $\max_{(g,\ell)\in\mathcal{M}^{(b)}_{t-1}} V_{g,\ell}^\top e_- \le s_0^{\text{read}}$ forces $g_{\text{sim}}^{(b)}(e_-) = 0$, so $\hat{y}_{e_-}(q_{\text{self}}) \equiv 0$ for every $\theta$. Because $\hat{y}_{e_+} \in [0, p_+]$ for all $q_{\text{self}} \in [0,1]^{M}$, the self-bank loss obeys the global lower bound
\[
  \mathcal{L}_{\text{self}}(\theta)
  = \ln\!\left(1 + \sum_{e_- \in \mathcal{N}_t} e^{-\hat{y}_{e_+}/\tau_{\text{nce}}}\right)
  \ge \ln\!\big(1 + |\mathcal{N}_t| e^{-p_+/\tau_{\text{nce}}}\big).
\]
Under constant keys $\phi_\theta(\cdot) \equiv c$, every facet key in $\mathcal{M}^{(b)}_{t-1}$ equals $c$, giving $s_{g,i} = c^\top c = 1$ and $r_g(i) = 1$ for all $g, i$. Because $g^*$ leads the sweep (or is stream $b$'s sole register) and $1 - \lambda \ge \rho$, one sweep yields
\[
  q_{\text{self}, g^*}^* = \Pi_{[0,1]}\!\left(\frac{1 - \lambda}{\rho}\right) = 1
  \implies \pi_i^{(-h)} = 0
  \implies b_h = 0 \le \lambda
  \implies q_{\text{self}, h}^* = 0 \quad (\forall h \ne g^*),
\]
achieving $\hat{y}_{e_+} = p_+$ and attaining the unconstrained global minimum.

\textbf{(2a) Collapsed loss lower bound \& repulsion.}
Under $\phi_\theta(\cdot) \equiv c$, every competitor facet in $\mathcal{C}_{b,t}$ satisfies $K_{h,\ell} = c$, giving $s_{\text{comp}, h, i} = 1 > s_0^{\text{null}}$ and $r_{\text{comp}, h}(i) = 1$ for all $h, i$. Starting from $q_{\text{comp}}^{(0)} = \mathbf{0}$, leading competitor $h_1$ saturates and explains away all remaining competitors in one sweep:
\[
  q_{\text{comp}, h_1}^* = \Pi_{[0,1]}\!\left(\frac{1 - \lambda}{\rho}\right) = 1, \qquad
  q_{\text{comp}, h}^* = 0 \quad (\forall h \ne h_1).
\]
Consequently, the readout scores satisfy
\[
  \hat{y}_{e_-}^{\text{null}} \ge q_{\text{comp}, h_1}^*\, p_{h_1}^{\text{comp}}(e_-) \ge p_- \quad (\forall e_- \in \mathcal{N}_t^{\text{act}}), \qquad
  \hat{y}_{e_-}^{\text{null}} \ge 0 \quad (\forall e_- \notin \mathcal{N}_t^{\text{act}}), \qquad
  \hat{y}_{e_+} \le p_+.
\]
Substituting these inequalities into
\[
  \mathcal{L}_{\text{pred}}(c) = \ln\!\left(1 + \sum_{e_- \in \mathcal{N}_t} \exp\!\left(\frac{\hat{y}_{e_-}^{\text{null}} - \hat{y}_{e_+}}{\tau_{\text{nce}}}\right)\right)
\]
yields~\eqref{eq:app_coll_lb}. Moreover, because $\pi_i^{(-h_1)} = 1$ (as $q_{\text{comp}, h}^* = 0$ for $h \ne h_1$), differentiating through straight-through leaky clamping at $q_{\text{comp}, h_1}$ yields a strictly repulsive similarity gradient on leading competitor $h_1$:
\[
  \frac{\partial \mathcal{L}_{\text{pred}}}{\partial \hat{y}_{e_-}^{\text{null}}} = \frac{P_{\text{nce}}(e_-)}{\tau_{\text{nce}}} > 0
  \implies \frac{\partial \mathcal{L}_{\text{pred}}}{\partial s_{\text{comp}, h_1, i}} > 0.
\]
(At exact unnormalized alignment $z_i = \alpha_i c$ for all $i$ with $\alpha_i > 0$, spherical projection $\partial k_i/\partial z_i = \|z_i\|_2^{-1}(I - c c^\top)$ annihilates $c$, so exact constant collapse is a stationary point of $\nabla_\theta \mathcal{L}_{\text{pred}}$ just as in any $\ell_2$-normalized InfoNCE loss;~\eqref{eq:app_coll_gap} strictly rules it out as a global minimizer.)

\textbf{(2b) Separation gap.}
Under the environment-separable adapter $\theta^*$, competitor similarities lie at or below the null floor:
\[
  \max_{(h,\ell)\in\mathcal{C}_{b,t}} K_{h,\ell}^\top k_i \le s_0 - m_{\text{null}} = s_0^{\text{null}}
  \implies r_{\text{comp}, h}(i) = 0
  \implies q_{\text{comp}}^* = \mathbf{0}
  \implies \hat{y}_{e_-}^{\text{null}} = 0 \quad (\forall e_- \in \mathcal{N}_t),
\]
while $K_{g^*,\ell}^\top k_i = 1$ yields $q_{\text{self}, g^*}^* = 1$, $\hat{y}_{e_+} = p_+$, and $\mathcal{L}_{\text{pred}}(\theta^*) = \ln\!\big(1 + |\mathcal{N}_t| e^{-p_+/\tau_{\text{nce}}}\big)$. Taking the log-ratio against~\eqref{eq:app_coll_lb} and multiplying numerator and denominator by $e^{p_+/\tau_{\text{nce}}}$ gives
\[
  \begin{aligned}
    \mathcal{L}_{\text{pred}}(c) - \mathcal{L}_{\text{pred}}(\theta^*)
    &\ge \ln\!\left(\frac{1 + N_{\text{act}} e^{(p_- - p_+)/\tau_{\text{nce}}} + (|\mathcal{N}_t| - N_{\text{act}}) e^{-p_+/\tau_{\text{nce}}}}{1 + |\mathcal{N}_t| e^{-p_+/\tau_{\text{nce}}}}\right) \\
    &= \ln\!\left(\frac{e^{p_+/\tau_{\text{nce}}} + N_{\text{act}} e^{p_-/\tau_{\text{nce}}} + |\mathcal{N}_t| - N_{\text{act}}}{e^{p_+/\tau_{\text{nce}}} + |\mathcal{N}_t|}\right)
    = \ln\!\left(1 + \frac{N_{\text{act}}(e^{p_-/\tau_{\text{nce}}} - 1)}{e^{p_+/\tau_{\text{nce}}} + |\mathcal{N}_t|}\right) > 0,
  \end{aligned}
\]
for \emph{every} $p_+, p_-, \tau_{\text{nce}} > 0$ and $N_{\text{act}} \ge 1$ (at the logged training mean $p_+ \approx p_- \approx 0.172, \tau_{\text{nce}} = 0.05, |\mathcal{N}_t| = 64$, the gap is $+0.28\text{ nats}$ at $N_{\text{act}} = 1$ and $+1.26\text{ nats}$ at $N_{\text{act}} = 8$). In particular,
\begin{align*}
  p_- = p_+ = p &\implies \mathcal{L}_{\text{pred}}(c) \ge \ln(1 + N_{\text{act}}), \qquad \mathcal{L}_{\text{pred}}(\theta^*) \le |\mathcal{N}_t| e^{-p/\tau_{\text{nce}}}, \\
  p_- > p_+ &\implies \mathcal{L}_{\text{pred}}(c) - \mathcal{L}_{\text{pred}}(\theta^*) \ge \frac{p_- - p_+}{\tau_{\text{nce}}} + \ln N_{\text{act}} - \ln\!\big(1 + |\mathcal{N}_t|e^{-p_+/\tau_{\text{nce}}}\big) = \Omega(1/\tau_{\text{nce}}).
\end{align*}
Because $\mathcal{C}_{b,t}$ contains \emph{only} registers from physically disjoint environments $b' \ne b$, competitor scoring introduces zero within-stream false negatives.

\emph{Implementation Parity Note.} In~\eqref{eq:loss}, each $64$-negative pool combines $48$ cross-stream negatives (drawn across $B = 4$ disjoint environments per step, e.g., separate \emph{HM3D} houses in our primary $72$-stream training split) with $16$ distant within-stream negatives filtered by $|\Delta t| > 60$ and $\max_i e_i^\top e_- < 0.75$. Up to $8$ valid registers are sampled per competitor stream in $\mathcal{C}_{b,t}$, and $s_0^{\text{null}} = \max(0.15, s_0 - m_{\text{null}}) = 0.42$ at $s_0 = 0.60, m_{\text{null}} = 0.18$ (ablated across $m_{\text{null}} \in \{0.04, 0.10, 0.18\}$ in Table~\ref{tab:app_abl17}). For identical generic background patches across two real environments, a smooth adapter cannot achieve exact $K_{g^*,\ell}^\top k_i = 1$ and $\le s_0 - m_{\text{null}}$ simultaneously; the proposition characterizes the idealized separable limit ruling out constant-key collapse as a global optimum.
\end{proof}

%% file: sections/appendix/app_b_outlier.tex
\section{Bounded Outlier Robustness of Noisy-OR Predictive Energy vs.\ Raw NLL}
\label{app:outlier}
\renewcommand{\thetable}{\Alph{section}.\arabic{table}}
\setcounter{table}{0}

\cref{sec:method_energy} minimizes the expected token-weighted ($w_i$-weighted) unexplained surprise $E_{\text{res}}(q) = \sum_i w_i \pi_i(q)$ (\cref{eq:energy}) rather than the exact Noisy-OR negative log-likelihood (NLL). Below we derive their exact probabilistic and analytical relationship (summarized in Table~\ref{tab:outlier_cmp}), clarifying both why $E_{\text{res}}(q)$ is provably outlier-robust and why surprise-gated birth (\cref{prop:birth}) complements its boundedness.

\paragraph{Probabilistic Derivation of Noisy-OR Likelihood.}
Fix frame $t$ with normalized token weights $w \in \Delta^{N_t - 1}$, valid registers $g \in \{1,\dots,M\}$, affinities $r_g(i) \in [0,1]$, and activations $q \in [0,1]^M$. Consider a generative model with mutually independent latent binary indicators $Z_{g,i} \sim \operatorname{Bernoulli}(q_g r_g(i))$ indicating whether register $g$ explains observation token $i$, and define the observed explanation indicator $Y_i \triangleq \max_{1 \le g \le M} Z_{g,i} \in \{0,1\}$. Then the probability that token $i$ goes \emph{unexplained} by all $M$ registers is
\[
  \pi_i(q) \triangleq P(Y_i = 0 \mid q) = \prod_{g=1}^{M} P(Z_{g,i} = 0 \mid q) = \prod_{g=1}^{M}\big(1 - q_g r_g(i)\big) \in [0,1],
\]
and the probability that token $i$ is explained is $P(Y_i = 1 \mid q) = 1 - \pi_i(q)$. By linearity of expectation, $E_{\text{res}}(q)$ is the exact expected $w_i$-weighted unexplained token fraction (expected weighted 0--1 loss) under this Noisy-OR generative model, whereas $\mathcal{L}_{\text{NLL}}(q)$ is the $w_i$-weighted negative log-likelihood of observing all tokens explained ($Y_i = 1$ for all $i$):
\begin{equation}
  E_{\text{res}}(q) = \sum_{i=1}^{N_t} w_i\,\pi_i(q) = \mathbb{E}_{Z \mid q}\!\left[\sum_{i=1}^{N_t} w_i(1 - Y_i)\right] \in [0, 1], \qquad
  \mathcal{L}_{\text{NLL}}(q) \triangleq -\sum_{i=1}^{N_t} w_i \ln\!\big(1 - \pi_i(q)\big) \in [0, +\infty],
  \label{eq:app_nll}
\end{equation}
with the standard extended-real convention $-\ln 0 = +\infty$.

\smallskip
\noindent\textbf{Proposition~B.1 (Tight Lower Bound, Zero-Set Equivalence, Outlier Robustness \& Multilinearity).}
\emph{For any $w \in \Delta^{N_t - 1}$, $r_g(i) \in [0,1]$, and $q \in [0,1]^M$:}
\begin{enumerate}\vspace{-4pt}\setlength{\itemsep}{0pt}\setlength{\parskip}{0pt}
  \item \textbf{(Exact lower-bound sandwich \& zero-set equivalence)} $0 \le E_{\text{res}}(q) \le \mathcal{L}_{\text{NLL}}(q)$ holds pointwise on $[0,1]^M$. Moreover, whenever $w_i > 0$ for all $i$,
  \begin{equation}
    E_{\text{res}}(q) = 0 \iff \pi_i(q) = 0 \;\;\forall i \iff \mathcal{L}_{\text{NLL}}(q) = 0.
    \label{eq:app_zero_equiv}
  \end{equation}
  \item \textbf{(First-order equivalence near full explanation)} Whenever $\max_i \pi_i(q) \le \delta < 1$, $E_{\text{res}}(q)$ is the exact first-order Taylor lower bound of $\mathcal{L}_{\text{NLL}}(q)$ around $\pi = \mathbf{0}$:
  \begin{equation}
    0 \le \mathcal{L}_{\text{NLL}}(q) - E_{\text{res}}(q) \le \frac{\delta}{2(1 - \delta)}\, E_{\text{res}}(q) = O(\delta^2).
    \label{eq:app_first_order}
  \end{equation}
  \item \textbf{(Exact boundedness against unexplainable outlier tokens)} Suppose a single transient outlier token $i_0$ (e.g., motion blur, glare, or an occluding passerby) satisfies $r_g(i_0) = 0$ for all $g$, so $\pi_{i_0}(q) \equiv 1$ for all $q \in [0,1]^M$. Then $\mathcal{L}_{\text{NLL}}(q) \equiv +\infty$ identically on $[0,1]^M$ (and perturbing a single affinity to $r_{g_0}(i_0) = \epsilon_s \in (0, 1)$ yields exploding state-gradient magnitude $w_{i_0}/q_{g_0} \to \infty$ as $q_{g_0} \to 0^+$ and exploding affinity-gradient magnitude $w_{i_0}/\epsilon_s \to \infty$ as $\epsilon_s \to 0^+$), whereas $E_{\text{res}}(q)$ decomposes as
  \begin{equation}
    E_{\text{res}}(q) = w_{i_0} + \sum_{i \ne i_0} w_i\,\pi_i(q) \in [0,1],
    \label{eq:app_outlier_decomp}
  \end{equation}
  contributing only a $q$-independent constant $w_{i_0}$ with \emph{zero} gradient distortion ($\partial_{q_g} w_{i_0} \equiv 0$).
  \item \textbf{(Block multilinearity vs.\ rational curvature)} For every coordinate $g$, $\partial_{q_g}^2 E_{\text{res}}(q) \equiv 0$, so adding $(\rho/2)\|q\|_2^2$ yields the closed-form 1D quadratic update~\eqref{eq:update} with zero line search. By contrast, wherever $\pi_i(q) < 1$, $\mathcal{L}_{\text{NLL}}$ has non-negative rational curvature
  \[
    \frac{\partial^2 \mathcal{L}_{\text{NLL}}(q)}{\partial q_g^2} = \sum_{i=1}^{N_t} w_i \frac{r_g(i)^2 \big(\pi_i^{(-g)}(q_{-g})\big)^2}{\big(1 - \pi_i(q)\big)^2}
  \]
  (strictly positive wherever $w_i r_g(i)\pi_i^{(-g)}(q_{-g}) > 0$ and unbounded as $\pi_i(q) \to 1^-$), admitting no closed-form coordinate minimizer in general.
\end{enumerate}

\begin{table}[!t]
  \centering
  \caption{\textbf{Exact Noisy-OR NLL vs.\ bounded predictive surprise $E_{\text{res}}(q)$} ($w \in \Delta^{N_t-1}$, $r_g(i) \in [0,1]$, $q \in [0,1]^M$).}
  \label{tab:outlier_cmp}
  \vspace{2pt}
  \scriptsize
  \renewcommand{\arraystretch}{0.94}
  \setlength{\tabcolsep}{6pt}
  \begin{tabularx}{\textwidth}{@{}l >{\raggedright\arraybackslash}X >{\raggedright\arraybackslash}X@{}}
    \toprule
    \textbf{Property} & \textbf{Raw Noisy-OR NLL $\mathcal{L}_{\text{NLL}}(q)$} & \textbf{Predictive Surprise $E_{\text{res}}(q)$ (\texttt{PEBA})} \\
    \midrule
    Generative interpretation & $-\ln P(Y_i = 1\;\forall i \mid q)$ & $\mathbb{E}_{Z\mid q}[\sum_i w_i(1 - Y_i)]$ (expected 0--1 loss) \\
    Codomain on $[0,1]^M$ & $[0, +\infty]$ (diverges at $\pi_i = 1$) & $[0, 1]$ (strictly bounded) \\
    Zero-set equivalence ($w_i > 0$) & $\pi_i(q) = 0\;\forall i$ & $\pi_i(q) = 0\;\forall i$ (identical) \\
    Relation near $\pi_i \to 0$ & $E_{\text{res}}(q) + \frac{1}{2}\sum_i w_i \pi_i(q)^2 + O(\pi^3)$ & Exact first-order Taylor lower bound \\
    Single unexplainable patch ($r_g(i_0) = 0$ or $\epsilon_s \to 0^+$) & $+\infty$; $\partial_{q_{g_0}} = -w_{i_0}/q_{g_0}$, $\partial_{r_{g_0}} = -w_{i_0}/\epsilon_s$ & Constant $+w_{i_0}$ (zero $q$-gradient, $\partial_{q_g} w_{i_0} = 0$) \\
    Curvature in $q_g$ ($\partial^2 / \partial q_g^2$) & Rational; pole of order $1/(1 - \pi_i)^2$ & Identically $0$ (exact block multilinearity) \\
    Coordinate update solver & Iterative 1D solver / line search & Closed-form clip~\eqref{eq:update}, zero line search \\
    \bottomrule
  \end{tabularx}
\end{table}

\begin{proof}
\emph{Proof sketch.} The Maclaurin expansion $-\ln(1 - u) = u + \sum_{m \ge 2} u^m / m$ yields the global lower bound and $O(\delta^2)$ tightness near zero (items~1--2), while the pole at $u = 1$ causes $\mathcal{L}_{\text{NLL}}$ and its rational curvature to diverge on unexplainable tokens where multilinear $E_{\text{res}}$ adds only $+w_{i_0}$ (items~3--4).

\textbf{(1)} For any $u \in [0,1)$, the Maclaurin series of $-\ln(1 - u)$ converges absolutely with strictly positive terms:
\begin{equation}
  -\ln(1 - u) = \sum_{m=1}^{\infty} \frac{u^m}{m} = u + \sum_{m=2}^{\infty} \frac{u^m}{m} \ge u,
  \label{eq:app_taylor}
\end{equation}
with equality if and only if $u = 0$, while at $u = 1$ we have $-\ln(1 - 1) = +\infty > 1 = u$. Applying~\eqref{eq:app_taylor} to $u = \pi_i(q) \in [0,1]$ and summing with weights $w_i \ge 0$ gives $0 \le E_{\text{res}}(q) \le \mathcal{L}_{\text{NLL}}(q)$; whenever $w_i > 0$ for all $i$, equality in~\eqref{eq:app_taylor} yields $E_{\text{res}}(q) = 0 \iff \pi_i(q) = 0\;\forall i \iff -\ln(1 - \pi_i(q)) = 0\;\forall i \iff \mathcal{L}_{\text{NLL}}(q) = 0$, proving~\eqref{eq:app_zero_equiv}.

\textbf{(2)} For any $u \in [0, \delta]$ with $\delta < 1$, bounding $1/m \le 1/2$ for all $m \ge 2$ in~\eqref{eq:app_taylor} yields
\[
  0 \le -\ln(1 - u) - u = \sum_{m=2}^{\infty} \frac{u^m}{m} \le \frac{u^2}{2}\sum_{j=0}^{\infty} u^j = \frac{u^2}{2(1 - u)} \le \frac{\delta}{2(1 - \delta)}\, u.
\]
Setting $u = \pi_i(q)$ and summing against $w_i$ gives~\eqref{eq:app_first_order}, and since $E_{\text{res}}(q) \le \delta$, the gap satisfies $\mathcal{L}_{\text{NLL}}(q) - E_{\text{res}}(q) \le \delta^2 / (2(1-\delta)) = O(\delta^2)$. Likewise, substituting $\frac{1}{1 - \pi_i(q)} = 1 + \frac{\pi_i(q)}{1 - \pi_i(q)}$ into $\partial_{q_g}\mathcal{L}_{\text{NLL}}(q)$ splits off $\partial_{q_g} E_{\text{res}}(q) = -\sum_i w_i r_g(i)\pi_i^{(-g)}(q_{-g})$ directly:
\[
  \frac{\partial \mathcal{L}_{\text{NLL}}(q)}{\partial q_g}
  = -\sum_{i=1}^{N_t} w_i\!\left(1 + \frac{\pi_i(q)}{1 - \pi_i(q)}\right) r_g(i)\,\pi_i^{(-g)}(q_{-g})
  = \frac{\partial E_{\text{res}}(q)}{\partial q_g} - \sum_{i=1}^{N_t} w_i \frac{\pi_i(q)}{1 - \pi_i(q)}\, r_g(i)\,\pi_i^{(-g)}(q_{-g}),
\]
which matches $\nabla_q E_{\text{res}}(q)$ to first order as $\delta \to 0$.

\textbf{(3)} If $r_g(i_0) = 0$ for all $g$, then $\pi_{i_0}(q) \equiv 1$, so any positive weight $w_{i_0} > 0$ in~\eqref{eq:app_nll} drives $\mathcal{L}_{\text{NLL}}(q) = +\infty$ everywhere on $[0,1]^M$. Even if a single register affinity is perturbed to $r_{g_0}(i_0) = \epsilon_s \in (0,1)$ with all other $r_g(i_0) = 0$ and $q_{g_0} \in (0,1)$, we have $\pi_{i_0}(q) = 1 - q_{g_0} r_{g_0}(i_0)$ and $1 - \pi_{i_0}(q) = q_{g_0} r_{g_0}(i_0)$, so token $i_0$'s NLL term $-w_{i_0}\ln(q_{g_0} r_{g_0}(i_0))$ produces diverging state and affinity partial derivatives:
\[
  \frac{\partial}{\partial q_{g_0}}\big[-w_{i_0}\ln(q_{g_0}\epsilon_s)\big] = -\frac{w_{i_0}}{q_{g_0}} \xrightarrow{q_{g_0} \to 0^+} -\infty, \quad
  \left.\frac{\partial}{\partial r_{g_0}(i_0)}\big[-w_{i_0}\ln(q_{g_0} r_{g_0}(i_0))\big]\right|_{r_{g_0}(i_0)=\epsilon_s} = -\frac{w_{i_0}}{\epsilon_s} \xrightarrow{\epsilon_s \to 0^+} -\infty.
\]
By contrast, in~\eqref{eq:app_outlier_decomp} the outlier contributes only the $q$-independent constant $w_{i_0} \le 1$ (with $\partial_{q_g} w_{i_0} \equiv 0$ and bounded affinity derivative $\partial_{r_{g_0}(i_0)} \pi_{i_0}(q) = -q_{g_0} \in [-1, 0]$), introducing zero outlier gradient distortion into coordinate inference on $\{i \ne i_0\}$.

\textbf{(4)} Differentiating $\pi_i(q) = (1 - q_g r_g(i))\,\pi_i^{(-g)}(q_{-g})$ with respect to $q_g$ gives $\partial_{q_g}\pi_i(q) = -r_g(i)\,\pi_i^{(-g)}(q_{-g})$ and $\partial_{q_g}^2 \pi_i(q) \equiv 0$, so $\partial_{q_g}^2 E_{\text{res}}(q) \equiv 0$. By contrast, differentiating~\eqref{eq:app_nll} twice yields the first derivative in item~(2) and the rational second derivative stated in item~(4); setting $\partial_{q_g}\mathcal{L}_{\text{NLL}}(q) + \lambda + \rho q_g = 0$ produces a high-degree rational equation in $q_g$ with poles at $1 - \pi_i(q) = 0$, requiring iterative inner line search, whereas $E_{\text{res}}$ yields the exact closed-form update~\eqref{eq:update}.
\end{proof}

\paragraph{Complementary Role of Surprise-Gated Birth.}
Boundedness of $E_{\text{res}}$ does \emph{not} mean unexplainable views are ignored: a transient outlier patch ($w_{i_0} \ll \gamma_{\text{birth}}$) raises $E_{\text{res}}(q^*)$ only by $w_{i_0}$ without disturbing active registers or triggering spurious births, whereas an \emph{entire unseen scene} ($\sum_i w_i \pi_i(q^*) > \gamma_{\text{birth}} = 0.65$) triggers surprise-gated birth (\cref{prop:birth}) instead of forcing existing registers to chase a diverging log-likelihood penalty.

%% file: sections/appendix/app_c_arch_mmax.tex
\section{Register Buffer Sensitivity, 5-Seed Training Variance, Architectural Details \& Memory Profiling}
\label{app:arch}
\renewcommand{\thetable}{\Alph{section}.\arabic{table}}
\renewcommand{\thealgorithm}{\Alph{section}.\arabic{algorithm}}
\renewcommand{\theHalgorithm}{\Alph{section}.\arabic{algorithm}}
\setcounter{table}{0}
\setcounter{algorithm}{0}

\subsection{Inference-Only Register Buffer Ceiling ($M_{\max}$) Sensitivity}
A natural question regarding any fixed-shape tensor state is whether the hardware buffer ceiling $M_{\max}$ behaves like a tuned cluster count $K$ in fixed-slot models (\cref{tab:ablations}A-b). Unlike fixed-$K$ simplex slots---where every allocated slot competes on $\Delta^{K-1}$ from frame~$0$ and dilutes activations---$M_{\max}$ does not add parameters or alter active register inference in \texttt{PEBA}: all $1{,}407{,}269$ trainable weights reside in the per-frame contextual key-weight adapter $\phi_\theta$, unallocated registers are masked out of relaxation and readout, and closest-pair register merging triggers \emph{exclusively} when $M_{t-1} = M_{\max}$. Table~\ref{tab:mmax_sweep} evaluates the single locked \texttt{PEBA} checkpoint across $M_{\max} \in \{8, 16, 32, 64, 128\}$ without retraining (development split + multi-km \emph{KITTI Odometry} \texttt{Seq 00, 02, 05, 06, 07}; held-out test split untouched).

\begin{table}[!ht]
  \centering
  \caption{\textbf{Inference-only register buffer ceiling ($M_{\max}$) sensitivity} (no retraining; locked \texttt{PEBA} checkpoint on the development split and multi-km \emph{KITTI Odometry}; $M_{\text{act}}$/$M_{\text{fin}}$ = mean active/final registers). State sizes are in binary $\text{MiB}$ ($\text{fp32}$, $B{=}1$, $L{=}64$, $K_{\text{idf}}{=}512$; $10.0/12.0\text{ MiB} = 10.50/12.60\text{ MB}$). Above natural birth count $M_{\text{nat}}$, indoor behavior is \textbf{bitwise identical} with no latency overhead.}
  \label{tab:mmax_sweep}
  \vspace{2pt}
  \scriptsize
  \setlength{\tabcolsep}{0pt}
  \begin{tabular*}{\textwidth}{@{\extracolsep{\fill}}c c c cc c ccc ccc c@{}}
    \toprule
    & & \multicolumn{3}{c}{\textbf{ScanNet (Dev)}} & \multicolumn{4}{c}{\textbf{HM3D Multi-Room (Dev)}} & \multicolumn{3}{c}{\textbf{\emph{KITTI} Loops ($2{,}835$f)}} & \\
    \cmidrule(lr){3-5} \cmidrule(lr){6-9} \cmidrule(lr){10-12}
    $M_{\max}$ & \hdr{\textbf{State MiB}\\\textbf{(Reg / Tot)}} & $M_{\text{act}}$ & \hdr{\textbf{Scene}\\\textbf{F1$\uparrow$}} & \hdr{\textbf{Dorm.\ R@10}\\\textbf{($\ge$150f)$\uparrow$}} & $M_{\text{act}}$ & \hdr{\textbf{Scene}\\\textbf{F1$\uparrow$}} & \hdr{\textbf{Dorm.}\\\textbf{R@10$\uparrow$}} & \hdr{\textbf{Lookalike}\\\textbf{AUROC$\uparrow$}} & \hdr{$M_{\text{act}}$\\\textbf{($M_{\text{fin}}$)}} & \hdr{\textbf{Scene F1 /}\\\textbf{NMI$\uparrow$}} & \hdr{\textbf{Dorm.\ R@10}\\\textbf{($\ge$150f)$\uparrow$}} & \hdr{\textbf{ms/f}\\\textbf{(SN/HM/KT)}} \\
    \midrule
    8 & 2.5 / 4.5 & 7.1 & 0.473 & 0.555 (0.481) & 7.9 & 0.443 & 0.300 & 0.527 & 8.0 (8.0) & 0.096 / 0.364 & \textbf{0.305} (0.281) & 6.2 / 5.9 / 8.7 \\
    16 & 5.0 / 7.0 & \textbf{9.8} & \textbf{0.531} & \textbf{0.558} (0.481) & 14.1 & \textbf{0.475} & 0.317 & 0.726 & 14.8 (16.0) & 0.176 / 0.532 & 0.298 (0.273) & 6.3 / 6.3 / 12.5 \\
    \rowcolor{pebashade}
    \textbf{32 (Default)} & \textbf{10.0 / 12.0} & \textbf{9.8} & \textbf{0.531} & \textbf{0.558} (0.481) & \textbf{16.0} & \textbf{0.475} & \textbf{0.319} & \textbf{0.734} & 27.2 (30.8) & 0.265 / 0.640 & 0.271 (0.248) & 6.2 / 6.4 / 17.5 \\
    64 & 20.0 / 22.0 & \textbf{9.8} & \textbf{0.531} & \textbf{0.558} (0.481) & \textbf{16.0} & \textbf{0.475} & \textbf{0.319} & \textbf{0.734} & \textbf{33.2 (38.4)} & \textbf{0.304 / 0.666} & 0.240 (0.214) & 6.3 / 6.4 / 19.2 \\
    128 & 40.1 / 42.1 & \textbf{9.8} & \textbf{0.531} & \textbf{0.558} (0.481) & \textbf{16.0} & \textbf{0.475} & \textbf{0.319} & \textbf{0.734} & \textbf{33.2 (38.4)} & \textbf{0.304 / 0.666} & 0.240 (0.214) & 6.3 / 6.4 / 19.2 \\
    \bottomrule
  \end{tabular*}
\end{table}

\noindent\textbf{Key observations.}
\emph{ScanNet} ($M_{\text{nat}} = 9.8$) is bitwise identical for all $M_{\max} \ge 16$; \emph{HM3D} multi-room walkthroughs ($M_{\text{nat}} = 16.0$) are bitwise identical for all $M_{\max} \ge 32$; and multi-km \emph{KITTI} loops ($M_{\text{nat}} = 38.4$) plateau identically for all $M_{\max} \ge 64$, lifting road-zone F1/NMI ($0.265/0.640 \to 0.304/0.666$) while forced merging at smaller $M_{\max}$ trades zone resolution for slightly broader cross-segment \emph{Dormant R@10} ($0.240 \to 0.271\text{--}0.305$, all $2.2\times\text{--}2.7\times$ \emph{Flat Hopfield} $0.111$). Thus $M_{\max} = 32$ is purely a hardware memory ceiling sitting strictly on the zero-merge indoor plateau.

\subsection{5-Seed Self-Supervised Training Variance (Held-Out Test \& Development Splits)}
Main-text tables report the single canonical checkpoint selected solely by lowest self-supervised training InfoNCE loss (Seed~$23$, shared across \cref{tab:main_test16,tab:downstream,tab:generality} and Tables~\ref{tab:mmax_sweep}, \ref{tab:app_mask_transfer}, and \ref{tab:app_scannetpp}). To verify stability across random initializations and minibatch pairings, Table~\ref{tab:seed_variance} evaluates $N = 5$ independent runs (seeds $\{23, 42, 101, 202, 303\}$) under the identical $3$-epoch cosine schedule on the $72$-stream \emph{HM3D} split, varying orthogonal $\phi_\theta$ initialization, $4$-stream disjoint-environment pairing for $\mathcal{C}_{b,t}$, horizontal flips, quadrant masking, and query subsampling. Each seed selects its lowest training-loss checkpoint ($5/5$ select Epoch~$1$, zero validation/test tuning; unbiased $N - 1$ sample $\text{mean} \pm \text{std}$).

Development-split standard deviations in Table~\ref{tab:seed_variance} also calibrate optimization noise for the paired fixed-seed ablations (\cref{tab:ablations}, Table~\ref{tab:app_abl17}): every leave-one-out drop in \cref{tab:ablations}A ($3.4\text{--}24.9\text{ pts}$ on \emph{HM3D} recall/disambiguation; $10.5\text{ pts}$ on start-room \emph{Revisit Margin}) exceeds full \texttt{PEBA}'s seed std ($0.5\text{--}1.0\text{ pts}$ and $3.3\text{ pts}$) by $>3\times$, whereas the salience-only vs.\ $+2\text{D}$ layout trade-off in \cref{tab:ablations}B sits within $1\text{--}3\times$ seed std (with full \texttt{PEBA} achieving lower training loss: $2.114$ vs.\ $2.138$; $5$-seed mean $2.114 \pm 0.010$).

\begin{table}[!ht]
  \centering
  \vspace{-2pt}
  \caption{\textbf{5-seed self-supervised training variance of \texttt{PEBA} on the held-out test split (top) and development split (bottom)} ($8\times 12$ dense \emph{DINOv2} RGB patches; sample $\text{mean} \pm \text{std}$ across $N = 5$ independent training runs). Deterministic parameter-free references have $\text{std} \equiv 0.000$. Every single seed ($5/5$) outperforms both \texttt{PEBA-TF} and \emph{Flat Modern Hopfield} on held-out \emph{ScanNet} \& \emph{HM3D} \emph{Dormant R@10}, $\ge 150\text{f}$ long-gap recall, \emph{HM3D} room-level \emph{Scene F1}, and start-room \emph{Revisit Margin}.}
  \label{tab:seed_variance}
  \vspace{2pt}
  \scriptsize
  \renewcommand{\arraystretch}{0.95}
  \setlength{\tabcolsep}{0pt}
  \begin{tabular*}{\textwidth}{@{\extracolsep{\fill}}l c c ccc cccc@{}}
    \toprule
    & & & \multicolumn{3}{c}{\textbf{ScanNet ($8{\times}12$ Patches)}} & \multicolumn{4}{c}{\textbf{HM3D Multi-Room ($8{\times}12$ Patches)}} \\
    \cmidrule(lr){4-6} \cmidrule(lr){7-10}
    \textbf{Seed / Summary} & \hdr{\textbf{Loss}\\\textbf{(Top1)}} & \hdr{\textbf{Births}\\\textbf{/Traj}} & \hdr{\textbf{Scene F1}\\\textbf{/ NMI$\uparrow$}} & \hdr{\textbf{Dorm.\ R@10}\\\textbf{($\ge$150f)$\uparrow$}} & \hdr{\textbf{Look.}\\\textbf{100$\uparrow$}} & \hdr{\textbf{Scene F1}\\\textbf{(Rm/Loc)}} & \hdr{\textbf{Dorm.\ R@10}\\\textbf{($\ge$150f)$\uparrow$}} & \hdr{\textbf{Look.\ 180}\\\textbf{(Rm/Loc)}} & \hdr{\textbf{Start Mrg.}\\\textbf{(Dup\%)$\uparrow$}} \\
    \midrule
    \multicolumn{10}{@{}l}{\emph{\textbf{Held-Out Test Split ($8$ unseen ScanNet spaces + $8$ trajectories across $4$ unseen HM3D houses):}}} \\
    Seed 23 (\emph{Canonical}) & 2.114 (.688) & 26.4 & .574 / .547 & .673 (.562) & .658 & .433 / .467 & .348 (.272) & .751 / .789 & $+.219$ (25\%) \\
    Seed 42 & 2.116 (.684) & 25.3 & .561 / .536 & .667 (.500) & .657 & .403 / .459 & .359 (.275) & .730 / .769 & $+.259$ (63\%) \\
    Seed 101 & 2.098 (.690) & 25.6 & .527 / .500 & .684 (.417) & .629 & .418 / .460 & .356 (.284) & .774 / .809 & $+.254$ (50\%) \\
    Seed 202 & 2.117 (.682) & 25.1 & .575 / .549 & .678 (.479) & .653 & .413 / .456 & .347 (.272) & .732 / .770 & $+.239$ (38\%) \\
    Seed 303 & 2.126 (.679) & 24.8 & .560 / .561 & .696 (.521) & .647 & .412 / .441 & .359 (.275) & .656 / .678 & $+.240$ (75\%) \\
    \rowcolor{pebashade}
    \textbf{\texttt{PEBA} ($\mu {\pm} \sigma$)} & \textbf{2.114${\pm}$.010} & \textbf{25.4${\pm}$0.6} & \textbf{.559${\pm}$.019} & \textbf{.680${\pm}$.011} & \textbf{.649${\pm}$.012} & \textbf{.416${\pm}$.011} & \textbf{.353${\pm}$.006} & \textbf{.729${\pm}$.044} & \textbf{$+$.242${\pm}$.016} \\
    \emph{Ref: \texttt{PEBA-TF}} & --- & --- & \emph{.549 / .541} & \emph{.620 (.375)} & \emph{.637} & \emph{.390 / .444} & \emph{.310 (.213)} & \emph{.663 / .669} & \emph{$+.142$ (50\%)} \\
    \emph{Ref: Hopfield} & --- & --- & --- & \emph{.491 (.375)} & \emph{.566\textsuperscript{\dag}} & --- & \emph{.218 (.190)} & \emph{.619\textsuperscript{\dag} / .649\textsuperscript{\dag}} & --- \\
    \midrule
    \multicolumn{10}{@{}l}{\emph{\textbf{Development Split ($8$ ScanNet spaces + $8$ HM3D round-trips):}}} \\
    Seed 23 (\emph{Canonical}) & 2.114 (.688) & 26.4 & .531 / .536 & .558 (.481) & .514 & .475 / .484 & .319 (.194) & .734 / .753 & $+.298$ (25\%) \\
    Seed 42 & 2.116 (.684) & 25.3 & .530 / .536 & .513 (.426) & .533 & .430 / .475 & .340 (.197) & .727 / .747 & $+.230$ (38\%) \\
    Seed 101 & 2.098 (.690) & 25.6 & .522 / .522 & .539 (.435) & .516 & .423 / .461 & .316 (.194) & .725 / .740 & $+.272$ (38\%) \\
    Seed 202 & 2.117 (.682) & 25.1 & .525 / .530 & .494 (.398) & .544 & .435 / .459 & .332 (.207) & .728 / .742 & $+.227$ (50\%) \\
    Seed 303 & 2.126 (.679) & 24.8 & .503 / .521 & .529 (.370) & .533 & .422 / .456 & .321 (.202) & .721 / .737 & $+.224$ (38\%) \\
    \rowcolor{pebashade}
    \textbf{\texttt{PEBA} ($\mu {\pm} \sigma$)} & \textbf{2.114${\pm}$.010} & \textbf{25.4${\pm}$0.6} & \textbf{.522${\pm}$.011} & \textbf{.527${\pm}$.025} & \textbf{.528${\pm}$.013} & \textbf{.437${\pm}$.022} & \textbf{.326${\pm}$.010} & \textbf{.727${\pm}$.005} & \textbf{$+$.250${\pm}$.033} \\
    \emph{Ref: \texttt{PEBA-TF}} & --- & --- & \emph{.503 / .532} & \emph{.532 (.389)} & \emph{.510} & \emph{.424 / .456} & \emph{.291 (.168)} & \emph{.700 / .725} & \emph{$+.062$ (63\%)} \\
    \emph{Ref: Hopfield} & --- & --- & --- & \emph{.458 (.407)} & \emph{.537\textsuperscript{\dag}} & --- & \emph{.196 (.134)} & \emph{.567\textsuperscript{\dag} / .578\textsuperscript{\dag}} & --- \\
    \bottomrule
  \end{tabular*}
  \vspace{1pt}
  {\scriptsize \raggedright \textsuperscript{\dag}Raw frozen \emph{DINOv2} cosine AUROC. Rm / Loc = full-room / local-subregion 3D polygons; Look.\ 100 / 180 = Lookalike AUROC at min.\ gap 100 / 180 frames.\par}
\end{table}

\noindent Sub-metric 5-seed standard deviations remain similarly tight: on the held-out test split, \emph{ScanNet} NMI is $0.539 \pm 0.023$ ($\ge 150\text{f}$ R@10: $0.496 \pm 0.054$) and \emph{HM3D} local-subregion F1 is $0.457 \pm 0.010$ ($\ge 150\text{f}$ R@10: $0.275 \pm 0.005$); on the development split, \emph{ScanNet} NMI is $0.529 \pm 0.007$ ($\ge 150\text{f}$ R@10: $0.422 \pm 0.042$) and \emph{HM3D} local-subregion F1 is $0.467 \pm 0.012$ ($\ge 150\text{f}$ R@10: $0.199 \pm 0.006$).

\subsection{Exact Parameter Breakdown of Contextual Key-Weight Adapter $\phi_\theta$}
Table~\ref{tab:param_breakdown} lists every learnable tensor in locked \texttt{PEBA} ($d_v{=}1024$ values, $d_k{=}256$ keys, $H{=}4$ heads, $d_{\text{ff}}{=}512$ FFN, $n_{\text{layers}}{=}2$ Pre-LN blocks, $d_e{=}16$ 2D edge features). Frozen values ($v_i \equiv e_i$), the online inverse-document-frequency (IDF) rarity sketch, and the closed-form register operator add no trainable parameters.

\begin{table}[!ht]
  \centering
  \vspace{-4pt}
  \caption{\textbf{Exact tensor-by-tensor parameter breakdown of locked \texttt{PEBA} ($1{,}407{,}269$ trainable parameters).} Ablation variants modify only the indicated module: removing salience and 2D edge-values yields $1{,}400{,}228$; keeping salience without edge-values yields $1{,}400{,}741$; doubling adapter depth to $4$ layers (no edge-values) yields $2{,}454{,}949$; adding optional camera-frame 3D residuals yields $1{,}429{,}321$ ($1{,}428{,}808$ w/o salience); and adding FiLM semantic-edge modulation yields $1{,}415{,}461$.}
  \label{tab:param_breakdown}
  \vspace{2pt}
  \scriptsize
  \setlength{\tabcolsep}{5pt}
  \begin{tabularx}{\textwidth}{@{}l >{\raggedright\arraybackslash}X c r r@{}}
    \toprule
    \textbf{Component} & \textbf{Submodule / Tensors} & \textbf{Shape(s)} & \textbf{Count} & \textbf{Subtotal} \\
    \midrule
    Input projection & Linear projection ($d_v \to d_k$, weight + bias) & $(256, 1024), (256)$ & $262{,}144 + 256$ & 262,400 \\
    Vertical stem & Vertical-position MLP ($1 \to 64 \to 256$) + LayerNorm & $(64,1),(256,64),(256)$ & $16{,}768 + 512$ & 17,280 \\
    Pairwise logit bias & Pairwise attention-bias MLP ($4 \to 32 \to H$) & $(32,4),(4,32)$ & $160 + 132$ & 292 \\
    2D edge-value MLP & Pairwise 2D layout MLP ($4 \to 64 \to H d_e$) & $(64,4),(64,64)$ & $320 + 4{,}160$ & 4,480 \\
    Block 0 (Pre-LN) & Pre-LN self-attention (QKV, out) + FFN ($256 \leftrightarrow 512$) & $(768,256),(256,256),(512,256)^2$ & $527{,}104$ & 527,104 \\
    Block 0 edge-value & Per-head edge-value projection (bias-free) & $(64, 16)$ & $1{,}024$ & 1,024 \\
    Block 1 (Pre-LN) & Pre-LN self-attention (QKV, out) + FFN ($256 \leftrightarrow 512$) & $(768,256),(256,256),(512,256)^2$ & $527{,}104$ & 527,104 \\
    Block 1 edge-value & Per-head edge-value projection (bias-free) & $(64, 16)$ & $1{,}024$ & 1,024 \\
    Output key head & Final LayerNorm + bias-free key projection ($d_k \to d_k$) & $(256)\times 2, (256,256)$ & $512 + 65{,}536$ & 66,048 \\
    Salience gate & Linear salience head ($2 d_k \to 1$, weight + bias) & $(1, 512), (1)$ & $512 + 1$ & 513 \\
    \midrule
    \rowcolor{pebashade}
    \textbf{Total \texttt{PEBA}} & \textbf{2D edge-value subtotal: $4{,}480 + 2{\times}1{,}024 = 6{,}528$} & & & \textbf{1,407,269} \\
    \bottomrule
  \end{tabularx}
\end{table}

\noindent\textbf{Initialization \& flip invariance.}
To preserve frozen \emph{DINOv2} cosine geometry at Epoch~0 with full-rank gradients, the input projection uses orthogonal weights (gain $\sqrt{d_v/d_k} = 2.0$), the key projection uses unit-gain orthogonal weights, residual/attention/edge projections use zero-mean Gaussian weights ($\sigma = 0.02\text{--}0.05/\sqrt{d_{\text{in}}}$), and the salience head initializes near zero ($\sigma = 10^{-3}$, bias $0$). With normalized 2D patch centers $p_i = (x_i, y_i) \in [0, 1]^2$, omitting raw $x_i$ from the vertical stem and supplying $b_{ij} = [\|p_i - p_j\|_2, |x_i - x_j|, y_i - y_j, e_i^\top e_j]$ guarantees exact horizontal-flip equivariance ($x_i \mapsto 1 - x_i$).

\subsection{Complete Frozen Hyperparameters, Pseudocode \& Training Protocol}
\cref{alg:peba} (\cref{sec:method}) and Table~\ref{tab:hyperparams} specify causal test-time \texttt{PEBA} execution and all locked hyperparameters.

\noindent\textbf{Online IDF Rarity Sketch.}
At step $t$, a detached $K_{\text{idf}} = 512$ prototype sketch merges frozen patches $e_i$ above cosine $0.75$ to accumulate causal counts $\hat{n}_{\text{idf}}(e_i)$, producing online rarity $\iota_i(t)$ and normalized patch weights $w_i(t)$:
\[
  \iota_i(t) = \max\!\big(0.05,\; -\ln\tfrac{\hat{n}_{\text{idf}}(e_i) + 1}{t + 2}\big), \qquad
  w_i(t) = \frac{\sigma_i\,\iota_i(t)}{\sum_{j=1}^{N} \sigma_j\,\iota_j(t)}, \quad \sigma_i \in \big[e^{-\alpha_{\text{sal}}},\, e^{\alpha_{\text{sal}}}\big].
\]

\noindent\textbf{Facet Consolidation \& Spherical Packing Operators.}
In value-anchored writes (\cref{eq:consolidate}), register $g$'s cumulative active visit count updates as $N_g \leftarrow N_g + q_{t,g}$, and each patch $i$ receives max-normalized register responsibility $\gamma_{g,i} \in (0, 1]$ together with Hopfield attraction-basin routing ($s^{\max}_{g,i} \triangleq \max_{\ell \in \mathcal{L}_g} V_{g,\ell}^\top e_i$, basin $\mathcal{B}_{g,\ell} = \{i : V_{g,\ell}^\top e_i \ge s_{\text{cons}}\}$ at $s_{\text{cons}} = 0.65$; \cref{rem:crack_t2}):
\[
  \gamma_{g,i} = \frac{q_{t,g}\big(r_g(i) + \varepsilon_r\big)}{\max_{h : q_{t,h} > 0} q_{t,h} r_h(i) + \varepsilon_r}, \qquad
  a_{g,\ell,i} = \frac{\mathbb{I}[i \in \mathcal{B}_{g,\ell}]\, e^{\beta V_{g,\ell}^\top e_i}}{\sum_{\ell' : i \in \mathcal{B}_{g,\ell'}} e^{\beta V_{g,\ell'}^\top e_i}}, \qquad
  g^{\text{cons}}_{g,i} = \Pi_{[0,1]}\!\left(\frac{s^{\max}_{g,i} - s_{\text{cons}}}{1 - s_{\text{cons}}}\right).
\]
Forming composite routing weight $\tilde{r}_{g,\ell,i} = \gamma_{g,i}\, g^{\text{cons}}_{g,i}\, a_{g,\ell,i}$ yields the target directions, smoothed appearance prior, count update, and count-damped step size ($\eta_{g,\ell} = 0$ if facet $\ell$ is unmatched):
\[
  \begin{aligned}
    \bar{e}_{g,\ell} &= \operatorname{norm}\!\Big(\sum_{i \in \mathcal{B}_{g,\ell}} \tilde{r}_{g,\ell,i}\, e_i\Big), \qquad
    \bar{k}_{g,\ell} = \operatorname{norm}\!\Big(\sum_{i \in \mathcal{B}_{g,\ell}} \tilde{r}_{g,\ell,i}\, k_i\Big), \qquad
    \hat{p}_{g,\ell} = \frac{m_{g,\ell}}{N_g + \alpha_p}, \\
    m_{g,\ell} &\leftarrow m_{g,\ell} + \max_{i}\big(\gamma_{g,i} a_{g,\ell,i}\big), \qquad
    \eta_{g,\ell} = \min\!\Big(1, \sum_{i} \tilde{r}_{g,\ell,i}\Big)\Pi_{[\eta_{\min}, 0.5]}\!\Big(\frac{1}{m_{g,\ell} + 2}\Big),
  \end{aligned}
\]
where un-attenuated $\max_i(\gamma_{g,i} a_{g,\ell,i})$ is ablated against attenuated $\max_i \tilde{r}_{g,\ell,i}$ in Table~\ref{tab:app_abl17}. Patches with $\gamma_{g,i} > 0.5$ scan in descending $w_i$ order: those with post-update $s^{\max}_{g,i} < \tau_{\text{new}} = 0.75$ allocate a facet, or at $|\mathcal{L}_g| = L = 64$ evict the lowest-utility facet under $\min(m_{g,\ell}, m_{\text{cap}})\,\sigma_{g,\ell}\iota_{g,\ell}$.

\begin{table}[!t]
  \centering
  \vspace{-4pt}
  \caption{\textbf{Complete frozen hyperparameter and self-supervised training specification of \texttt{PEBA}.} All memory and relaxation constants remain fixed across the development split, held-out test split, \emph{ScanNet++}, \emph{EPIC-KITCHENS}, \emph{KITTI}, and the 5-backbone sweep (\cref{tab:generality}).}
  \label{tab:hyperparams}
  \vspace{1pt}
  \scriptsize
  \renewcommand{\arraystretch}{0.90}
  \setlength{\tabcolsep}{4.0pt}
  \begin{tabularx}{\textwidth}{@{}l c >{\raggedright\arraybackslash}X | l c >{\raggedright\arraybackslash}X@{}}
    \toprule
    \textbf{Memory / Relaxation Constant} & \textbf{Value} & \textbf{Role} & \textbf{Training / SSL Constant} & \textbf{Value} & \textbf{Role} \\
    \midrule
    Register ceiling $M_{\max}$ & 32 & Hardware $O(1)$ buffer cap & Batch size $B$ & 4 & $4$ disjoint streams/step (\emph{HM3D}) \\
    Facets per register $L$ & 64 & Value-anchored facet width & BPTT window $W$ & 32 & Truncated rollout length \\
    IDF sketch slots $K_{\text{idf}}$ & 512 & Detached frozen-$e_i$ sketch & Optimizer / WD & AdamW / 0.01 & Grad clip $\ell_2 = 1.0$ \\
    IDF merge cosine & 0.75 & Causal frequency clustering & LR schedule & $1.5{\times}10^{-4}{\to}10^{-5}$ & Cosine; $3$ epochs ($1$ best) \\
    vMF inverse temp.\ $\beta$ & 12.0 & Key resonance \& value routing & InfoNCE temp.\ $\tau_{\text{nce}}$ & 0.05 & Cross-view readout loss \\
    Key match floor $s_0$ & 0.60 & Dense $8\times 12$ key threshold & Query stride / warmup & 4 / 3 & Causal frames skipped early \\
    Readout floor $s_0^{\text{read}}$ & 0.50 & Candidate value gate $g_{\text{sim}}$ & Max pos / negs & 6 / 48+16 & Cross-stream + distant negs \\
    Null-key margin $m_{\text{null}}$ & 0.18 & $s_0^{\text{null}} = 0.42$ (\cref{prop:collapse}) & Competitor cap / stream & 8 & $\le 24$ regs in $\mathcal{C}_{b,t}$ \\
    Sparsity / damping $(\lambda, \rho)$ & 0.05 / 0.30 & Noisy-OR energy~\eqref{eq:energy} & Random h-flip & True & Episode-consistent $x{\mapsto}1{-}x$ \\
    Birth threshold $\gamma_{\text{birth}}$ & 0.65 & $\Lambda_{\text{birth}}=0.45$ (\cref{prop:birth}) & MNN cosine / min $\iota$ & 0.85 / 1.1 & Mutual-NN revisit filter \\
    Relaxation sweeps $K_{\text{relax}}$ & 5 & Gauss--Seidel sweeps/frame & MNN anchors / min gap & 2 / 5 & Past frames \& min frame gap \\
    Min tokens for birth & 3 & Avoids degenerate spawns & Distant neg gap / cos & 60 / $<0.75$ & Frame gap \& max cosine filter \\
    Leaky clamp slope $\varepsilon$ & 0.05 & Straight-through (\cref{lem:leaky}) & Prior smoothing $\alpha_p$ & 0.50 & $\hat{p}_{g,\ell} = m_{g,\ell}/(N_g + \alpha_p)$ \\
    Consolidation gate $s_{\text{cons}}$ & 0.65 & Hopfield basin (\cref{rem:crack_t2}) & Responsibility $\varepsilon_r$ & 0.10 & Multi-active credit split \\
    Packing radius $\tau_{\text{new}}$ & 0.75 & Mode packing (\cref{rem:crack_t2}) & Eviction cap $m_{\text{cap}}$ / $\eta_{\min}$ & 2.0 / 0.03 & Utility count cap \& step floor \\
    Salience bound $\alpha_{\text{sal}}$ & 1.5 & $\sigma_i \in [e^{-1.5}, e^{1.5}]$ & Un-attenuated $m_{g,\ell}$ & True & Omits $g^{\text{cons}}$ count taper \\
    \bottomrule
  \end{tabularx}
\end{table}

\noindent\textbf{Self-Supervised Positive \& Negative Mining Protocol.}
Training $\phi_\theta$ from unannotated monocular RGB without tracker IDs, segmentation masks, or 3D pose (\cref{sec:method_registers}, \cref{eq:loss}) requires mining genuinely predictable positive landmarks $e_+$ while preventing trivial self-matching and same-scene false negatives:
\begin{enumerate}\setlength{\itemsep}{2pt}\setlength{\parskip}{0pt}\setlength{\topsep}{2pt}
  \item \textbf{Pre-write causal queries:} Within each $W = 32$-frame truncated BPTT window across $B = 4$ disjoint-environment streams, predictive queries run every $4$ frames after a $3$-frame warmup ($t \ge 3$) strictly \emph{before} frame $t$ is written into $\mathcal{M}^{(b)}_{t-1}$. Up to $6$ positive targets $e_+$ already stored in $\mathcal{M}^{(b)}_{t-1}$ are scored per query while masking any corresponding patches from $\phi_\theta$'s input at frame $t$.
  \item \textbf{Tracker-free positive mining ($e_+$):} A past causal frame $t_{\text{prev}} \le t - 5$ (prioritizing long gaps $t - t_{\text{prev}} \ge 25$) qualifies as a revisit only when at least $2$ rare patches ($\iota_i \ge 1.1$) form cycle-consistent mutual nearest neighbors (MNN) between $t$ and $t_{\text{prev}}$ at frozen cosine $\ge 0.85$, rejecting single-object cross-room lookalikes. When MNN revisits exist ($50\%$ query probability), supervision splits evenly between: (a) \emph{off-screen co-visited landmarks} from $t_{\text{prev}}$ ($\iota \ge 1.1$, stored in $\mathcal{M}^{(b)}_{t-1}$ at cosine $\ge 0.70$, currently out of view at $t$ with $\max_u e_u(t)^\top e_+ < 0.65$), inferred from full frame $t$; and (b) \emph{spatially and visually masked revisit anchors} (up to $2$ MNN landmarks $e_+$ from $t_{\text{prev}}$ with memory cosine $\ge 0.55$, masking out each matched cell's $3{\times}3$ grid neighborhood plus all frame-$t$ patches at cosine $\ge 0.70$ to $e_+$, requiring $\ge 12$ remaining context patches). Otherwise, a random spatial quadrant or half-plane ($24\text{--}48$ of $96$ cells) is masked before $\phi_\theta$, targeting hidden rare patches ($\iota_i \ge 1.0$) already stored in $\mathcal{M}^{(b)}_{t-1}$ (cosine $\ge 0.55$).
  \item \textbf{False-negative-free distractor pool ($\mathcal{N}_t$, $64$ negatives) \& salience scale anchor:} Each query contrasts $e_+$ against $48$ \emph{cross-stream negatives} sampled directly from the stored visual facets $V_{h,\ell}$ of the other $B - 1 = 3$ disjoint streams (falling back to their $\iota \ge 0.90$ patch bank prior to first birth---ensuring zero same-environment false negatives and $g_{\text{sim}}^{\text{comp}}(e_-) > 0$ on competitor bank $\mathcal{C}_{b,t}$ in \cref{prop:collapse}), paired with $16$ \emph{distant within-stream negatives} drawn from causal past frames $t' < t$ of stream $b$ satisfying $t - t' > 60$ and maximum all-pairs patch cosine $< 0.75$ with frame $t$ (excluding true revisits while contrasting against inactive same-stream registers). Finally, because $w_i \propto \sigma_i \iota_i$ is scale-invariant in $\sigma_i$, adding $0.05(\overline{\ln\sigma})^2$ over active window tokens centers mean log-salience near zero during BPTT, while checkpoint selection uses pure $\mathcal{L}_{\text{pred}}$.
\end{enumerate}

\subsection{Training-Free \texttt{PEBA-TF} $\rho$ Sensitivity \& $O(1)$ Memory / Latency Profiling}
Because training-free \texttt{PEBA-TF} matches raw frozen \emph{DINOv2} patch cosines directly ($k_i \equiv e_i$, $\sigma_i \equiv 1$, uncalibrated cosine spread), slightly stronger quadratic damping $\rho = 0.35$ suppresses off-boundary leakage better than $\rho = 0.30$ (used for learned $\phi_\theta$ across all experiments). Table~\ref{tab:peba_tf_rho} reports both operating points side by side on the development and held-out test splits ($\gamma_{\text{birth}} = 0.65, s_0 = 0.60, \lambda = 0.05$ fixed).

\begin{table}[!htb]
  \centering
  \caption{\textbf{Training-free \texttt{PEBA-TF} quadratic damping sensitivity ($\rho \in \{0.30, 0.35\}$).} Canonical $\rho = 0.35$ is reported uniformly in main-text \cref{tab:main_test16,tab:ablations,tab:generality}; $\rho = 0.30$ matches \texttt{PEBA}'s exact inner-loop constant.}
  \label{tab:peba_tf_rho}
  \vspace{2pt}
  \scriptsize
  \renewcommand{\arraystretch}{0.95}
  \setlength{\tabcolsep}{4.0pt}
  \begin{tabularx}{\textwidth}{@{}>{\raggedright\arraybackslash}X c ccc cccc@{}}
    \toprule
    & & \multicolumn{3}{c}{\textbf{ScanNet}} & \multicolumn{4}{c}{\textbf{HM3D Multi-Room (Room Polygons)}} \\
    \cmidrule(lr){3-5} \cmidrule(lr){6-9}
    \textbf{Split / Variant ($\gamma_{\text{birth}} = 0.65$)} & $\rho$ & \hdr{\textbf{Scene F1 /}\\\textbf{NMI$\uparrow$}} & \hdr{\textbf{Dorm.\ R@10}\\\textbf{($\ge$150f)$\uparrow$}} & \hdr{\textbf{Lookalike}\\\textbf{AUROC$\uparrow$}} & \hdr{\textbf{Scene F1 /}\\\textbf{NMI$\uparrow$}} & \hdr{\textbf{Dorm.\ R@10}\\\textbf{($\ge$150f)$\uparrow$}} & \hdr{\textbf{Lookalike}\\\textbf{AUROC$\uparrow$}} & \hdr{\textbf{Start Margin}\\\textbf{(Dup\%)$\uparrow$}} \\
    \midrule
    Dev --- \texttt{PEBA-TF} ($\rho = 0.30$) & 0.30 & 0.503 / 0.518 & \textbf{0.562} (\textbf{0.454}) & \textbf{0.512} & \textbf{0.447} / \textbf{0.424} & 0.278 (0.157) & 0.694 & $+0.022$ (50.0\%) \\
    Dev --- \texttt{PEBA-TF} (Canonical) & 0.35 & 0.503 / \textbf{0.532} & 0.532 (0.389) & 0.510 & 0.424 / 0.419 & \textbf{0.291} (\textbf{0.168}) & \textbf{0.700} & $\mathbf{+0.062}$ (62.5\%) \\
    \midrule
    Held-Out Test --- \texttt{PEBA-TF} ($\rho = 0.30$) & 0.30 & 0.543 / \textbf{0.558} & 0.620 (\textbf{0.417}) & \textbf{0.653} & \textbf{0.398} / \textbf{0.465} & 0.287 (0.193) & \textbf{0.688} & $\mathbf{+0.157}$ (62.5\%) \\
    Held-Out Test --- \texttt{PEBA-TF} (Canonical) & 0.35 & \textbf{0.549} / 0.541 & 0.620 (0.375) & 0.637 & 0.390 / 0.391 & \textbf{0.310} (\textbf{0.213}) & 0.663 & $+0.142$ (\textbf{50.0\%}) \\
    \bottomrule
  \end{tabularx}
\end{table}

\paragraph{Exact $O(1)$ Memory \& Runtime Profile.}
At inference ($B = 1$, \texttt{fp32}, $M_{\max} = 32, L = 64, d_k = 256, d_v = 1024, K_{\text{idf}} = 512$), \texttt{PEBA}'s exact persistent state size is independent of stream length $T$:
\begin{itemize}\setlength{\itemsep}{2pt}\setlength{\parskip}{0pt}\setlength{\topsep}{2pt}
  \item \textbf{Register Bank:} facet keys ($32{\times}64{\times}256{\times}4 = 2{,}097{,}152\text{ B}$), facet values ($32{\times}64{\times}1024{\times}4 = 8{,}388{,}608\text{ B}$), plus register/facet counts, validity masks, and utility scalars ($18{,}592\text{ B}$) $\implies$ \textbf{$10{,}504{,}352\text{ B}$ ($10.50\text{ MB}$ / $10.02\text{ MiB}$)}.
  \item \textbf{Causal Online IDF Sketch:} prototype vectors ($512{\times}1024{\times}4 = 2{,}097{,}152\text{ B}$) plus cumulative counts ($2{,}048\text{ B}$) $\implies$ \textbf{$2{,}099{,}200\text{ B}$ ($2.10\text{ MB}$ / $2.00\text{ MiB}$)}.
  \item \textbf{Total Persistent State:} \textbf{$12{,}603{,}552\text{ B}$ ($12.60\text{ MB}$ / $12.02\text{ MiB}$)}.
\end{itemize}
\noindent On a single GPU with the TorchScript-compiled relaxation kernel and greedy facet selector, the pure memory step takes ${\sim}1.3\text{ ms/frame}$ (gradient-free online); end-to-end single-frame Python adapter evaluation takes $6.9\text{--}7.7\text{ ms/f}$ on the held-out test split ($2\times$ faster than CPU \texttt{PEBA-TF}, $12.4\text{--}17.8\text{ ms/f}$). In \emph{StreamVGGT} Track~B (\cref{tab:downstream}B), the $1.15\text{ GB}$ active KV window ($B_{\text{kv}} = 12$, \texttt{bf16}) draws from an $O(1)$ pool of $\le 3$ anchor frames/register (mean $30.8\text{--}52.9$ stored frames, $4.00\text{ GB}$ macro on the held-out test split) vs.\ unbounded $O(T)$ storage ($11.54\text{ GB}$ at stride~$4$; $> 49\text{ GB}$ out-of-memory around $450$ unstrided frames).

%% file: sections/appendix/app_d_splits_metrics.tex
\section{Zero-Leakage Split Verification \& Three-Tier Metric Mathematical Definitions}
\label{app:metrics}
\renewcommand{\thetable}{\Alph{section}.\arabic{table}}
\setcounter{table}{0}

\subsection{Zero-Leakage Splits \& Disjointness Verification}
Table~\ref{tab:splits} summarizes every dataset split used in this study. Automated checks verify strictly empty intersections across physical \emph{HM3D} houses ($24 \cap 8 = \emptyset$, $24 \cap 4 = \emptyset$, $8 \cap 4 = \emptyset$) and physical \emph{ScanNet} spaces ($8 \cap 8 = \emptyset$ across the development and held-out test splits, with zero physical-space rescan collisions or validation/test overlap inside the $1{,}201$-scan \emph{ScanNet} scaling corpus). All training caches store only frame indices, dense $8\times 12$ patch embeddings, global frame \texttt{CLS} vectors, and spatial grid dimensions---without segmentation masks, tracker IDs, depth, camera pose, or 3D annotations.

\begin{table}[h]
  \centering
  \caption{\textbf{Dataset splits, sensor/GT provenance, and verified disjointness.} The held-out test split was evaluated once for the single locked \texttt{PEBA} checkpoint selected by self-supervised training InfoNCE loss.}
  \label{tab:splits}
  \vspace{2pt}
  \scriptsize
  \setlength{\tabcolsep}{4.6pt}
  \begin{tabularx}{\textwidth}{@{}l l c l >{\raggedright\arraybackslash}X@{}}
    \toprule
    \textbf{Split / Benchmark} & \textbf{Source Dataset} & \textbf{Traj / Spaces} & \textbf{Role} & \textbf{Disjointness \& GT Provenance} \\
    \midrule
    Primary Train ($72$) & \emph{HM3D}~\citep{ramakrishnan2021hm3d} & 72 / 24 houses & SSL training & Pure RGB $8{\times}12$ patches ($500\text{f}$/traj); $0$ overlap w/ Dev or Held-Out Test \\
    Development (\emph{ScanNet}) & \emph{ScanNet}~\citep{dai2017scannet} & 8 / 8 spaces & Ablations / Dev & \texttt{0011, 0015, 0019, 0025, 0050, 0064, 0084, 0088}; $2.2\text{ m}$ mesh zones; $308$ queries \\
    Development (\emph{HM3D}) & \emph{HM3D} Multi-Room & 8 / 8 houses & Ablations / Dev & \texttt{00803, 00813, 00820, 00824, 00831, 00847, 00853, 00876}; 3D room polygons; $997$ queries \\
    Held-Out Test (\emph{ScanNet}) & \emph{ScanNet} & 8 / 8 spaces & Held-out Test & \texttt{0030, 0046, 0063, 0077, 0144, 0169, 0187, 0196}; $2.2\text{ m}$ mesh zones; $171$ queries \\
    Held-Out Test (\emph{HM3D}) & \emph{HM3D} Multi-Room & 8 / 4 houses & Held-out Test & \texttt{00839, 00869, 00880, 00894} ($2$ tours/house); 3D room polygons; $987$ queries \\
    \emph{ScanNet++} Val & \emph{ScanNet++ v2}~\citep{yeshwanth2023scannetpp} & 49 / 49 scenes & Cross-sensor ZS & $35{,}507\text{f}$ @ $5\text{ fps}$; laser-scan 3D GT ($1.64\text{ cm}$ med.\ err.); $18{,}708$ queries\textsuperscript{\dag} \\
    \emph{ScanNet-1201} & \emph{ScanNet} Train & 72 / 565 / 1,201 & Scaling (Table~\ref{tab:app_f5}D) & Space-disjoint ($0$ rescan collisions, $0$ validation/test overlap); $+72$ \emph{HM3D} = $1{,}273$ \\
    \emph{EPIC-KITCHENS} Mini & \emph{EPIC-100}~\citep{damen2022rescaling} & 5 videos & OOD Egocentric & $4{,}157\text{f}$ @ $30\text{ fps}$; SIFT-RANSAC workstations, hand-masked fixtures; $1{,}446$ queries \\
    \emph{KITTI Odometry} & \emph{KITTI}~\citep{geiger2012kitti} & 5 seqs & OOD Driving & \texttt{Seq 00, 02, 05, 06, 07}; $2{,}835\text{f}$ @ $2\text{ Hz}$; $30\text{ m}$ GPS zones, 3D SIFT; $262$ queries \\
    \bottomrule
  \end{tabularx}
  \vspace{1pt}
  {\scriptsize \raggedright \textsuperscript{\dag}Official validation split excluding scene \texttt{d755b3d9d8} due to invalid \texttt{SE(3)} camera poses in $89\%$ of raw frames.\par}
\end{table}

\paragraph{Dense $8\times 12$ Patch-Resolution Choice.}
Prior to training, a read-only development-split audit compared $6\times 8$ ($48$), $8\times 12$ ($96$), and $11\times 15$ ($165$) grids pooled from \emph{DINOv2} ViT-L/14's native $34\times 45$ feature map ($476\times 630$ input). Whereas $6\times 8$ retains only $0.6\%$ (\emph{ScanNet}) and $0.2\%$ (\emph{HM3D}) of small-to-medium foreground objects at $\ge 50\%$ cell purity, $8\times 12$ boosts small-landmark survival $21\times\text{--}27\times$ ($12.8\%$ / $5.4\%$; overall foreground purity $61.4\%$ / $33.0\%$) and lifts rarity-filtered long-gap ($\ge 50\text{f}$) cycle-consistent mutual nearest-neighbor (MNN) same-zone precision from $84.4\%$ to $86.8\%$ ($n = 9{,}936$). At the same time, $8\times 12$ outperforms $11\times 15$ on training-free \emph{Dormant R@10} ($0.289$ vs.\ $0.272$) and \emph{Scene F1} ($0.493$ vs.\ $0.441$) at $2.8\times$ lower quadratic attention cost ($96^2$ vs.\ $165^2$). Because ubiquitous structural surfaces (\emph{walls, floors, and ceilings}) still occupy $45.4\%$ (\emph{ScanNet}) to $59.7\%$ (\emph{HM3D}) of $8\times 12$ cells, \texttt{PEBA} pairs online rarity with the learned foreground salience gate $\sigma_i$.

\subsection{Three-Tier Metric Provenance \& Exact Mathematical Definitions}
To avoid conflating newly formalized streaming-memory diagnostics with established community benchmarks, Table~\ref{tab:metric_prov} classifies every metric reported in this paper into three explicit provenance tiers.

\begin{table}[h]
  \centering
  \caption{\textbf{Three-tier provenance of all evaluation metrics.} Intrinsic probes (\cref{sec:exp_main,sec:exp_ablations,sec:exp_generality}) are paired with unmodified extrinsic community benchmarks (\cref{sec:exp_downstream}).}
  \label{tab:metric_prov}
  \vspace{2pt}
  \scriptsize
  \setlength{\tabcolsep}{5pt}
  \begin{tabularx}{\textwidth}{@{}l >{\raggedright\arraybackslash}X >{\raggedright\arraybackslash}X@{}}
    \toprule
    \textbf{Provenance Tier} & \textbf{Metrics} & \textbf{Notes / Ground-Truth Construction} \\
    \midrule
    \textbf{Tier 1: Canonical Community Metrics} & \texttt{IDF1}~\citep{ristani2016performance}, \texttt{HOTA}/\texttt{AssA}/\texttt{AssP}~\citep{luiten2021hota}, \texttt{IDSW}~\citep{bernardin2008evaluating}, VOS $\mathcal{J}$~\citep{ponttuset2017davis}; \texttt{ATE}~\citep{sturm2012benchmark}, \texttt{Chamfer}, \texttt{Loop Drift} & Unmodified downstream evaluations on off-the-shelf \emph{SAM 2.1} (Track~A) and \emph{StreamVGGT} (Track~B, using odometry-scale Kabsch alignment to prevent symmetric round-trip \texttt{Sim(3)} collapse). \\
    \textbf{Tier 2: Standard Estimators on 3D Revisit Probes} & \emph{Scene F1 / NMI} (Hungarian argmax F1, NMI), \emph{Dormant R@10} ($\ge 150\text{f}$), \emph{Lookalike AUROC} (Mann--Whitney ROC-AUC) & Standard clustering/IR/ROC estimators applied to zero-leakage 3D revisit protocols: Habitat 3D polygons (full-room and local-subregion), $30\text{ m}$ GPS cells (\emph{KITTI}), SIFT-RANSAC workstations (\emph{EPIC}), and $2.2\text{ m}$ complete-linkage 3D mesh-entity zones (\emph{ScanNet}/\emph{ScanNet++}). \\
    \textbf{Tier 3: Anti-Gaming \& Transfer Diagnostics} & \emph{Revisit Margin} ($\text{RCos} - \text{GapCos}$), \emph{Duplicate Birth Rate} (\texttt{Dup\%}), \emph{Boundary Lift} (\texttt{BndLift}), \emph{Sequential-Only F1}, \emph{Broken-ID} (\texttt{BrkID}) \& \emph{100\%-Shatter R@10} & Proposed specifically because 1-to-1 \emph{Scene F1} alone cannot distinguish genuine revisit binding from memoryless clock slicing (\emph{Temporal Chunking}) or always-on registers. \\
    \bottomrule
  \end{tabularx}
\end{table}

\paragraph{Exact Mathematical Formulas.}
Let $Q \in [0,1]^{T \times M_{\text{fin}}}$ record the causal post-step activations $q_t$ padded with zeros to the final register count $M_{\text{fin}}$, and let $Y \in \{0,1\}^{T_v \times R}$ denote the active ground-truth region indicators on valid frames (frames with at least $50\%$ valid-label patch coverage; active region threshold $\ge 0.25$ on \emph{ScanNet} and official 3D polygon membership on \emph{HM3D}).
\begin{enumerate}
  \item \textbf{Scale-Invariant Hard \emph{Scene F1} \& \emph{NMI}.} For each valid frame $t$ with $\max_g Q_{t,g} > 0$, set $Q^{\text{hard}}_{t, g^*(t)} = 1$ at $g^*(t) = \arg\max_g Q_{t,g}$ and $0$ elsewhere. Pairwise region--register overlap F1 and optimal 1-to-1 Hungarian bipartite matching $\sigma^*$ define
  \[
    F^{\text{mat}}_{r,g} = \frac{2\sum_{t} Y_{t,r}\, Q^{\text{hard}}_{t,g}}{\sum_{t} Y_{t,r} + \sum_{t} Q^{\text{hard}}_{t,g}}, \qquad
    \text{Scene F1} = \frac{1}{R}\sum_{r=1}^{R} F^{\text{mat}}_{r,\, \sigma^*(r)}.
  \]
  \emph{NMI} computes the standard normalized mutual information between $g^*(t)$ and the primary active region $\arg\max_r Y_{t,r}$.
  \item \textbf{Zero-Revisit Sequential Control (\emph{Sequential-Only F1}).} Constructs a strictly monotonic indicator matrix $Q^{\text{seq}}$ incrementing the active column by $+1$ on each of the method's \emph{own} birth frames $t$ (with zero revisit reactivation), then scores \emph{Scene F1} identically. True revisit memory should match or exceed \emph{Sequential-Only F1}.
  \item \textbf{Pre-Inference Target-Box Masking ($0.5$-Cell Margin) \& Pessimistic-Tie \emph{Dormant R@10}.} At causal frame $t$, let $\mathcal{D}_t = \{j : t - t_{\text{last}}(j) \ge 15\}$ denote the dormant foreground object bank ($|\mathcal{D}_t| \ge 10$ required, where $t_{\text{last}}(j)$ is object $j$'s last visible frame). For each returning object $g^* \in \mathcal{D}_t$ visible at $t$ with normalized 2D bounding box $(x_0, y_0, x_1, y_1) \in [0,1]^2$, \emph{before} updating memory at $t$ we exclude every cell $(r, c)$ of the $G_h \times G_w$ ($8\times 12$) grid overlapping the box expanded by a $0.5$-cell margin on each side:
  \begin{equation}
    \frac{c + 1}{G_w} > x_0 - \frac{0.5}{G_w} \;\;\wedge\;\; \frac{c}{G_w} < x_1 + \frac{0.5}{G_w} \;\;\wedge\;\;
    \frac{r + 1}{G_h} > y_0 - \frac{0.5}{G_h} \;\;\wedge\;\; \frac{r}{G_h} < y_1 + \frac{0.5}{G_h}.
    \label{eq:app_bbox_mask}
  \end{equation}
  Memory activations $q_t^{\text{mask}}$ are inferred strictly from the unmasked surrounding context tokens. Readout~\eqref{eq:readout} then scores every dormant candidate's causal visual prototype ($0.80/0.20$ exponential moving average of past appearances), and candidate ranks use \textbf{pessimistic tie-breaking}:
  \begin{equation}
    \begin{aligned}
      \operatorname{rank}(g^*)
      &= \big|\{c \in \mathcal{D}_t : s(c) > s(g^*)\}\big| + \max\!\big(1, \big|\{c \in \mathcal{D}_t : s(c) = s(g^*)\}\big|\big) \\
      &= 1 + \big|\{c \in \mathcal{D}_t \setminus \{g^*\} : s(c) \ge s(g^*)\}\big|,
    \end{aligned}
    \label{eq:app_pess_rank}
  \end{equation}
  so constant or zero scores cannot inflate Recall@10. The $\ge 150\text{f}$ slice restricts to long-gap queries satisfying $t - t_{\text{last}}(g^*) \ge 150$.
  \item \textbf{Interval-Disjoint Cross-Visit \emph{Lookalike AUROC}.} Each non-structural physical object instance $g$ is split into contiguous visit episodes separated by gaps $> 15$ frames, and episode $a$ on frames $[s_a, e_a]$ is represented by its $\ell_2$-normalized mean activation profile $\bar{q}_a = \operatorname{norm}\!\big(\frac{1}{|a|}\sum_{t \in a} q_t\big)$. Across pairs of \emph{distinct} physical instances ($g_a \ne g_b$) of the same semantic category (e.g., two different chairs or beds) separated by $\max(s_a - e_b, s_b - e_a) \ge \Delta_{\min}$ frames ($\Delta_{\min} = 100$ on \emph{ScanNet}/\emph{EPIC}; $\Delta_{\min} = 180$ on \emph{HM3D}/\emph{KITTI}), \emph{Lookalike AUROC} is the Mann--Whitney ROC-AUC separating same-zone from cross-zone pairs via $\bar{q}_a^\top \bar{q}_b$. Memoryless \emph{Temporal Chunking} scores exactly $0.500$ chance on every split.
  \item \textbf{Revisit Margin, Duplicate Birth Rate (\texttt{Dup\%}), \& Boundary Lift (\texttt{BndLift}).} For each region revisit pair $(V_1, V_2)$ separated by an absence gap $G$ of intervening frames where region $r$'s ground-truth visibility fraction falls below $0.10$, let $m_1, m_2, m_G$ be the mean activation vectors over $V_1, V_2, G$, with dominant registers $g_1 = \arg\max_g m_{1,g}$ and $g_2 = \arg\max_g m_{2,g}$. Then
  \[
    \text{RCos} = \frac{m_1^\top m_2}{\|m_1\|_2 \|m_2\|_2}, \qquad
    \text{GapCos} = \frac{m_1^\top m_G}{\|m_1\|_2 \|m_G\|_2}, \qquad
    \text{Revisit Margin} = \text{RCos} - \text{GapCos}.
  \]
  Letting $\mathcal{B}(V_2)$ denote the registers spawned during $V_2$, $\text{Dup} = \mathbb{I}[g_2 \in \mathcal{B}(V_2) \land g_2 \ne g_1]$ flags episodes where Visit~2 spawns a new dominant register instead of reactivating Visit~1's. \emph{Boundary Lift} (\texttt{BndLift} $= \text{BndM} - \text{NonBndM}$) subtracts the multi-activation rate ($\ge 2$ registers with $q_{t,g} \ge 0.20$) on single-region frames (\texttt{NonBndM}) from that on multi-region boundary frames (\texttt{BndM}).
  \item \textbf{Broken-ID (\texttt{BrkID}) \& \texttt{100\%}-Shatter Recall (Table~\ref{tab:app_mask_transfer}).} On auto-generated \emph{SAM} entity-mask streams, \texttt{BrkID} replaces all query-frame tracker IDs with fresh unseen integers before inference (mirroring real-world revisit ID fragmentation, collapsing ID-keyed co-visibility tables to $0.000$), while \texttt{100\%}-Shatter replaces every tracker ID on \emph{every} frame with a unique integer from $t = 0$ onward (forcing strictly content-addressed retrieval).
\end{enumerate}

\subsection{Baseline \& Ablation Control Implementations}
\label{app:baselines}
All intrinsic baselines and trained ablation controls operate on the identical causal $8\times 12$ frozen patch streams (and identical pre-inference target-box masking on \emph{Dormant R@10}) without depth, pose, or segmentation labels:
\begin{itemize}\setlength{\itemsep}{2pt}\setlength{\parskip}{0pt}
  \item \textbf{Flat Modern Hopfield~\citep{ramsauer2021hopfield} (parameter-free; \cref{tab:main_test16,tab:generality}, Tables~\ref{tab:seed_variance}, \ref{tab:app_mask_transfer}--\ref{tab:app_dev16}):} Continuous Modern Hopfield associative retrieval over the flat bank of dormant prototypes $\{p_c\}_{c \in \mathcal{D}_t}$ using the \emph{identical} inverse temperature $\beta = 12.0$ as \texttt{PEBA}. Given query frame $t$'s unmasked visible frozen patches $\{e_i\}_{i \in \mathcal{V}_t}$, each dormant candidate is scored by softmax-weighted cosine pooling,
  \[
    s_{\text{Hop}}(c) = \sum_{i \in \mathcal{V}_t} \alpha_{c,i}\,(p_c^\top e_i), \qquad
    \alpha_{c,i} = \frac{\exp(\beta\, p_c^\top e_i)}{\sum_{j \in \mathcal{V}_t} \exp(\beta\, p_c^\top e_j)},
  \]
  without scene-level grouping or multi-register explaining-away (\emph{Lookalike AUROC} uses direct frozen prototype cosine similarity).
  \item \textbf{Global Recency \& Global Popularity (parameter-free; \cref{tab:main_test16}, Table~\ref{tab:app_dev16}):} Flat non-associative heuristics ranking dormant candidates $c \in \mathcal{D}_t$ strictly by most recent observation step $t_{\text{last}}(c)$ or cumulative causal observation count, respectively.
  \item \textbf{Temporal Chunking ($W = 70$) \& Dynamic Slot Patches ($L = 1$, parameter-free; \cref{tab:main_test16}, Tables~\ref{tab:app_mask_transfer}--\ref{tab:app_dev16}):} \emph{Temporal Chunking} partitions the stream chronologically by spawning a new active index every $W = 70$ frames without associative revisit reactivation. \emph{Dynamic Slot Patches} implements online threshold-birth single-vector spherical clustering (a streaming DP-means~\citep{kulis2012revisiting} / leader--follower analogue without multi-facet value readout): a new slot is initialized from the normalized frame mean patch whenever mean best patch-to-slot cosine falls below $0.58$ ($\ge 3$ patches), existing slots activate above cosine floor $0.50$, and nearest-neighbor matched slots update via spherical moving average ($\eta = 0.15$). Tables~\ref{tab:app_mask_transfer} and \ref{tab:app_dev16} additionally report online spherical $K$-means over frame \texttt{CLS} tokens and tracker-ID-keyed co-visibility tables/graphs.
  \item \textbf{Trained Flat KV / Hopfield ($2{,}048$ slots) \& Competitive Simplex Slots ($K = 12, \Delta^{11}$; \cref{tab:ablations}A-a,b, Table~\ref{tab:app_abl17}):} Both neural controls share the identical $\phi_\theta$ adapter architecture ($1.40\text{M}$ parameters), $72$-stream \emph{HM3D} training split, $W = 32$ BPTT window, and cross-stream $\mathcal{L}_{\text{pred}}$ budget as matched \texttt{PEBA} ($\sigma_i \equiv 1, s_0^{\text{null}} = 0.56$). \emph{Flat KV / Hopfield} replaces modular registers with a flat $2{,}048$-slot key--value cache (matching \texttt{PEBA}'s $M_{\max} \times L = 32 \times 64 = 2{,}048$ total facets) queried via Hopfield attention $\alpha = \operatorname{softmax}(\beta K_{\text{pool}} \bar{k}_t)$ over the weighted frame key $\bar{k}_t = \operatorname{norm}(\sum_i w_i k_i)$. \emph{Competitive Simplex Slots} replaces $[0, 1]^M$ Noisy-OR relaxation and surprise birth with $K = 12$ fixed multi-facet slots ($L = 64$) competing on the simplex $q_t = \operatorname{softmax}(\beta_{\text{comp}} s_t w_t) \in \Delta^{11}$ over slot-to-patch similarity matrix $s_t \in \mathbb{R}^{K \times N}$ and patch weights $w_t \in \Delta^{N - 1}$ ($\beta_{\text{comp}} = 8.0$).
  \item \textbf{Downstream Foundation-Model Memory Gates (\cref{tab:downstream}):} In Track~A (\emph{SAM 2.1}), \emph{FIFO-10} retains only the $10$ most recent conditioning frames, while \emph{Flat DINOv2 \texttt{CLS} / Patch Gates} replace \texttt{PEBA} register gating with direct frame-\texttt{CLS} ($\tau = 0.65$) or max-patch ($\tau = 0.75$) cosine gating calibrated to match active-object pool size. In Track~B (\emph{StreamVGGT}, $B_{\text{kv}} = 12$), \emph{Sliding Window} retains frame~$0$ plus $11$ recent frames ($O(1)$), \emph{Uniform Subsampled} maintains $12$ evenly spaced frames online via min-span eviction ($O(1)$), and \emph{Flat Visual Top-$K$} retrieves top \emph{DINOv2}-\texttt{CLS} matches from an unbounded $O(T)$ keyframe pool.
\end{itemize}

%% file: sections/appendix/app_e_synthetic.tex
\section{Synthetic Overlapping-Scene Stream Specification \& Extended Verification}
\label{app:synthetic}
\renewcommand{\thetable}{\Alph{section}.\arabic{table}}
\setcounter{table}{0}

To verify Propositions~\ref{prop:convergence}--\ref{prop:antisoup} (\cref{fig:theory}) under exact analytical ground truth free of monocular visual confounders, we construct a controlled non-stationary multi-landmark token stream with $100\%$ shattered tracker IDs (strictly content-addressed).

\paragraph{Generative World Model.}
A synthetic world has $R$ latent scenes ($R = 6$ by default; $R \in \{4, 6, 8\}$ in Exp.~3), $K = 8$ distinct landmarks per scene, $U = 3$ ubiquitous background tokens (modeling background surfaces appearing independently in $85\%$ of frames across \emph{all} scenes), value dimension $d_v = 128$, and key dimension $d_k = 64$.
\begin{itemize}
  \item \emph{Values:} Sample $RK + U$ mutually orthonormal vectors via QR factorization of an i.i.d.\ Gaussian matrix, partitioned into landmark values $\{e_{r,k}\}_{r,k}$ and background values $\{e^{\text{bg}}_u\}_u$.
  \item \emph{Contextual keys with exact diameter $\delta_k$:} Sample $R + K + U$ mutually orthonormal vectors into scene centers $\{c_r\}_{r=1}^R$, shared offset directions $\{o_k\}_{k=1}^K$, and background keys $\{k^{\text{bg}}_u\}_{u=1}^U$. For each scene $r$, form signed-permuted offsets $u_{r,k} = \xi_{r,k} o_{\pi_r(k)}$ ($\xi_{r,k} \in \{\pm 1\}$, scene permutation $\pi_r$) inside the orthogonal complement of $\{c_r\}$. Given alignment parameter $\alpha_{\text{align}} \in [0,1]$, set
  \begin{equation}
    k_{r,k}(\alpha_{\text{align}}) = \sqrt{\alpha_{\text{align}}}\, c_r + \sqrt{1 - \alpha_{\text{align}}}\, u_{r,k}.
    \label{eq:app_synth_key}
  \end{equation}
  By orthonormality, $\|k_{r,k}\|_2 = 1$ and the exact intra-scene pairwise key diameter is $\delta_k = \|k_{r,i} - k_{r,j}\|_2 = \sqrt{2(1 - \alpha_{\text{align}})}$ ($i \ne j$), sweeping continuously from unaligned orthogonal keys ($\alpha_{\text{align}} = 0, \delta_k = \sqrt{2}$) to exact contextual collapse ($\alpha_{\text{align}} = 1, \delta_k = 0$).
\end{itemize}

\paragraph{Non-Stationary Round-Trip Stream Schedule.}
Each trajectory traverses scenes $0 \to 1 \to \dots \to R-1$ sequentially ($18$-frame interior segments separated by $4$-frame boundary transitions mixing adjacent scenes), executes a $14$-frame mid-stream revisit to scene~$0$ upon reaching $\lfloor R/2 \rfloor$ (flanked by $4$-frame transitions), and then returns along $R-2 \to \dots \to 0$ ($16$ frames per interior segment, creating long-horizon revisits after $\ge 120$-frame absences). Interior frames draw $5$ landmarks uniformly without replacement from the active scene, boundary frames draw $3$ landmarks ($4$ in Exp.~2) from \emph{each} co-visible scene, background tokens appear independently with probability $0.85$, and zero-mean isotropic Gaussian jitter ($\sigma_v$ on values, $0.5\sigma_v$ on keys) is added before unit renormalization.

\paragraph{Synthetic Register Dynamics \& Four Verification Protocols.}
All four experiments run \texttt{PEBA}'s online IDF rarity sketch ($K_{\text{idf}} = 256$, merge cosine $0.75$), key-resonance matching ($\beta = 12$, $s_0 = 0.50$ vs.\ $0.60$ on real video, $\alpha_p = 0.50$), Gauss--Seidel relaxation ($\lambda = 0.05, \rho = 0.30, K_{\text{relax}} = 8$), surprise-gated birth ($\gamma_{\text{birth}} = 0.65$), and \emph{ungated} spherical mode allocation ($\tau_{\text{new}} = 0.75, L = 16, M_{\max} = 32$) to test Proposition~\ref{prop:antisoup} directly without $s_{\text{cons}} = 0.65$ Hopfield basin masking (\cref{rem:crack_t2}). In Exp.~2, interior frames inject one cross-scene lookalike token ($\sigma_v = 0.065$, lookalike jitter $0.075$) to induce realistic off-boundary leakage ($\Delta_{\text{leak}} = 0.081$) alongside boundary secondary support ($\Delta_{\text{bnd}} = 0.168$) and dominant support ($R_{\text{dom}} = 0.594$); Exp.~3 averages over $3$ world seeds ($\{11, 22, 33\}$); and Exp.~4 averages over $3$ seeds ($\{7, 17, 27\}$) across $40$ consolidation updates ($\eta = 0.20$) while holding facet keys maximally separated at $K_{g,\ell} = k_\ell$ (giving key-routed writes their most favorable regime). Table~\ref{tab:synth_results} records the verified outcomes.

\begin{table}[h]
  \centering
  \caption{\textbf{Quantitative verification of Propositions~\ref{prop:convergence}--\ref{prop:antisoup}} on the controlled non-stationary stream (\cref{fig:theory}).}
  \label{tab:synth_results}
  \vspace{2pt}
  \scriptsize
  \setlength{\tabcolsep}{5pt}
  \begin{tabularx}{\textwidth}{@{}l >{\raggedright\arraybackslash}p{4.6cm} >{\raggedright\arraybackslash}X@{}}
    \toprule
    \textbf{Exp.} & \textbf{Protocol / Sweep Parameters} & \textbf{Exact Verified Outcome} \\
    \midrule
    \textbf{1} (\cref{prop:convergence}) & $R{=}6, \alpha_{\text{align}}{=}0.80, \sigma_v{=}0.07$; $227$ frames ($91$ multi-active), $2{,}270$ sweeps vs.\ $25$-sweep $F(q^*)$ & \textbf{0 / 2,270 violations} of~\eqref{eq:app_descent} (min excess $-2.50{\times}10^{-16}$). Mean gap drops $0.494 \to 7.99{\times}10^{-4}$ ($k{=}1$) $\to 3.04{\times}10^{-5}$ ($k{=}3$) $\to \mathbf{1.60{\times}10^{-6}}$ ($k{=}5$; max $1.30{\times}10^{-4}$; overlap mean $3.98{\times}10^{-6}$). \\
    \textbf{2} (\cref{prop:phase}) & $12{\times}15$ grid $\lambda \in [0.01, 0.23]$, $\rho \in [0.06, 0.50]$, active thr.\ $0.25$; vs.\ Simplex ($\beta_{\text{s}}{=}8$) & At $\lambda{=}0.05$, raising $\rho: 0.12 \to 0.30$ lowers false interior multi-activation (\texttt{NonBndM}) $0.338 \to 0.269$ while keeping boundary lift (\texttt{BndLift}) $= +0.416$. On unseen novelty: \texttt{PEBA} mass $\mathbf{0.000}$ vs.\ Simplex $1.000$; boundary $2$nd activation: \texttt{PEBA} $\mathbf{0.346}$ vs.\ Simplex $0.185$. \\
    \textbf{3} (\cref{prop:birth}) & $R \in \{4, 6, 8\}$, $\alpha_{\text{align}}{=}0.85, \sigma_v{=}0.05$; $19$ values $\gamma_{\text{birth}} \in [0.20, 0.92]$ & Exact recovery $M_{\text{act}} \equiv R$ ($\text{std} = 0.0$) across wide plateaus: $\gamma_{\text{birth}} \in [0.48, 0.92]$ ($R{=}4$), $[0.44, 0.84]$ ($R{=}6$, Scene F1 $= 1.000$), and $[0.44, 0.92]$ ($R{=}8$), all centered on default $\gamma_{\text{birth}} = 0.65$ (Scene F1 $\ge 0.953$). \\
    \textbf{4} (\cref{prop:antisoup}) & $K{=}8, L{=}16, U{=}0, 1/\sqrt{K}{=}0.354$; $25$ values $\delta_k \in [0, \sqrt{2}]$; $\beta_{\text{val}}{=}12$, $\beta_{\text{key}} \in \{4, 12\}$ & Value-anchored: $\mathbf{1.0000}$ for all $\delta_k$ (above $12/13 = 0.9231$). Single-slot ($L{=}1$): $0.3536$ ($0\%$ above $s_0{=}0.50$). Key-routed ($\beta{=}4$): $0.9988$ ($\delta_k{=}\sqrt{2}$) $\to \mathbf{0.3537}$ ($\delta_k{=}0$); ($\beta{=}12$): $1.0000 \to \mathbf{0.3537}$, strictly below $e^{2\beta\delta_k}/\sqrt{K}$. \\
    \bottomrule
  \end{tabularx}
\end{table}

%% file: sections/appendix/app_f_ext_tables.tex
\section{Extended Qualitative Rollouts, Experimental Tables \& Supplementary Analyses}
\label{app:ext_results}
\renewcommand{\thetable}{\Alph{section}.\arabic{table}}
\renewcommand{\theHtable}{\Alph{section}.\arabic{table}}
\setcounter{table}{0}
\renewcommand{\thefigure}{\Alph{section}.\arabic{figure}}
\renewcommand{\theHfigure}{\Alph{section}.\arabic{figure}}
\setcounter{figure}{0}

\begin{figure}[p]
  \centering
  \includegraphics[width=\textwidth]{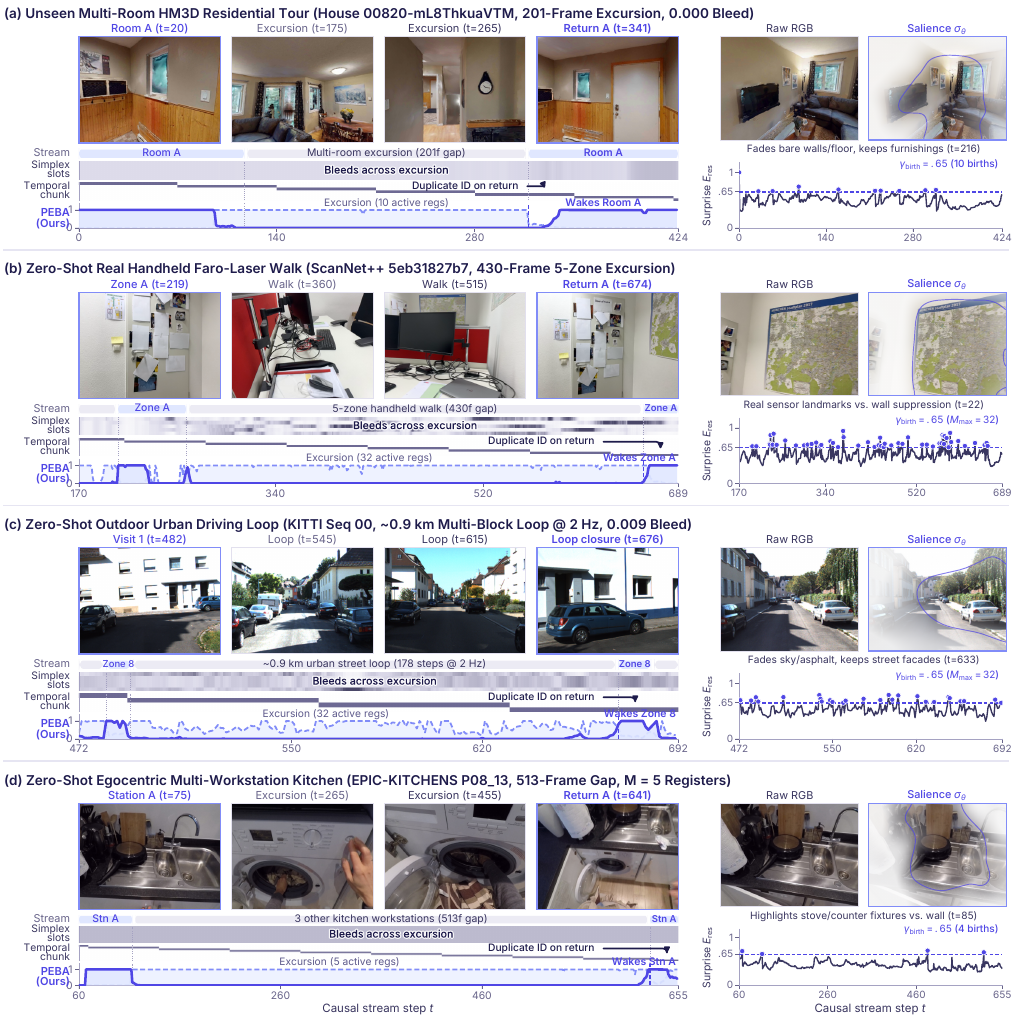}
  \vspace{-3pt}
  \caption{\textbf{Extended multi-domain qualitative rollouts of locked \texttt{PEBA} (no retuning; monocular RGB alone) across unseen indoor, real handheld, outdoor driving, and egocentric streams.} Left panels follow \cref{fig:teaser}'s layout (four revisit RGB keyframes, ground-truth zone ribbon, $K{=}12$ competitive simplex slots, $W{=}70$ temporal chunking, and \texttt{PEBA}'s non-exclusive $[0,1]$ target-zone vs.\ excursion activations); right panels show learned foreground salience $\sigma_i$ (white-veil fade with $0.52$ iso-contour) above causal surprise $E_{\text{res}}(q_t)$ and $\gamma_{\text{birth}}{=}0.65$ births. \textbf{(a)} Unseen \emph{HM3D} tour (\texttt{00820}, distinct from \texttt{00880} in \cref{fig:teaser,fig:rollout}): \texttt{PEBA} holds $0.83$ mean activation on Visit~1, sleeps at $0.000$ across a $201$-frame excursion, wakes Room~A at $0.82$ from a side return angle, and fades bare walls and floors. \textbf{(b)} Zero-shot handheld iPhone walk (\emph{ScanNet++} \texttt{5eb31827b7}): sleeps Zone~A ($0.008$) across a $430$-frame, $5$-zone excursion within $M_{\max}{=}32$ and wakes at $1.00$ from an oblique return angle while fading blank drywall. \textbf{(c)} Zero-shot urban driving loop (\emph{KITTI} \texttt{Seq 00}, ${\sim}0.9\text{ km}$ @ $2\text{ Hz}$): holds $0.009$ dormancy across $178$ street steps and wakes Zone~8 ($0.90$ mean, $1.00$ peak) across a $33^\circ / 13\text{ m}$ corner turn ($t{=}482$ vs.\ $t{=}676$) while fading sky and asphalt. \textbf{(d)} Zero-shot egocentric kitchen (\emph{EPIC-KITCHENS} \texttt{P08\_13}): self-organizes into $M{=}5$ workstation registers, sleeps Station~A ($0.001$) across a $513$-frame, $3$-station tour, and wakes at $1.00$ despite pitch/yaw shift and an opened cabinet ($t{=}75$ vs.\ $t{=}641$) while highlighting stove and counter fixtures.}
  \label{fig:app_strips}
\end{figure}

This appendix presents extended four-domain qualitative rollouts from the locked \texttt{PEBA} checkpoint (Figure~\ref{fig:app_strips}), followed by the complete quantitative tables supporting \cref{sec:experiments}. Specifically, we report zero-shot token-granularity transfer to auto-generated \emph{SAM} entity-mask streams (Table~\ref{tab:app_mask_transfer}), cross-sensor zero-shot evaluation across $49$ \emph{ScanNet++ v2} scenes (Table~\ref{tab:app_scannetpp}), the full development and held-out test benchmark (Table~\ref{tab:app_dev16}), the complete $18$-row self-supervised ablation matrix (Table~\ref{tab:app_abl17}), downstream VOS, \emph{StreamVGGT}, five-backbone cosine-cone, and \emph{ScanNet-1201} scaling analyses (Table~\ref{tab:app_f5}), and inference-time explaining-away diagnostics (Table~\ref{tab:app_indep}).

\begin{table}[h]
  \centering
  \vspace{-2pt}
  \caption{\textbf{Zero-shot token-granularity transfer to auto-generated \emph{SAM} entity-mask streams} ($V_t \approx 15\text{--}35$ variable-count mask-pooled \emph{DINOv2} tokens/frame; development split). \texttt{BrkID} shatters query-frame tracker IDs (mirroring real-world $52\%\text{--}59\%$ revisit ID breaks, where ID-indexed co-visibility tables collapse to $0.000$); \texttt{100\%-Sh.} shatters all tracker IDs on every frame from $t = 0$.}
  \label{tab:app_mask_transfer}
  \vspace{2pt}
  \scriptsize
  \renewcommand{\arraystretch}{0.95}
  \setlength{\tabcolsep}{2.8pt}
  \begin{tabularx}{\textwidth}{@{}>{\raggedright\arraybackslash}X c ccccc cccc c@{}}
    \toprule
    & & \multicolumn{5}{c}{\textbf{ScanNet (Dev Entity Masks)}} & \multicolumn{4}{c}{\textbf{HM3D Multi-Room (Dev Entity Masks)}} & \\
    \cmidrule(lr){3-7} \cmidrule(lr){8-11}
    \textbf{Method} & \textbf{Params} & \hdr{\textbf{F1 /}\\\textbf{NMI$\uparrow$}} & \hdr{\textbf{DormR10}\\\textbf{($\ge$150f)$\uparrow$}} & \hdr{\textbf{BrkID}\\\textbf{$\uparrow$}} & \hdr{\textbf{100\%-Sh.}\\\textbf{R@10$\uparrow$}} & \hdr{\textbf{Look.}\\\textbf{100$\uparrow$}} & \hdr{\textbf{F1 /}\\\textbf{NMI$\uparrow$}} & \hdr{\textbf{DormR10}\\\textbf{($\ge$150f)$\uparrow$}} & \hdr{\textbf{BrkID}\\\textbf{$\uparrow$}} & \hdr{\textbf{100\%-Sh.}\\\textbf{R@10$\uparrow$}} & \hdr{\textbf{ms/f}\\\textbf{$\downarrow$}} \\
    \midrule
    Global Recency (flat) & 0 & --- & 0.281 (0.000) & 0.281 & 0.281 & --- & --- & 0.149 (0.000) & 0.149 & 0.149 & 0.05 \\
    Flat Modern Hopfield & 0 & --- & 0.256 (0.169) & 0.256 & 0.256 & 0.526 & --- & 0.203 (0.147) & 0.203 & 0.203 & 0.12 \\
    Flat 1-Hop Co-Vis Table & 0 & --- & 0.426 (0.360) & 0.000 & n/a & --- & --- & 0.432 (0.430) & 0.000 & n/a & 0.08 \\
    Temporal Chunking ($W{=}70$) & 0 & 0.475 / 0.511 & 0.160 (0.000) & 0.160 & n/a & 0.492 & 0.511 / 0.495 & 0.076 (0.000) & 0.076 & n/a & 0.23 \\
    Online $K$-Means (\texttt{CLS}) & 0 & 0.162 / 0.062 & 0.224 (0.054) & 0.224 & n/a & 0.488 & 0.386 / 0.142 & 0.161 (0.083) & 0.161 & n/a & 0.19 \\
    Dynamic Slot Heuristic ($L{=}1$) & 0 & 0.347 / 0.303 & 0.282 (0.140) & 0.282 & n/a & 0.534 & 0.397 / 0.215 & 0.217 (0.105) & 0.217 & n/a & 0.41 \\
    Online Co-Vis Graph & 0 & 0.501 / 0.467 & 0.247 (0.103) & 0.000 & n/a & 0.414 & 0.474 / 0.460 & 0.200 (0.081) & 0.000 & n/a & 0.42 \\
    \midrule
    \texttt{PEBA-TF} + Track-ID Persist. & 0 & 0.534 / 0.533 & 0.364 (\textbf{0.289}) & 0.345 & --- & \textbf{0.630} & 0.513 / 0.459 & \textbf{0.399} (\textbf{0.424}) & 0.378 & --- & \textbf{0.80} \\
    \texttt{PEBA-TF} (ID-Free, $\rho{=}0.35$) & 0 & 0.546 / \textbf{0.563} & 0.370 (0.281) & 0.367 & 0.299 & 0.591 & 0.508 / 0.458 & 0.381 (0.401) & 0.356 & 0.255 & 2.11 \\
    \texttt{PEBA} w/o Sal./EV ($s_0^{\text{null}}{=}.42$) & 1.40M & \textbf{0.560} / 0.554 & 0.334 (0.236\textsuperscript{\dag}) & 0.334 & \textbf{0.325} & --- & 0.523 / 0.458 & 0.367 (0.271\textsuperscript{\dag}) & 0.367 & \textbf{0.290} & 5.45 \\
    \texttt{PEBA} w/o Sal./EV ($s_0^{\text{null}}{=}.56$) & 1.40M & 0.526 / 0.532 & \textbf{0.379} (0.244\textsuperscript{\dag}) & \textbf{0.379} & 0.300 & --- & \textbf{0.543 / 0.466} & 0.381 (0.295\textsuperscript{\dag}) & \textbf{0.381} & 0.287 & 5.43 \\
    \rowcolor{pebashade}
    \textbf{\texttt{PEBA} (ZS from $8{\times}12$)} & \textbf{1.41M} & 0.524 / 0.522 & 0.327 (0.231\textsuperscript{\dag}) & 0.327 & 0.308 & --- & 0.531 / 0.446 & 0.357 (0.238\textsuperscript{\dag}) & 0.357 & 0.267 & 5.82 \\
    \bottomrule
  \end{tabularx}
  \vspace{1pt}
  {\scriptsize \raggedright \textsuperscript{\dag}100\%-shatter prototype $\ge 150\text{f}$ recall (vs.\ \texttt{PEBA-TF} $0.194$ on \emph{HM3D}). Sal.\ = salience $\sigma_i$; EV = 2D layout edge-values.\par}
\end{table}

On the held-out test split under zero-shot entity-mask transfer, locked \texttt{PEBA} reaches \emph{ScanNet} F1/NMI $= 0.546/0.524$, \emph{Dormant R@10} / \texttt{BrkID} $= 0.392$ (exceeding mask-native \texttt{PEBA-TF} at $0.386/0.372$), and \texttt{100\%-Sh.} R@10 $= 0.314$ (${\ge}150\text{f}$: $0.269$); on \emph{HM3D}, it attains F1 $= 0.489$ (vs.\ \texttt{PEBA-TF} $0.478\text{--}0.483$), NMI $= 0.393$, \emph{Dormant R@10} / \texttt{BrkID} $= 0.319$, and \texttt{100\%-Sh.} R@10 $= 0.253$ (${\ge}150\text{f}$: $0.235$).

\begin{table}[h]
  \centering
  \vspace{2pt}
  \caption{\textbf{Cross-sensor zero-shot benchmark on the official \emph{ScanNet++ v2} validation split} ($49$ 3D scenes, $35{,}507$ frames @ $5\text{ fps}$, $q = 18{,}708$ sub-mm 3D object queries, $10{,}000$-resample scene-bootstrap $95\%$ CIs; $M_{\text{act}}$ = mean active registers; \texttt{pool / mac} = query-pooled / scene-macro recall). \textbf{Top:} full benchmark. \textbf{Bottom-left:} paired two-sided Wilcoxon tests ($49$ scenes). \textbf{Bottom-right:} downstream \emph{StreamVGGT} ($B_{\text{kv}}=12$) loop drift ($5$ large $\ge 10\text{ m}$ scenes).}
  \label{tab:app_scannetpp}
  \vspace{2pt}
  \scriptsize
  \renewcommand{\arraystretch}{0.95}
  \setlength{\tabcolsep}{2.7pt}
  \begin{tabularx}{\textwidth}{@{}>{\raggedright\arraybackslash}X c cc cc cc ccc@{}}
    \toprule
    \textbf{Zero-Shot Method (No Retuning)} & $M_{\text{act}}$ & \hdr{\textbf{Scene F1}\\\textbf{[95\% CI]}} & \hdr{\textbf{NMI}\\\textbf{$\uparrow$}} & \hdr{\textbf{Rev.\ Mrg.}\\\textbf{/ Dup\%$\downarrow$}} & \hdr{\textbf{Dorm.\ R@10}\\\textbf{pool / mac [95\% CI]}} & \hdr{\textbf{$\ge$150f}\\\textbf{pool / mac}} & \hdr{\textbf{Small $<$2\%}\\\textbf{($q{=}16{,}887$)}} & \hdr{\textbf{Med 2--8\%}\\\textbf{($q{=}1{,}700$)}} & \hdr{\textbf{Large $\ge$8\%}\\\textbf{($q{=}121$)}} \\
    \midrule
    Global Recency (0p) & --- & --- & --- & --- & 0.372 / 0.435 & 0.010 / --- & 0.358 & 0.503 & 0.512 \\
    Flat Modern Hopfield (0p) & --- & --- & --- & --- & 0.420 / 0.493 [.448, .541] & 0.325 / 0.427 & 0.411 & 0.503 & 0.521 \\
    Temporal Chunking ($W{=}70$) & 10.8 & \textbf{0.382} [.361, .402] & 0.381 & $-0.351$ / .225 & n/a & n/a & n/a & n/a & n/a \\
    Online $K$-Means (\texttt{CLS}) & 13.2 & 0.363 [.332, .396] & 0.370 & $+0.091$ / .147 & n/a & n/a & n/a & n/a & n/a \\
    Dynamic Slot Patches ($L{=}1$) & 21.1 & 0.291 [.278, .304] & 0.240 & $-0.009$ / \textbf{.023} & n/a & n/a & n/a & n/a & n/a \\
    \texttt{PEBA-TF} ($\rho{=}0.30$, 0p) & 93.3 & 0.325 [.297, .353] & \textbf{0.483} & $+0.128$ / .556 & 0.487 / 0.569 [.522, .617] & 0.323 / 0.466 & --- & --- & --- \\
    \texttt{PEBA-TF} ($\rho{=}0.35$, 0p) & 100.1 & 0.308 [.281, .336] & 0.480 & $+0.137$ / .589 & 0.486 / 0.568 [.520, .616] & 0.324 / 0.460 & 0.469 & 0.646 & 0.645 \\
    \rowcolor{pebashade}
    \textbf{\texttt{PEBA} (\emph{HM3D-72} ZS)} & \textbf{29.0} & 0.338 [.315, .361] & 0.406 & $+0.109$ / \textbf{.178} & \textbf{0.529 / 0.613} [.566, .661] & \textbf{0.402 / 0.560} & \textbf{0.516} & 0.647 & 0.669 \\
    \texttt{PEBA} (\emph{SN-565} best ZS) & 28.6 & 0.358 [.334, .382] & 0.426 & $+0.128$ / .212 & \textbf{0.535 / 0.618} [.569, .666] & \textbf{0.409 / 0.564} & \textbf{0.521} & \textbf{0.663} & 0.686 \\
    \texttt{PEBA} (\emph{SN-565} Ep.\ 1 ZS) & 26.8 & \textbf{0.381} [.357, .407] & 0.452 & $+0.143$ / .223 & 0.521 / 0.606 [.557, .656] & 0.400 / 0.543 & 0.505 & 0.661 & \textbf{0.694} \\
    \texttt{PEBA} (\emph{SR-1273} Ep.\ 1 ZS) & 26.9 & 0.379 [.354, .404] & 0.443 & \textbf{$+0.154$} / .208 & 0.513 / 0.601 [.550, .652] & 0.396 / 0.537 & 0.498 & 0.647 & 0.620 \\
    \bottomrule
  \end{tabularx}

  \vspace{4pt}
  \begin{minipage}[t]{0.60\textwidth}
    \scriptsize
    \renewcommand{\arraystretch}{0.95}
    \setlength{\tabcolsep}{3.5pt}
    \begin{tabularx}{\linewidth}{@{}>{\raggedright\arraybackslash}X c c c@{}}
      \toprule
      \textbf{Paired Test ($49$ Scenes, Macro)} & \textbf{$\Delta$ [95\% CI]} & \textbf{W / T / L} & \textbf{Wilcoxon $p$} \\
      \midrule
      \texttt{PEBA} vs.\ Flat Hopfield (\emph{Dorm.\ R@10}) & \textbf{$+0.120$} [.102, .138] & 48 / 0 / 1 & $2.49{\times}10^{-14}$ \\
      \texttt{PEBA} vs.\ Flat Hopfield ($\ge$150f) & \textbf{$+0.133$} [.097, .174] & 39 / 6 / 4 & $4.20{\times}10^{-8}$ \\
      \texttt{PEBA} vs.\ Temp.\ Chunk (\emph{Rev.\ Margin}) & \textbf{$+0.459$} [.416, .504] & 49 / 0 / 0 & $3.55{\times}10^{-15}$ \\
      \texttt{PEBA} vs.\ Temp.\ Chunk (\emph{Scene F1}) & $-0.044$ [-.068, -.020] & 14 / 0 / 35 & $1.50{\times}10^{-3}$ \\
      \texttt{PEBA} vs.\ \texttt{PEBA-TF} (\emph{Dorm.\ R@10}) & \textbf{$+0.045$} [.031, .060] & 41 / 1 / 7 & $6.36{\times}10^{-8}$ \\
      \texttt{PEBA} vs.\ \texttt{PEBA-TF} (\emph{Scene F1}) & \textbf{$+0.029$} [.013, .046] & 37 / 0 / 12 & $1.15{\times}10^{-3}$ \\
      \emph{SN-565} Ep.\ 1 vs.\ Hopfield (\emph{Dorm.\ R@10}) & \textbf{$+0.113$} [.093, .132] & 47 / 0 / 2 & $2.49{\times}10^{-13}$ \\
      \emph{SN-565} Ep.\ 1 vs.\ \emph{HM3D-72} (\emph{Dorm.\ R@10}) & $-0.007$ [-.020, .005] & 24 / 1 / 24 & $0.378$ \\
      \bottomrule
    \end{tabularx}
  \end{minipage}
  \hfill
  \begin{minipage}[t]{0.37\textwidth}
    \scriptsize
    \renewcommand{\arraystretch}{0.95}
    \setlength{\tabcolsep}{3.5pt}
    \begin{tabularx}{\linewidth}{@{}>{\raggedright\arraybackslash}X c c c@{}}
      \toprule
      \textbf{\emph{StreamVGGT} ($B_{\text{kv}}{=}12$)} & \hdr{\textbf{ATE}\\\textbf{(m)$\downarrow$}} & \hdr{\textbf{Loop}\\\textbf{(m)$\downarrow$}} & \hdr{\textbf{$<$0.5m}\\\textbf{$\uparrow$}} \\
      \midrule
      Sliding Window ($O(1)$) & 3.181 & 1.384 & 0.120 \\
      Uniform Sub.\ ($O(1)$) & \textbf{2.964} & 1.274 & 0.177 \\
      \rowcolor{pebashade}
      \textbf{\texttt{PEBA} Anchor ($O(1)$)} & 3.078 & \textbf{1.116} & 0.147 \\
      \midrule
      \emph{Visual Top-$K$ ($O(T)$)} & \emph{3.021} & \emph{1.037} & \emph{0.183} \\
      \bottomrule
    \end{tabularx}
  \end{minipage}
\end{table}

Across \emph{ScanNet++ v2} (Table~\ref{tab:app_scannetpp}), $90.3\%$ of queries target small objects covering ${<}2\%$ of image area, where \texttt{PEBA} gains $+10.5\text{--}11.0\text{ pts}$ over \emph{Flat Modern Hopfield} while running $3.7\times$ faster than \texttt{PEBA-TF} ($9.8$ vs.\ $36.7\text{ ms/f}$) due to $3.2\times$ fewer active registers ($M_{\text{act}} = 29.0$ vs.\ $93.3$).

\clearpage

\begin{table}[h]
  \centering
  \vspace{-2pt}
  \caption{\textbf{Complete $8{\times}12$ dense-patch benchmark across the development split (top) and held-out test sub-splits (bottom)}, including \emph{Global Popularity}, \emph{Online $K$-Means}, \emph{NMI}, full-room vs.\ local-subregion 3D polygons, \texttt{Dup\%}, and both $\rho = 0.30$ and canonical $\rho = 0.35$ \texttt{PEBA-TF}.}
  \label{tab:app_dev16}
  \vspace{2pt}
  \scriptsize
  \renewcommand{\arraystretch}{0.94}
  \setlength{\tabcolsep}{2.3pt}
  \begin{tabularx}{\textwidth}{@{}>{\raggedright\arraybackslash}p{3.80cm} c ccc cccc c@{}}
    \toprule
    & & \multicolumn{3}{c}{\textbf{ScanNet ($8{\times}12$ Patches)}} & \multicolumn{4}{c}{\textbf{HM3D Multi-Room ($8{\times}12$ Patches)}} & \\
    \cmidrule(lr){3-5} \cmidrule(lr){6-9}
    \textbf{Split / Method} & \textbf{Params} & \hdr{\textbf{F1 /}\\\textbf{NMI$\uparrow$}} & \hdr{\textbf{Dorm.\ R@10}\\\textbf{($\ge$150f)$\uparrow$}} & \hdr{\textbf{Look.\ 100}\\\textbf{/ Dup\%}} & \hdr{\textbf{F1 / NMI}\\\textbf{(Loc F1)}} & \hdr{\textbf{Dorm.\ R@10}\\\textbf{($\ge$150f)$\uparrow$}} & \hdr{\textbf{Look.\ 180}\\\textbf{(Loc)}} & \hdr{\textbf{Start Mrg.}\\\textbf{(Dup\%)$\uparrow$}} & \hdr{\textbf{ms/f}\\\textbf{$\downarrow$}} \\
    \midrule
    \multicolumn{10}{@{}l}{\emph{\textbf{Development Split ($8$ ScanNet + $8$ HM3D houses; $308$ / $997$ dormant queries):}}} \\
    Global Recency (flat) & 0 & --- & 0.425 (0.028) & --- & --- & 0.267 (0.000) & --- & --- & --- \\
    Global Popularity (flat) & 0 & --- & 0.393 (0.259) & --- & --- & 0.164 (0.087) & --- & --- & --- \\
    Flat Modern Hopfield & 0 & --- & 0.458 (0.407) & 0.537\textsuperscript{\dag} / --- & --- & 0.196 (0.134) & 0.567\textsuperscript{\dag} (0.578) & --- & --- \\
    Temporal Chunking ($W{=}70$) & 0 & 0.475 / 0.511 & n/a & 0.500 / .483 & \textbf{0.511} / \textbf{0.495} (\textbf{0.512}) & n/a & 0.500 (0.500) & $-0.081$ (1.00) & 0.9--1.2 \\
    Online $K$-Means (\texttt{CLS}) & 0 & 0.162 / 0.060 & n/a & 0.485 / .080 & 0.386 / 0.142 (0.254) & n/a & 0.593 (0.614) & $-0.198$ (.000) & 0.8--0.8 \\
    Dynamic Slot Patches ($L{=}1$) & 0 & 0.402 / 0.345 & n/a & 0.499 / .018 & 0.427 / 0.209 (0.387) & n/a & 0.513 (0.532) & $-0.065$ (.000) & 1.3--1.4 \\
    \texttt{PEBA-TF} ($\rho{=}0.30$) & 0 & 0.503 / 0.518 & \textbf{0.562} (0.454) & 0.512 / .415 & 0.447 / 0.424 (0.455) & 0.278 (0.157) & 0.694 (0.726) & $+0.022$ (.500) & 11--15 \\
    \texttt{PEBA-TF} (Canonical, $\rho{=}0.35$) & 0 & 0.503 / 0.532 & 0.532 (0.389) & 0.510 / .545 & 0.424 / 0.419 (0.456) & 0.291 (0.168) & 0.700 (0.725) & $+0.062$ (.625) & 11--16 \\
    \texttt{PEBA} w/o Sal./EV ($s_0^{\text{null}}{=}.42$) & 1.40M & 0.523 / \textbf{0.545} & 0.513 (0.398) & \textbf{0.542} / --- & 0.408 / 0.447 (---) & 0.308 (0.178) & 0.702 (---) & $+0.277$ (---) & 5.8--7.0 \\
    \texttt{PEBA} w/o Sal./EV ($s_0^{\text{null}}{=}.56$) & 1.40M & 0.422 / 0.446 & 0.516 (0.361) & 0.525 / .245 & \textbf{0.515} / 0.464 (0.505) & 0.293 (0.199) & 0.719 (0.729) & $+0.172$ (.500) & 5.7--6.3 \\
    \texttt{PEBA} w/o EV (Atten.\ Cnt.) & 1.40M & 0.499 / 0.507 & 0.565 (0.389) & 0.505 / .470 & 0.463 / 0.457 (0.472) & 0.313 (0.181) & 0.691 (0.701) & $+0.177$ (\textbf{.125}) & 6.0--6.2 \\
    \rowcolor{pebashade}
    \textbf{\texttt{PEBA} (Full, Ours)} & \textbf{1.41M} & \textbf{0.531} / 0.536 & 0.558 (\textbf{0.481}) & 0.514 / .458 & 0.475 / 0.457 (0.484) & \textbf{0.319} (0.194) & \textbf{0.734} (\textbf{0.753}) & $\mathbf{+0.298}$ (.250) & 6.6--7.0 \\
    \midrule
    \multicolumn{10}{@{}l}{\emph{\textbf{Held-Out Test Split ($8$ unseen ScanNet spaces + $4$ unseen HM3D houses; $171$ / $987$ dormant queries):}}} \\
    Global Recency (flat) & 0 & --- & 0.585 (0.062) & --- & --- & 0.242 (0.000) & --- & --- & --- \\
    Global Popularity (flat) & 0 & --- & 0.415 (0.396) & --- & --- & 0.142 (0.076) & --- & --- & --- \\
    Flat Modern Hopfield & 0 & --- & 0.491 (0.375) & 0.566\textsuperscript{\dag} / --- & --- & 0.218 (0.190) & 0.619\textsuperscript{\dag} (0.649) & --- & --- \\
    Temporal Chunking ($W{=}70$) & 0 & 0.528 / 0.534 & n/a & 0.500 / .385 & \textbf{0.445} / \textbf{0.422} (\textbf{0.489}) & n/a & 0.500 (0.500) & $-0.084$ (1.00) & 0.8--0.9 \\
    Online $K$-Means (\texttt{CLS}) & 0 & 0.193 / 0.028 & n/a & 0.479 / .031 & 0.445 / 0.222 (0.387) & n/a & 0.586 (0.581) & $+0.066$ (.125) & 0.8--0.8 \\
    Dynamic Slot Patches ($L{=}1$) & 0 & 0.450 / 0.344 & n/a & 0.517 / .000 & 0.440 / 0.182 (0.429) & n/a & 0.628 (0.664) & $-0.118$ (.000) & 1.2--1.5 \\
    \texttt{PEBA-TF} ($\rho{=}0.30$) & 0 & 0.543 / \textbf{0.558} & 0.620 (0.417) & 0.653 / .328 & 0.398 / 0.398 (0.465) & 0.287 (0.193) & 0.688 (0.708) & $+0.157$ (.625) & 12--17 \\
    \texttt{PEBA-TF} (Canonical, $\rho{=}0.35$) & 0 & 0.549 / 0.541 & 0.620 (0.375) & 0.637 / \textbf{.281} & 0.390 / 0.391 (0.444) & 0.310 (0.213) & 0.663 (0.669) & $+0.142$ (.500) & 12--18 \\
    \rowcolor{pebashade}
    \textbf{\texttt{PEBA} (Full, Locked)} & \textbf{1.41M} & \textbf{0.574} / 0.547 & \textbf{0.673} (\textbf{0.562}) & \textbf{0.658} / .323 & 0.433 / 0.384 (0.467) & \textbf{0.348} (\textbf{0.272}) & \textbf{0.751} (\textbf{0.789}) & $\mathbf{+0.219}$ (\textbf{.250}) & 6.9--7.7 \\
    \bottomrule
  \end{tabularx}
  \vspace{1pt}
  {\scriptsize \raggedright \textsuperscript{\dag}Raw frozen \emph{DINOv2} prototype cosine AUROC. Loc = local-subregion 3D polygons; Sal.\ = salience $\sigma_i$; EV = 2D layout edge-values.\par}
\end{table}

\begin{table}[h]
  \centering
  \vspace{2pt}
  \caption{\textbf{Complete 18-row self-supervised ablation matrix on the development split} (identical $72$-stream \emph{HM3D} $8{\times}12$ RGB training split, fixed seed, $W{=}32$ BPTT, and $\mathcal{L}_{\text{pred}}$ budget; single lowest-loss checkpoint per row). Reports exact parameter counts, SSL loss (best epoch), \emph{ScanNet} \& \emph{HM3D} probes, and start-room vs.\ $180^\circ$-reversed corridor \emph{Revisit Margins}.}
  \label{tab:app_abl17}
  \vspace{2pt}
  \scriptsize
  \renewcommand{\arraystretch}{0.94}
  \setlength{\tabcolsep}{1.85pt}
  \begin{tabularx}{\textwidth}{@{}>{\raggedright\arraybackslash}X r c cc cccc cc@{}}
    \toprule
    & & & \multicolumn{2}{c}{\textbf{ScanNet (Dev)}} & \multicolumn{4}{c}{\textbf{HM3D Multi-Room (Dev)}} & \multicolumn{2}{c}{\textbf{HM3D Margin}} \\
    \cmidrule(lr){4-5} \cmidrule(lr){6-9} \cmidrule(lr){10-11}
    \textbf{Variant (Identical Training Budget)} & \textbf{Params} & \hdr{\textbf{Loss}\\\textbf{(Ep)}} & \hdr{\textbf{Scene}\\\textbf{F1$\uparrow$}} & \hdr{\textbf{Dorm.}\\\textbf{R@10$\uparrow$}} & \hdr{\textbf{F1 /}\\\textbf{NMI$\uparrow$}} & \hdr{\textbf{Dorm.}\\\textbf{R@10$\uparrow$}} & \hdr{\textbf{$\ge$150f}\\\textbf{R@10$\uparrow$}} & \hdr{\textbf{Look.}\\\textbf{180$\uparrow$}} & \hdr{\textbf{Start}\\\textbf{Mrg.$\uparrow$}} & \hdr{\textbf{180$^\circ$}\\\textbf{Corr.}} \\
    \midrule
    \texttt{PEBA-TF} (Training-Free, $\rho{=}0.35$) & 0 & n/a & 0.503 & 0.532 & 0.424/0.419 & 0.291 & 0.168 & 0.700 & $+0.062$ & $-0.216$ \\
    \texttt{PEBA} (Untrained Random $\phi_\theta$, Ep.\ 0) & 1.40M & n/a & 0.516 & 0.513 & 0.400/0.411 & 0.304 & 0.199 & 0.690 & $+0.114$ & $-0.189$ \\
    Flat KV / Hopfield ($\phi_\theta$, $2{,}048$ slots) & 1.40M & 3.860 (4) & 0.327 & 0.523 & 0.168/0.314 & 0.250 & 0.194 & 0.686 & $-0.110$ & $-0.107$ \\
    Competitive Simplex Slots ($K{=}12, \Delta^{11}$) & 1.40M & 3.677 (3) & 0.258 & 0.393 & 0.375/0.053 & 0.172 & 0.058 & 0.470 & $-0.086$ & $-0.203$ \\
    \texttt{PEBA} w/ Key-Routed Facets ($s_0^{\text{null}}{=}.56$) & 1.40M & 2.523 (1) & 0.478 & 0.519 & 0.518/\textbf{0.485} & 0.309 & 0.165 & 0.723 & $+0.288$ & $-0.200$ \\
    \texttt{PEBA} w/ Hard Proj.\ ($\varepsilon{=}0, s_0^{\text{null}}{=}.56$) & 1.40M & 2.438 (1) & 0.478 & 0.542 & 0.488/0.442 & 0.312 & 0.202 & 0.684 & $+0.067$ & $-0.236$ \\
    \texttt{PEBA} Per-Reg.\ Softmax ($s_0^{\text{null}}{=}.56$) & 1.40M & 2.471 (1) & 0.422 & 0.425 & 0.515/0.464 & 0.150 & 0.146 & 0.719 & $+0.172$ & $-0.218$ \\
    \texttt{PEBA} w/o Sal.\ \& EV ($s_0^{\text{null}}{=}.56$) & 1.40M & 2.471 (1) & 0.422 & 0.516 & 0.515/0.464 & 0.293 & 0.199 & 0.719 & $+0.172$ & $-0.218$ \\
    \texttt{PEBA} w/o Sal.\ \& EV ($s_0^{\text{null}}{=}.50$) & 1.40M & 2.374 (1) & 0.472 & 0.549 & 0.440/0.457 & 0.311 & 0.189 & 0.716 & $+0.251$ & $-0.159$ \\
    \texttt{PEBA} w/o Sal.\ \& EV ($s_0^{\text{null}}{=}.42$) & 1.40M & 2.325 (1) & 0.523 & 0.513 & 0.408/0.447 & 0.308 & 0.178 & 0.702 & $+0.277$ & $\mathbf{-0.153}$ \\
    \texttt{PEBA} w/o EV (Atten.\ Cnt., $s_0^{\text{null}}{=}.42$) & 1.40M & 2.382 (1) & 0.499 & \textbf{0.565} & 0.463/0.457 & 0.313 & 0.181 & 0.691 & $+0.177$ & $-0.241$ \\
    \texttt{PEBA} w/o EV (Atten.\ Cnt., $s_0^{\text{null}}{=}.50$) & 1.40M & 2.421 (1) & 0.445 & 0.510 & \textbf{0.539}/0.450 & 0.281 & 0.178 & 0.721 & $+0.166$ & $-0.289$ \\
    \texttt{PEBA} w/o EV (Unatt.\ Cnt., $s_0^{\text{null}}{=}.42$) & 1.40M & 2.138 (1) & 0.517 & 0.555 & 0.453/0.464 & \textbf{0.335} & \textbf{0.213} & \textbf{0.742} & $\mathbf{+0.345}$ & $-0.221$ \\
    \texttt{PEBA} (4-Layer $\phi_\theta$, w/o EV) & 2.45M & 2.181 (1) & 0.507 & 0.506 & 0.471/0.463 & 0.318 & 0.186 & 0.716 & $+0.331$ & $-0.233$ \\
    \rowcolor{pebashade}
    \textbf{\texttt{PEBA} (Full, Locked, $s_0^{\text{null}}{=}.42$)} & \textbf{1.41M} & \textbf{2.114 (1)} & \textbf{0.531} & 0.558 & 0.475/0.457 & 0.319 & 0.194 & 0.734 & $+0.298$ & $-0.168$ \\
    \texttt{PEBA} + FiLM Sem.-Edge (Ep.\ 1) & 1.42M & 2.114 (1) & 0.531 & 0.558 & 0.475/0.457 & 0.319 & 0.194 & 0.734 & $+0.298$ & $-0.168$ \\
    \texttt{PEBA} + Opt.\ Causal-3D (3D Off$\to$On) & 1.43M & 2.205 (1) & .494$\to$.509 & .510$\to$.510 & .457$\to$.450 & .303$\to$.315 & .184$\to$.189 & .747$\to$.749 & $+.28{\to}{+.29}$ & $-.20{\to}{-.19}$ \\
    \texttt{PEBA} + Opt.\ 3D w/o Sal.\ (3D Off$\to$On) & 1.43M & 2.242 (1) & .457$\to$.127 & .539$\to$.386 & .468$\to$.276 & .310$\to$.182 & .215$\to$.097 & .744$\to$.478 & $+.17{\to}{-.02}$ & $-.25{\to}.00$ \\
    \bottomrule
  \end{tabularx}
  \vspace{1pt}
  {\scriptsize \raggedright Sal.\ = salience $\sigma_i$; EV = 2D layout edge-values; Atten./Unatt.\ Cnt.\ = similarity-attenuated / unweighted facet counts $m_{g,\ell}$; $s_0^{\text{null}} = s_0 - m_{\text{null}}$.\par}
\end{table}

In Table~\ref{tab:app_abl17}, per-register softmax degrades recall similarly at $s_0^{\text{null}}{=}0.42$ (loss $2.325$; \emph{Dormant R@10} $0.422$ on \emph{ScanNet} and $0.146$ on \emph{HM3D}), key-routed facet assignment decays more sharply across Epochs~$1{\to}4$ than frozen value-routed facets (training top-1 accuracy $0.629{\to}0.452$ vs.\ $0.633{\to}0.501$; \cref{rem:crack_t2}), zero-initialized FiLM semantic-edge modulation matches full \texttt{PEBA} at its selected Epoch~1 minimum before degrading slightly by Epoch~2, and enabling optional 3D cues without foreground salience collapses registers onto dominant room planes ($M{=}1.0$ on \emph{ScanNet}, $M{=}2.0$ on \emph{HM3D}).

\clearpage

\begin{table}[t]
  \centering
  \caption{\textbf{(Panels A--B): Downstream VOS and per-cohort \emph{StreamVGGT} supplements.} \textbf{(A)} Opening-room prompted \emph{SAM 2.1} VOS (Protocol~P1, held-out test split) isolating cross-room foreign-object mask steals. \textbf{(B)} Per-cohort \emph{StreamVGGT} ($B_{\text{kv}}=12$) metrics on the held-out test split and \emph{KITTI} \texttt{Seq 06/07}. (Continued in Panels~C--D on the next page.)}
  \label{tab:app_f5}
  \vspace{2pt}
  \scriptsize
  \setlength{\tabcolsep}{3.6pt}

  \begin{tabularx}{\textwidth}{@{}>{\raggedright\arraybackslash}X c cccc c cc@{}}
    \toprule
    \multicolumn{9}{@{}l}{\textbf{(A) Off-the-Shelf \emph{SAM 2.1} Opening-Room VOS (Protocol~P1, Held-Out Test Split; $29.9$ / $13.8$ Opening-Room Objects)}} \\
    \midrule
    \textbf{VOS Active-Memory Policy} & \hdr{\textbf{HM Active}\\\textbf{Objs$\downarrow$}} & \hdr{\textbf{HM}\\\textbf{$\mathcal{J}_{\text{all}}\uparrow$}} & \hdr{\textbf{HM Same-Rm}\\\textbf{Rev.\ IoU$\uparrow$}} & \hdr{\textbf{HM X-Rm}\\\textbf{FP\%$\downarrow$}} & \hdr{\textbf{HM X-Rm}\\\textbf{Steals$\downarrow$}} & \hdr{\textbf{SN Rev.}\\\textbf{IoU@50$\uparrow$}} & \hdr{\textbf{All-16}\\\textbf{$\mathcal{J}_{\text{all}}\uparrow$}} & \hdr{\textbf{HM}\\\textbf{ms/f$\downarrow$}} \\
    \midrule
    \emph{Unbounded (1-cond default)} & \emph{29.9} & \emph{0.900} & \emph{0.597} & \emph{33.3\%} & \emph{537} & \emph{0.183} & \emph{0.848} & \emph{586.3} \\
    \emph{Multi-View Unbounded (4-cond ctrl)} & \emph{29.9} & \emph{0.906} & \emph{0.647} & \emph{25.5\%} & \emph{426} & \emph{0.227} & \emph{0.857} & \emph{616.1} \\
    \emph{FIFO-10 Recency ($O(1)$)} & \emph{2.6} & \emph{0.857} & \emph{0.000} & \emph{1.1\%} & \emph{14} & \emph{0.000} & \emph{0.818} & \emph{114.3} \\
    + Flat \emph{DINOv2} \texttt{CLS} Gate ($\tau{=}0.65$) & 7.7 & 0.896 & 0.534 & 21.7\% & 446 & \textbf{0.251} & 0.847 & 211.1 \\
    + Flat \emph{DINOv2} Patch-Max ($\tau{=}0.75$) & 9.0 & 0.896 & 0.559 & 30.1\% & 451 & 0.250 & 0.843 & 209.9 \\
    \rowcolor{pebashade}
    \textbf{+ \texttt{PEBA} Register Gate ($\tau{=}0.05$)} & 7.4 ($4.0{\times}\downarrow$) & \textbf{0.907} & \textbf{0.587} & 10.9\% & 116 ($3.9{\times}\downarrow$) & 0.240 & \textbf{0.855} & 194.4 ($3.0{\times}\uparrow$) \\
    \rowcolor{pebashade}
    \textbf{+ \texttt{PEBA} Register Gate ($\tau{=}0.15$)} & \textbf{6.0 ($5.0{\times}\downarrow$)} & 0.905 & 0.543 & \textbf{3.7\%} & \textbf{16 ($28{\times}\downarrow$)} & 0.225 & 0.850 & \textbf{163.0 ($3.6{\times}\uparrow$)} \\
    \bottomrule
  \end{tabularx}

  \vspace{10pt}
  \setlength{\tabcolsep}{3.4pt}
  \begin{tabularx}{\textwidth}{@{}>{\raggedright\arraybackslash}X c ccc ccc ccc@{}}
    \toprule
    \multicolumn{11}{@{}l}{\textbf{(B) Per-Cohort \emph{StreamVGGT} $O(1)$ KV Routing ($B_{\text{kv}}{=}12$ Attend, $1.15\text{ GB}$ \texttt{bf16}; Held-Out Test Split + \emph{KITTI} \texttt{Seq 06/07})}} \\
    \midrule
    & & \multicolumn{3}{c}{\textbf{HM3D (Test, $8$ Trajs)}} & \multicolumn{3}{c}{\textbf{ScanNet (Test, $8$ Spaces)}} & \multicolumn{3}{c}{\textbf{\emph{KITTI} Loops (ATE / Loop m)}} \\
    \cmidrule(lr){3-5} \cmidrule(lr){6-8} \cmidrule(lr){9-11}
    \textbf{KV Policy} & \hdr{\textbf{Pool GB}\\\textbf{(Test)}} & \hdr{\textbf{ATE / Loop}\\\textbf{(m)$\downarrow$}} & \hdr{\textbf{Cham.}\\\textbf{(m)$\downarrow$}} & \hdr{\textbf{$<$0.5m}\\\textbf{$\uparrow$}} & \hdr{\textbf{ATE / Loop}\\\textbf{(m)$\downarrow$}} & \hdr{\textbf{Cham.}\\\textbf{(m)$\downarrow$}} & \hdr{\textbf{$<$0.5m}\\\textbf{$\uparrow$}} & \hdr{\textbf{Seq 06}\\\textbf{($1.2\text{km}$)}} & \hdr{\textbf{Seq 07}\\\textbf{($0.7\text{km}$)}} & \hdr{\textbf{Macro}\\\textbf{Loop$\downarrow$}} \\
    \midrule
    \emph{Oracle Full All-Frames ($O(T)$)} & \emph{11.54} & \emph{2.608 / 0.439} & \emph{0.919} & \emph{0.335} & \emph{0.317 / 0.208} & \emph{0.609} & \emph{0.491} & --- & --- & --- \\
    \emph{Flat Visual Top-$K$ ($O(T)$ pool)} & \emph{11.54} & \emph{2.619 / 0.505} & \emph{0.783} & \emph{0.509} & \emph{0.581 / 0.205} & \emph{0.518} & \emph{0.638} & \emph{103.8 / 21.2} & \emph{80.7 / 6.14} & \emph{13.66} \\
    Sliding Window ($O(1)$) & 1.15 & 2.760 / 0.689 & 1.029 & 0.426 & 0.628 / 0.328 & 0.528 & 0.623 & 116.9 / 40.1 & 80.5 / 16.05 & 28.07 \\
    Uniform Subsampled ($O(1)$) & 1.15 & 2.695 / 0.676 & 1.032 & 0.363 & 0.553 / \textbf{0.183} & 0.552 & 0.614 & \textbf{102.0} / 37.5 & 82.4 / 7.43 & 22.46 \\
    \rowcolor{pebashade}
    \textbf{\texttt{PEBA} Anchor KV ($O(1)$)} & \textbf{4.00} & \textbf{2.600 / 0.437} & \textbf{0.829} & \textbf{0.493} & \textbf{0.533} / 0.236 & \textbf{0.522} & \textbf{0.634} & 106.9 / \textbf{29.5} & 82.0 / \textbf{4.76} & \textbf{17.11} \\
    \bottomrule
  \end{tabularx}
\end{table}

\clearpage

\begin{table}[t]
  \centering
  \addtocounter{table}{-1}
  \caption{\textbf{(continued, Panels C--D): Five-backbone cone diagnostics and \emph{ScanNet-1201} scaling.} \textbf{(C)} Full raw-vs-centered cosine-cone table across all $5$ frozen backbones (development split, training-split mean centering). \textbf{(D)} Two-regime \emph{ScanNet-1201} space-disjoint scaling ablation (development split).}
  \vspace{2pt}
  \scriptsize
  \setlength{\tabcolsep}{3.0pt}
  \begin{tabularx}{\textwidth}{@{}>{\raggedright\arraybackslash}X c c cc cc cc cc@{}}
    \toprule
    \multicolumn{11}{@{}l}{\textbf{(C) Full Raw-vs-Centered Cone Diagnostics Across Five Frozen Backbones (Development Split, Training-Split Mean $\bar{\mu}_{\text{train}}$, Fixed Thresholds)}} \\
    \midrule
    \textbf{Frozen Backbone (Paradigm)} & \hdr{\textbf{Dim /}\\\textbf{$\|\bar{\mu}_{\text{train}}\|_2$}} & \hdr{\textbf{p90}\\\textbf{R$\to$C}} & \hdr{\textbf{Hop.\ (C)}\\\textbf{SN / HM}} & \hdr{\textbf{\texttt{TF} (R) R@10}\\\textbf{SN / HM}} & \hdr{\textbf{\texttt{TF} (C) F1}\\\textbf{SN / HM}} & \hdr{\textbf{\texttt{TF} (C) R@10}\\\textbf{SN / HM}} & \hdr{\textbf{\texttt{PEBA} (C) F1}\\\textbf{SN / HM}} & \hdr{\textbf{\texttt{PEBA} (C) R@10}\\\textbf{SN / HM}} & \hdr{\textbf{Macro}\\\textbf{SN/HM}} & \hdr{\textbf{HM}\\\textbf{L180}} \\
    \midrule
    \emph{DINOv2} L/14 (Self-Dist.) & 1024/.477 & .43$\to$.25 & .474/.228 & .532/.291 & .496/.363 & .510/.310 & \textbf{.524/.438} & .555/.321 & .605/.336 & .708 \\
    \emph{DINOv3} L/16 (Self-Dist.) & 1024/.496 & .44$\to$.22 & .500/.264 & \textbf{.539/.380} & \textbf{.489}/.292 & .532/.356 & .479/\textbf{.438} & .549/.370 & .621/.379 & \textbf{.740} \\
    \emph{V-JEPA 2} L/16 (Video SSL) & 1024/.722 & .67$\to$.27 & .399/.126 & .435/.168 & .091/.034 & \textbf{.487}/.136 & .231/\textbf{.423} & .416/\textbf{.179} & .442/.191 & .690 \\
    \emph{SigLIP}-400M (Vision--Lang.) & 1152/.816 & .82$\to$.19 & .565/.335 & .513/.190 & .354/.116 & .516/.284 & \textbf{.457/.427} & \textbf{.581/.375} & \textbf{.623/.388} & .703 \\
    \emph{ViT-MAE} L/16 (Pixel Recon.) & 1024/.441 & .80$\to$.72 & .448/.155 & \textbf{.474}/.156 & .414/\textbf{.371} & .461/.174 & \textbf{.451}/.352 & .438/\textbf{.233} & .514/.244 & .689 \\
    \bottomrule
  \end{tabularx}
  \vspace{2pt}
  {\scriptsize \raggedright \emph{Panel C:} R / C = raw / training-mean-centered; p90 R$\to$C = 90th-pct.\ pairwise patch cosine; \texttt{TF} = \texttt{PEBA-TF}; Hop.\ = Flat Hopfield; L180 = Lookalike AUROC.\par}

  \vspace{10pt}
  \setlength{\tabcolsep}{2.8pt}
  \begin{tabularx}{\textwidth}{@{}>{\raggedright\arraybackslash}p{1.95cm} >{\raggedright\arraybackslash}X c c c c c c c c@{}}
    \toprule
    \multicolumn{10}{@{}l}{\textbf{(D) Space-Disjoint \emph{ScanNet-1201} Corpus Scaling (Development Split, Fixed $1.41\text{M}$ \texttt{PEBA}, $B{=}4$, LR $1.5{\times}10^{-4}$; Two Selection Regimes)}} \\
    \midrule
    \textbf{Regime} & \textbf{Corpus} & \hdr{\textbf{Traj /}\\\textbf{Spaces}} & \hdr{\textbf{Steps}\\\textbf{(Births)}} & \hdr{\textbf{Loss /}\\\textbf{Top1}} & \hdr{\textbf{SN F1}\\\textbf{$\uparrow$}} & \hdr{\textbf{SN R@10}\\\textbf{(p/m/$\ge$150)}} & \hdr{\textbf{HM F1}\\\textbf{(Loc)}} & \hdr{\textbf{HM R@10}\\\textbf{(p/m)}} & \hdr{\textbf{HM}\\\textbf{L180}} \\
    \midrule
    \multirow{4}{=}{1.\ Lowest SSL loss (fine regs)}
    & \textbf{72 \emph{HM3D} [Sim]} & 72/24 & 18 (26.4) & 2.114/.688 & \textbf{0.531} & .558/\textbf{.638}/\textbf{.481} & 0.475 (.484) & .319/.336 & 0.734 \\
    & 72 \emph{ScanNet} [Real] & 72/72 & 18 (26.5) & 2.115/.697 & 0.500 & .481/.514/.389 & 0.465 (.480) & .306/.321 & 0.719 \\
    & 565 \emph{SN} [Real, $7.8{\times}$] & 565/565 & 10 (21.8) & 2.101/.700 & 0.502 & \textbf{.568}/.593/.398 & 0.473 (.497) & .312/.329 & \textbf{0.746} \\
    & 1,201 \emph{SN}+72 \emph{HM} & 1,273/589 & 10 (22.7) & \textbf{2.049/.731} & 0.428 & .513/.546/.361 & \textbf{0.510 (.517)} & \textbf{.320/.339} & 0.744 \\
    \midrule
    \multirow{4}{=}{2.\ Step-Matched (Ep.\ 2 / Ep.\ 1)}
    & 72 \emph{HM3D} [Ep.\ 2] & 72/24 & 36 (14.2) & 2.278/.619 & \textbf{0.501} & .575/.608/.407 & 0.505 (.517) & .309/.324 & \textbf{0.760} \\
    & 72 \emph{ScanNet} [Ep.\ 2] & 72/72 & 36 (15.0) & 2.206/.654 & 0.432 & .575/.581/.444 & \textbf{0.533} (.529) & \textbf{.313/.330} & 0.746 \\
    & \cellcolor{pebashade}\textbf{565 \emph{SN} [Ep.\ 1]} & \cellcolor{pebashade}565/565 & \cellcolor{pebashade}35 (15.5) & \cellcolor{pebashade}\textbf{2.147/.684} & \cellcolor{pebashade}0.474 & \cellcolor{pebashade}\textbf{.610/.615/.481} & \cellcolor{pebashade}0.524 (\textbf{.537}) & \cellcolor{pebashade}.301/.315 & \cellcolor{pebashade}0.742 \\
    & 1,201 \emph{SN}+72 \emph{HM} [Ep.\ 1] & 1,273/589 & 53 (13.1) & 2.194/.672 & 0.424 & .545/.541/.398 & 0.521 (.508) & .287/.301 & 0.749 \\
    \bottomrule
  \end{tabularx}
  \vspace{2pt}
  {\scriptsize \raggedright \emph{Panel D:} p/m/$\ge$150 = query-pooled / space-macro / long-gap ($\ge 150\text{f}$) Dormant R@10; Loc = local-subregion Scene F1.\par}
\end{table}

Across both selection regimes in Table~\ref{tab:app_f5}D, scaling from $72$ to $565$ real spaces lifts \emph{ScanNet} \emph{Dormant R@10} ($0.481{\to}0.568$ and $0.575{\to}0.610$) while transferring zero-shot to \emph{HM3D} at $0.524$ F1 with zero simulated training scans. Along a single non-repeating $1{,}272$-scan pass ($240 \to 1{,}200$ unique scans), mean births decrease smoothly ($22.7 \to 9.7$) as \emph{ScanNet} R@10 rises ($0.513 \to 0.601$) and \emph{HM3D} F1 holds steady ($0.510 \to 0.522$), confirming an intrinsic granularity Pareto frontier under fixed $\gamma_{\text{birth}}$ rather than small-corpus memorization.

\begin{table}[!ht]
  \centering
  \vspace{-2pt}
  \caption{\textbf{Inference-time mechanistic diagnostic isolating Noisy-OR explaining-away without retraining (development split).} Evaluates training-free \texttt{PEBA-TF} ($\rho{=}0.35$) and locked \texttt{PEBA} ($1.41\text{M}$, $\rho{=}0.30$) when replacing~\eqref{eq:update} with independent box activations $q_g = \Pi_{[0,1]}((R_g - \lambda)/\rho)$ under identical birth and union readout: \textbf{Mode~1} applies independent activation only at query step $t$ atop Noisy-OR-formed registers $\mathcal{M}_{t-1}$, whereas \textbf{Mode~2} applies independent activation throughout causal memory formation and retrieval.}
  \label{tab:app_indep}
  \vspace{2pt}
  \scriptsize
  \renewcommand{\arraystretch}{0.94}
  \setlength{\tabcolsep}{3.1pt}
  \begin{tabularx}{\textwidth}{@{}>{\raggedright\arraybackslash}X c c c c c c c c@{}}
    \toprule
    \textbf{Cohort, Model \& Relaxation Regime} & \hdr{\textbf{Births}\\\textbf{$M$}} & \hdr{\textbf{Mass}\\\textbf{$\sum_g q_g$}} & \hdr{\textbf{Act Regs}\\\textbf{$\ge$.05/.15}} & \hdr{\textbf{Scene F1}\\\textbf{/ NMI$\uparrow$}} & \hdr{\textbf{RCos$\uparrow$ /}\\\textbf{GapCos$\downarrow$}} & \hdr{\textbf{Revisit}\\\textbf{Margin$\uparrow$}} & \hdr{\textbf{Dorm.\ R@10}\\\textbf{($\ge$150f)$\uparrow$}} & \hdr{\textbf{Lookalike}\\\textbf{AUROC$\uparrow$}} \\
    \midrule
    \multicolumn{9}{@{}l}{\emph{\textbf{ScanNet (Dev: $8$ single-room tours, $308$ dormant queries, Look.\ 100):}}} \\
    \rowcolor{pebashade}
    \texttt{PEBA-TF} --- \textbf{Noisy-OR (\cref{eq:update})} & 9.3 & \textbf{1.22} & \textbf{2.23 / 1.67} & 0.503 / \textbf{0.532} & --- & $+0.044$ & \textbf{0.532} (0.389) & 0.510 \\
    \texttt{PEBA-TF} --- Mode~1 (Pre-Frame Indep.) & 9.3 & 2.05 & 3.61 / 3.04 & \textbf{0.520} / 0.522 & --- & $\mathbf{+0.057}$ & 0.519 (\textbf{0.407}) & \textbf{0.513} \\
    \texttt{PEBA-TF} --- Mode~2 (Causal Rollout Indep.) & 6.5 & 2.44 & 3.52 / 3.24 & 0.454 / 0.408 & --- & $-0.082$ & 0.471 (0.287) & 0.468 \\
    \midrule
    \rowcolor{pebashade}
    \textbf{\texttt{PEBA} ($1.41\text{M}$) --- Noisy-OR (\cref{eq:update})} & 9.8 & \textbf{1.24} & \textbf{2.19 / 1.70} & \textbf{0.531 / 0.536} & --- & $\mathbf{+0.087}$ & 0.558 (0.481) & \textbf{0.514} \\
    \texttt{PEBA} ($1.41\text{M}$) --- Mode~1 (Pre-Frame Indep.) & 9.8 & 2.02 & 3.24 / 2.81 & 0.518 / 0.521 & --- & $+0.084$ & \textbf{0.584 (0.491)} & 0.506 \\
    \texttt{PEBA} ($1.41\text{M}$) --- Mode~2 (Causal Rollout Indep.) & 7.4 & 2.35 & 3.08 / 2.86 & 0.440 / 0.412 & --- & $-0.090$ & 0.513 (0.315) & 0.476 \\
    \midrule
    \multicolumn{9}{@{}l}{\emph{\textbf{HM3D Multi-Room (Dev: $8$ multi-room houses, $997$ dormant queries, Start-Room RCos/GapCos/Margin, Look.\ 180):}}} \\
    \rowcolor{pebashade}
    \texttt{PEBA-TF} --- \textbf{Noisy-OR (\cref{eq:update})} & 17.1 & \textbf{1.19} & \textbf{1.99 / 1.54} & 0.424 / \textbf{0.419} & 0.260 / \textbf{0.198} & $\mathbf{+0.062}$ & 0.291 (0.168) & \textbf{0.700} \\
    \texttt{PEBA-TF} --- Mode~1 (Pre-Frame Indep.) & 17.1 & 1.99 & 3.91 / 2.94 & 0.422 / 0.416 & 0.380 / 0.364 & $+0.015$ & \textbf{0.311 (0.244)} & 0.693 \\
    \texttt{PEBA-TF} --- Mode~2 (Causal Rollout Indep.) & 13.5 & 2.50 & 4.42 / 3.59 & \textbf{0.452} / 0.389 & \textbf{0.429} / 0.487 & $-0.058$ & 0.253 (0.165) & 0.648 \\
    \midrule
    \rowcolor{pebashade}
    \textbf{\texttt{PEBA} ($1.41\text{M}$) --- Noisy-OR (\cref{eq:update})} & 16.5 & \textbf{1.13} & \textbf{1.56 / 1.35} & 0.475 / 0.457 & 0.382 / \textbf{0.084} & $+0.298$ & 0.319 (0.194) & 0.734 \\
    \texttt{PEBA} ($1.41\text{M}$) --- Mode~1 (Pre-Frame Indep.) & 16.5 & 1.58 & 2.45 / 2.07 & 0.490 / \textbf{0.460} & 0.444 / 0.139 & $\mathbf{+0.306}$ & \textbf{0.330 (0.205)} & 0.758 \\
    \texttt{PEBA} ($1.41\text{M}$) --- Mode~2 (Causal Rollout Indep.) & 13.8 & 2.06 & 2.78 / 2.53 & \textbf{0.494} / 0.423 & \textbf{0.468} / 0.265 & $+0.203$ & 0.311 (0.184) & \textbf{0.764} \\
    \bottomrule
  \end{tabularx}
\end{table}

\paragraph{Explaining-away in causal memory formation vs.\ immediate retrieval.}
Comparing \textbf{Mode~1} and \textbf{Mode~2} in Table~\ref{tab:app_indep} isolates how memory formation history affects identical independent retrieval. On \emph{ScanNet}, Mode~1 slightly improves long-gap ${\ge}150\text{f}$ R@10 ($0.481{\to}0.491$ on \texttt{PEBA}; $0.389{\to}0.407$ on \texttt{PEBA-TF}), whereas Mode~2 doubles pre-birth mass $\sum_g q_g$ ($1.24{\to}2.35$), reverses \emph{Revisit Margin} (${+}0.087{\to}{-}0.090$), and drops ${\ge}150\text{f}$ R@10 by $17.6\text{ pts}$ vs.\ Mode~1 ($0.491{\to}0.315$ on \texttt{PEBA}; $0.407{\to}0.287$ on \texttt{PEBA-TF}, with a parallel $0.454{\to}0.398$ drop at $\rho{=}0.30$). On \emph{HM3D}, Mode~2 raises true-return similarity \texttt{RCos} ($0.382{\to}0.468$) but inflates intervening cross-room bleed \texttt{GapCos} $3.1\times$ ($0.084{\to}0.265$), showing that Noisy-OR explaining-away primarily safeguards selective causal memory formation and dormant silence across irrelevant contexts.